\documentclass[12pt,letterpaper]{article}
\usepackage[a4paper, total={7in, 10in}]{geometry}

\usepackage{graphicx}
\usepackage{helvet}
\usepackage{authblk}
\usepackage{hyperref}
\usepackage{amsmath} 
\usepackage{amssymb} 
\usepackage{orcidlink} 

\usepackage[title]{appendix}%

\usepackage[utf8]{inputenc} 
\usepackage[T1]{fontenc}    
\usepackage{url}            
\usepackage{booktabs}       
\usepackage{amsfonts}       
\usepackage{nicefrac}       
\usepackage{microtype}      
\usepackage{xcolor}         
\usepackage{multirow}
\usepackage{threeparttable}
\usepackage{amsmath}
\usepackage{subcaption}
\usepackage{makecell}
\usepackage{placeins}
\usepackage[utf8]{inputenc} 
\usepackage{booktabs}      
\usepackage{siunitx}       
\usepackage{caption}       
\usepackage{tabularx}
\usepackage{listings}    
\usepackage{pifont}
\usepackage{array}
\usepackage{makecell}
\usepackage{longtable} 
\usepackage[backend=bibtex, style=nature]{biblatex}
\theadset{\bfseries}
\usepackage{rotating}

\makeatletter
\renewcommand{\maketitle}{\bgroup\setlength{\parindent}{0pt}
\begin{flushleft}
  \textbf{\@title}
  
  \@author
\end{flushleft}\egroup}
\makeatother

\title{FHRFounder: A Fetal Heart Rate Foundation Model across Sensing Modalities}

\author[1,2]{Jinshuai Gu$^{\dagger}$}
\author[9]{Luyao Chen$^{\dagger}$}
\author[2]{Zenghui Lin}
\author[2,6]{Jingying Ma}
\author[7]{Jingyu Wang}
\author[3]{Linyan Zhang}
\author[3]{Rui Bai}
\author[3]{Zelin Tu}
\author[3]{Youyou Jiang}
\author[2,10]{Donglin Xie}
\author[8]{Wenli Zeng}
\author[8]{Jieyun Bai}
\author[9]{Henggui Zhang}
\author[1,4,*]{Yuxi Zhou}
\author[3,*]{Guoli Liu}
\author[1,*]{Shengyong Chen}
\author[2,5,10,*]{Shenda Hong}

\affil[1]{Department of Computer Science, Tianjin University of Technology, Tianjin, China}
\affil[2]{National Institute of Health Data Science, Peking University, Beijing, China}
\affil[3]{Department of Obstetrics and Gynecology, Peking University People’s Hospital, Beijing, China}
\affil[4]{DCST, BNRist, RIIT, Institute of Internet Industry, Tsinghua University, Beijing, China}
\affil[5]{Institute for Artificial Intelligence, Peking University, Beijing, China}
\affil[6]{Saw Swee Hock School of Public Health, National University of Singapore, Singapore, Singapore}
\affil[7]{Department of Respiratory and Critical Care Medicine, Binzhou Medical University Hospital, Binzhou, China}
\affil[8]{Department of Electronic Engineering, College of Information Science and Technology, Jinan University, Guangzhou, China}
\affil[9]{Beijing Academy of Artificial Intelligence, Beijing, China}
\affil[10]{Institute of Medical Technology, Peking University Health Science Center, Beijing, China}
\affil[*]{Correspondence: hongshenda@pku.edu.cn, joy\_yuxi@pku.edu.cn, guoleeliu@163.com, csy@tjut.edu.cn}

\begin{document}

\maketitle

\begin{NoHyper}
\begingroup
\renewcommand{\thefootnote}{\ensuremath{\dagger}}
\footnotetext[0]{These authors contributed equally to this work.}
\endgroup
\end{NoHyper}

\section*{ABSTRACT}
    Fetal heart rate (FHR) monitoring is widely used to assess fetal well-being, yet its predictive value across maternal and fetal outcomes remains incompletely characterized. Here, we assembled a clinical cohort linking 61,140 routine FHR recordings from 11,385 participants to diverse clinical phenotypes and developed FHRFounder, a foundation model pretrained on approximately 270,000 standardized FHR sequences from different sensing modalities. Using a shared encoder, we systematically investigated the predictive value of FHR across 20 classification tasks. Predictive performance varied substantially across outcomes, with AUROCs exceeding 0.70 for multiple births, preterm birth, caesarean delivery, and low birthweight. FHR-derived information complemented routinely available clinical covariates for selected outcomes, increasing the AUROC from 0.632 to 0.724 for low birthweight and from 0.680 to 0.734 for caesarean delivery. The magnitude of these gains varied across outcomes and training set sizes. In contrast, discrimination remained generally weak across eight initially low-performing tasks despite larger training sets and alternative FHR representations and model architectures, suggesting limitations in the task-relevant information recoverable from FHR under the evaluated conditions. Beyond conventional monitoring, the same frozen encoder supported fetal arrhythmia and abnormal pregnancy outcome identification using FHR sequences derived from fetal electrocardiography and phonocardiography, achieving AUROCs of 0.644 and 0.682, respectively. Together, these findings characterize the task-dependent predictive value and current limitations of routine FHR recordings, while providing preliminary evidence for the reuse of learned FHR representations across sensing modalities.

\section*{KEYWORDS}
    Fetal Heart Rate, Foundation Model, Deep Learning, Pregnancy Outcome Prediction, Prenatal Screening

\section*{INTRODUCTION}

    Adverse pregnancy outcomes contribute substantially to maternal and neonatal morbidity and mortality worldwide \cite{wang2023maternal,lawn2023small,perin2022global,wang2025incidence,vasconcelos2024factors}. Fetal heart rate (FHR) monitoring provides a non-invasive measure of fetal cardiac activity that complements clinical and anatomical assessments \cite{gu2026ai}. Its established applications include the assessment of fetal well-being and the detection of fetal hypoxia and intrapartum compromise \cite{abburi2024adopting,chen2024dannmctg,spairani2025prediction,xu2023research,liu2025multimodal,mendis2024rapid,mccoy2025intrapartum,m2025deepctg}. Routine recordings also provide an opportunity to study how fetal cardiac dynamics relate to a wider range of maternal and fetal phenotypes. Evaluating these relationships requires a cohort that links FHR recordings to fetal characteristics, delivery information, and pregnancy outcomes.

    Prior studies have used fetal monitoring signals for specific tasks, including neonatal acidaemia detection from intrapartum cardiotocography and the identification of high-risk preterm pregnancies from handcrafted features of antepartum FHR \cite{m2025deepctg,davis2026identifying}. Differences in outcomes, monitoring settings, and signal representations make it difficult to compare predictive performance across phenotypes. A common evaluation framework allows us to ask which phenotypes can be distinguished from FHR and whether FHR improves prediction beyond clinical characteristics already available at monitoring. The added value of a signal depends on the information it contributes beyond the existing predictors \cite{pencina2008evaluating}. For tasks with limited discrimination, we therefore examine whether performance improves with more labeled training data or with alternative FHR representations and model architectures, and which limitations persist across these settings.

    Self-supervised pretraining offers a way to learn a common representation from unlabeled physiological recordings \cite{bommasani2021opportunities,li2025electrocardiogram,nie2025zero}. Evaluating the same frozen encoder with task-specific heads makes it possible to assess which information is accessible across diverse tasks. Motion and sensor displacement can introduce missing or unreliable segments, motivating explicit signal quality assessment and restoration \cite{karmakar2025impact,zhou2024filling,engan2026fhrformer,nie2026scoping}. Rare outcomes and heterogeneous labels can also limit the precision and interpretation of downstream performance estimates \cite{zhou2023identifying,zhang2022fhrgan,yu2024ctggan}.

    A common FHR input also raises the possibility of reusing an encoder across monitoring settings and acquisition modalities. Cardiotocography (CTG) provides an FHR channel, while fetal electrocardiography (fECG) and fetal phonocardiography (fPCG) can be converted into FHR sequences. These sequences allow a shared encoder to be adapted to labeled tasks in each source. This approach may be particularly useful when labeled data are scarce for a given acquisition technology.

    Building on our prior work on prenatal FHR monitoring, signal quality, biomarkers, and physiological foundation models \cite{gu2026ai,lin2024deep,wang2023signal,wang2024performance,li2025electrocardiogram}, we developed FHRFounder to characterize what routine fetal heart rate monitoring can contribute to maternal and fetal health assessment. We pretrained a shared encoder on approximately 270,000 standardized FHR sequences and evaluated it in a clinical cohort linking routine recordings to fetal demographics, mode of delivery, adverse fetal outcomes, and maternal pregnancy disorders. Classification analyses examined what FHR could help predict and where it added value beyond clinical covariates. Regression of FHR statistical features assessed which properties of the signal were accessible from the learned representation. For tasks with limited discrimination, we varied the amount of labeled training data, the FHR representation, and the model architecture, and evaluated the contribution of pretraining to identify which limitations persisted. Finally, we explored encoder reuse across monitoring settings and acquisition modalities by adapting it to intrapartum FHR from CTG and to FHR sequences derived from fECG and fPCG.
        
\section*{RESULTS}

    \subsection*{Overview of FHRFounder}

        \begin{figure}[htbp] 
            \centering 
            \includegraphics[width=\textwidth]{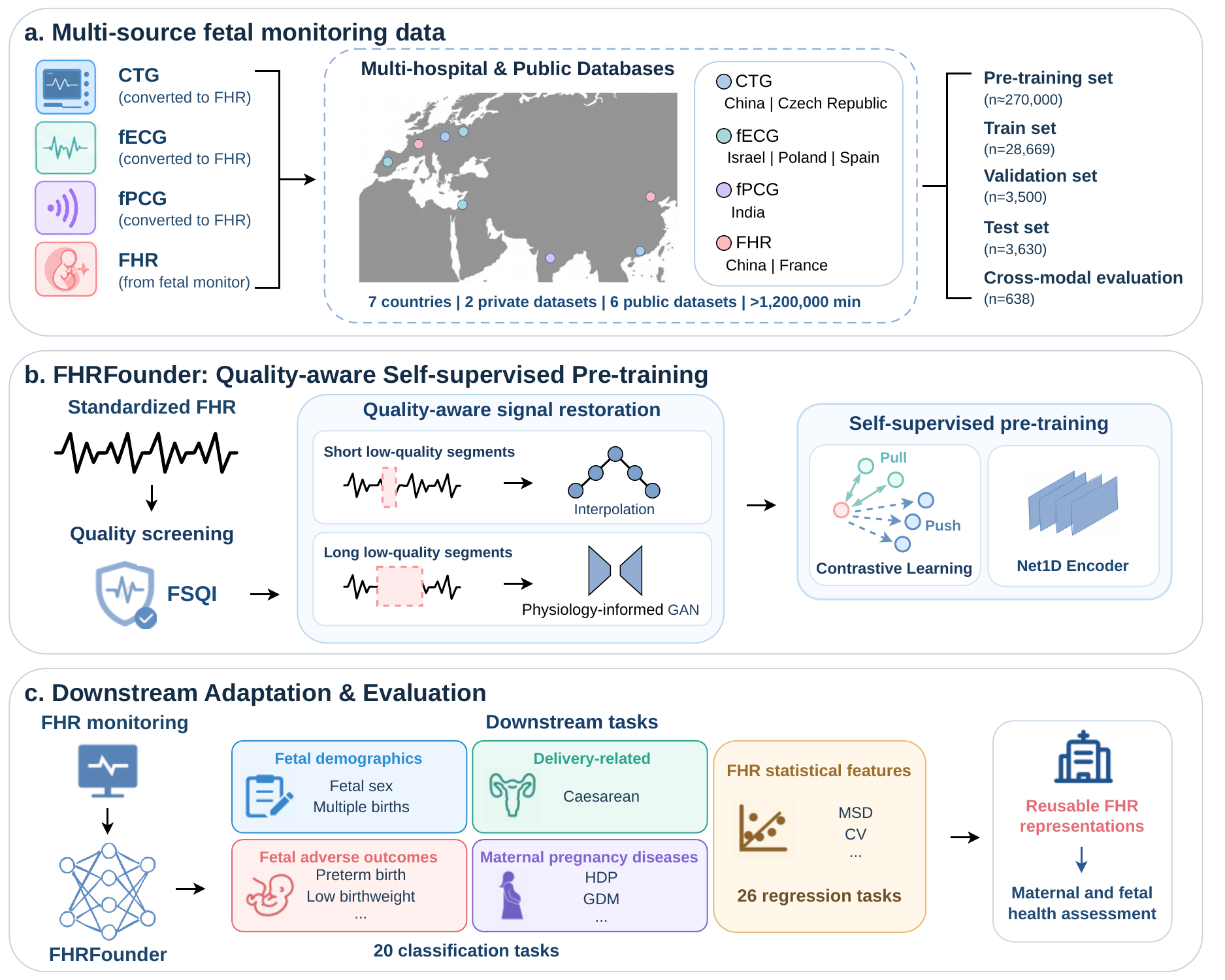} 
            \caption{Overview of FHRFounder. \textbf{a,} Multi-source fetal monitoring data. We collected over 1,200,000 minutes of fetal monitoring recordings from seven countries and assembled approximately 270,000 FHR sequences for pretraining. Signals from different acquisition modalities were standardized as FHR time series, providing a common input for subsequent cross-modal adaptation. \textbf{b,} Quality-aware self-supervised pre-training. We used the fetal signal quality index (FSQI) to identify low-quality segments and restored them using interpolation or a physiology-informed GAN, depending on segment length. \textbf{c,} Downstream adaptation and evaluation. A shared frozen encoder supported 20 classification tasks spanning fetal demographics, mode of delivery, maternal conditions, and adverse fetal outcomes, as well as 26 FHR statistical-feature regression tasks.} 
            \label{fig:pipeline} 
        \end{figure}

        FHRFounder is a quality-aware foundation model that learns reusable representations from fetal heart rate (FHR) sequences. We used it to examine which tasks FHR can support, where it adds predictive value beyond clinical characteristics, and which performance limitations persist across training set sizes, representations, and models (Figure~\ref{fig:pipeline}).

        The pretraining corpus comprised approximately 270,000 standardized FHR sequences assembled from more than 1,200,000 minutes of fetal monitoring recordings across seven countries (Figure~\ref{fig:pipeline}a). FHR was recorded directly by fetal monitors, extracted from the FHR channel of cardiotocography (CTG), or derived from fetal electrocardiography (fECG) and fetal phonocardiography (fPCG). The resulting FHR time series provided a common input for pretraining and subsequent adaptation across acquisition modalities.

        We used the fetal signal quality index (FSQI) to identify low-quality segments. Short segments were restored by interpolation, and longer segments were reconstructed using a physiology-informed generative adversarial network (GAN). A Net1D encoder was then pretrained on the quality-processed sequences with SimCLR without clinical outcome labels (Figure~\ref{fig:pipeline}b).

        The Peking University People's Hospital cohort linked routine FHR recordings to a broad range of clinical phenotypes, supporting a unified evaluation of classification tasks spanning fetal demographics, delivery-related outcomes, fetal adverse outcomes, and maternal pregnancy diseases. Using the same frozen encoder with task-specific heads, we also evaluated regression tasks to characterize which FHR statistical properties were captured by the learned representations (Figure~\ref{fig:pipeline}c). We then assessed how much FHR-derived information added to clinical characteristics and examined whether limited discrimination persisted when we varied training set size, FHR representation, and model architecture. Finally, we assessed whether the same pretrained encoder could be reused on the FHR channel of a separate intrapartum CTG dataset and on FHR sequences derived from fECG and fPCG.

    \subsection*{Study population and data sources}

        The clinical cohort at Peking University People's Hospital included 61,140 FHR recordings from 11,385 individuals. We linked these recordings to clinical labels spanning fetal demographics, mode of delivery, maternal conditions, and adverse fetal outcomes. The breadth of these labels enabled us to evaluate 20 downstream classification tasks within a single cohort.

        For pretraining, we drew on the training subset of the Peking University People's Hospital cohort, the JNU-CTG dataset, and six public datasets. FHR sequences were obtained directly from fetal monitors or derived from cardiotocography, fetal electrocardiography, and fetal phonocardiography. After conversion, standardization, and segmentation, the pretraining corpus comprised approximately 270,000 FHR sequences. Detailed cohort characteristics and dataset composition are presented in Table \ref{tab:baseline} and Figure \ref{fig:datasets}, respectively.
        
    \subsection*{Quality assessment and restoration of FHR signals}

        \begin{figure}[htbp]
            \centering
        
            \begin{minipage}{0.48\textwidth}
                \centering
                \includegraphics[width=\linewidth]{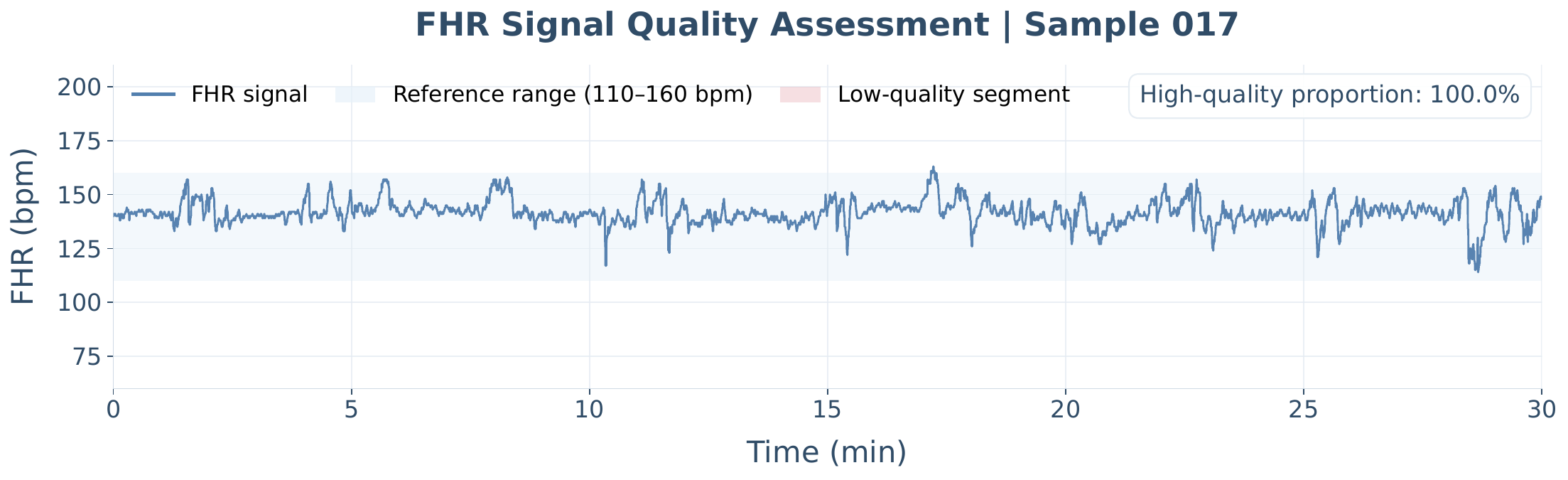}
                \caption*{(a)}
            \end{minipage}
            \hfill
            \begin{minipage}{0.48\textwidth}
                \centering
                \includegraphics[width=\linewidth]{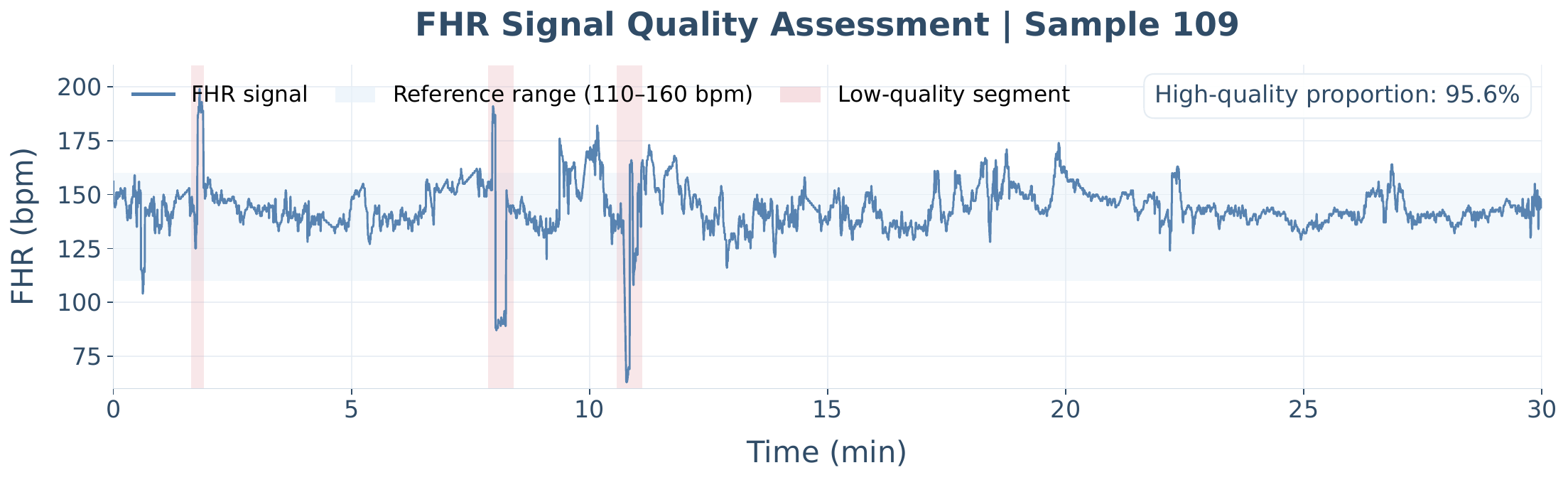}
                \caption*{(b)}
            \end{minipage}
        
            \vspace{5pt}
        
            \begin{minipage}{0.48\textwidth}
                \centering
                \includegraphics[width=\linewidth]{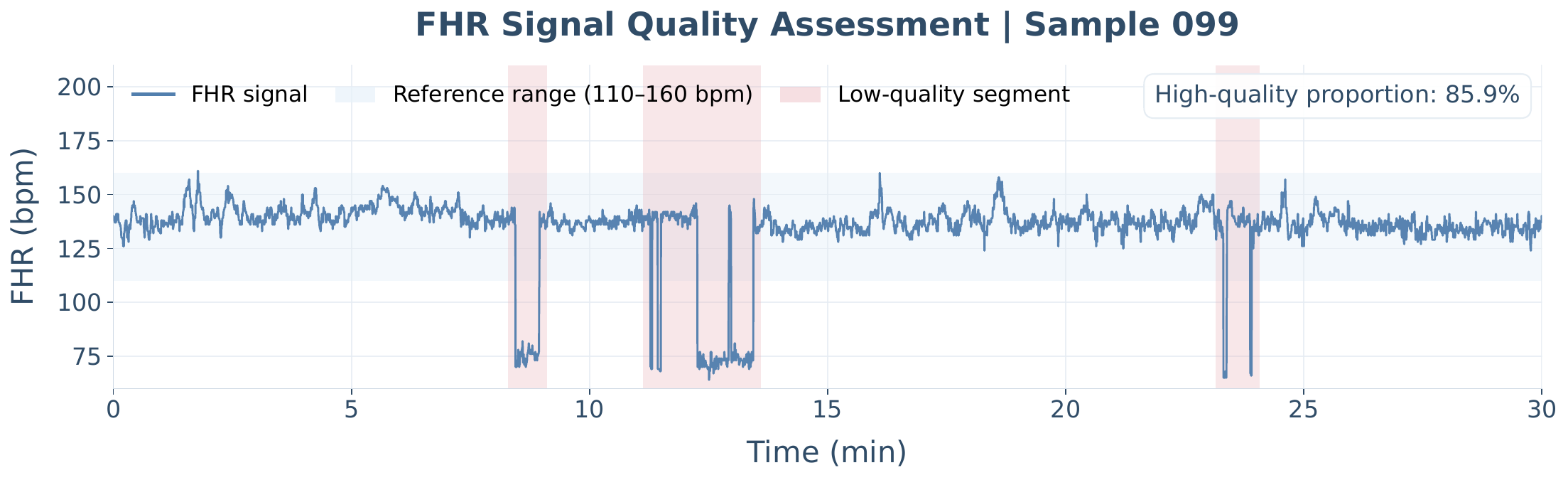}
                \caption*{(c)}
            \end{minipage}
            \hfill
            \begin{minipage}{0.48\textwidth}
                \centering
                \includegraphics[width=\linewidth]{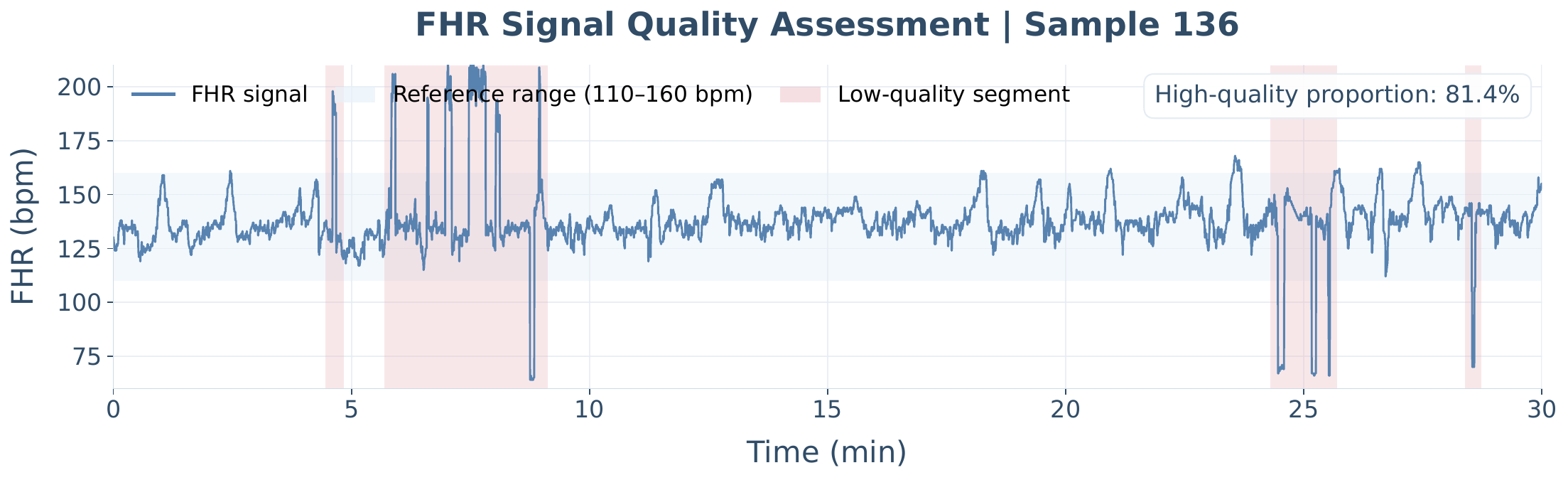}
                \caption*{(d)}
            \end{minipage}
        
            \vspace{8pt}
        
            \begin{minipage}{0.48\textwidth}
                \centering
                \includegraphics[width=\linewidth]{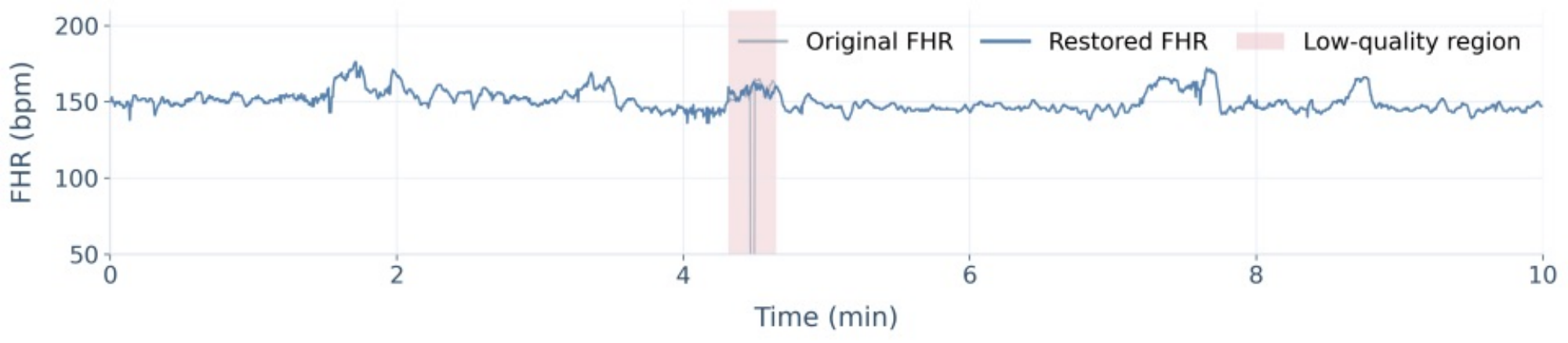}
                \caption*{(e)}
            \end{minipage}
            \hfill
            \begin{minipage}{0.48\textwidth}
                \centering
                \includegraphics[width=\linewidth]{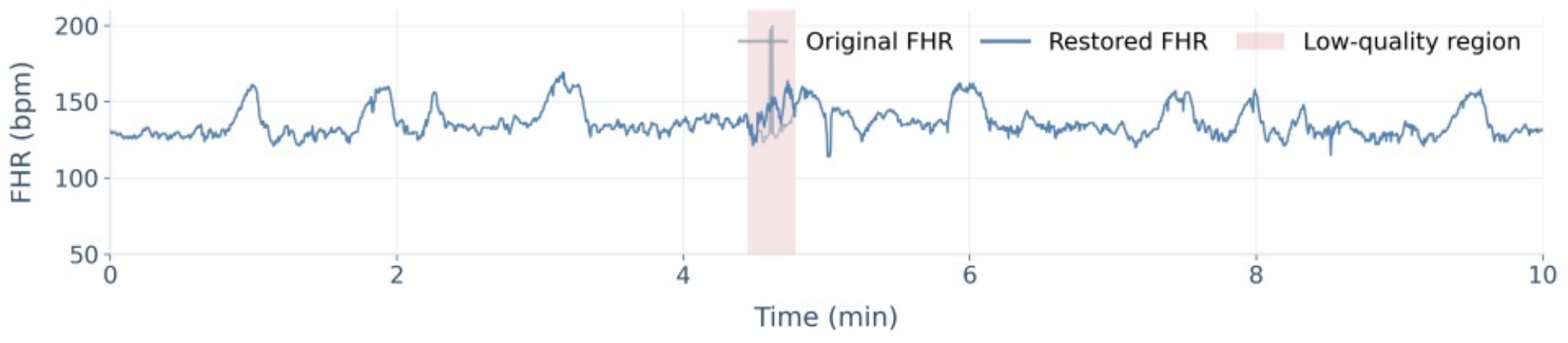}
                \caption*{(f)}
            \end{minipage}
        
            \vspace{5pt}
        
            \begin{minipage}{0.48\textwidth}
                \centering
                \includegraphics[width=\linewidth]{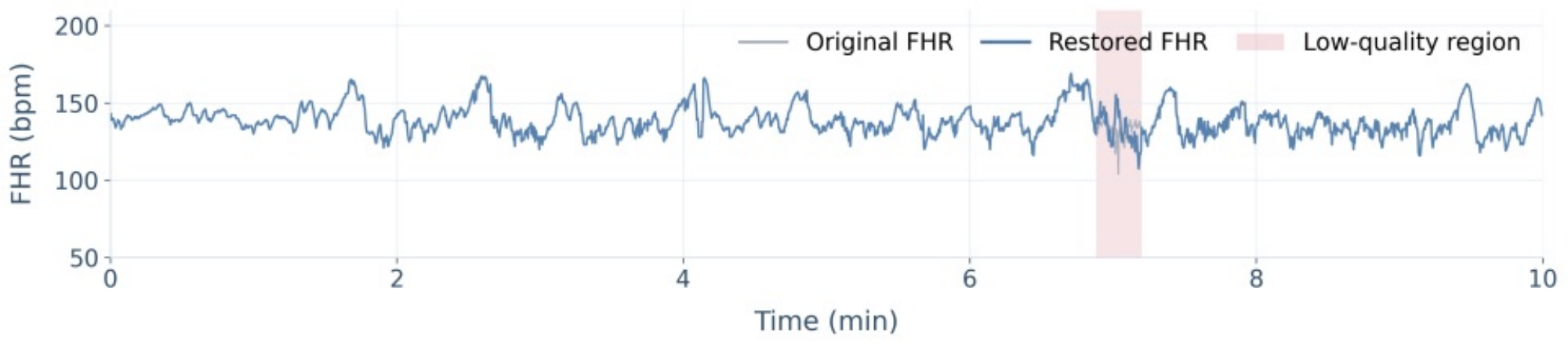}
                \caption*{(g)}
            \end{minipage}
            \hfill
            \begin{minipage}{0.48\textwidth}
                \centering
                \includegraphics[width=\linewidth]{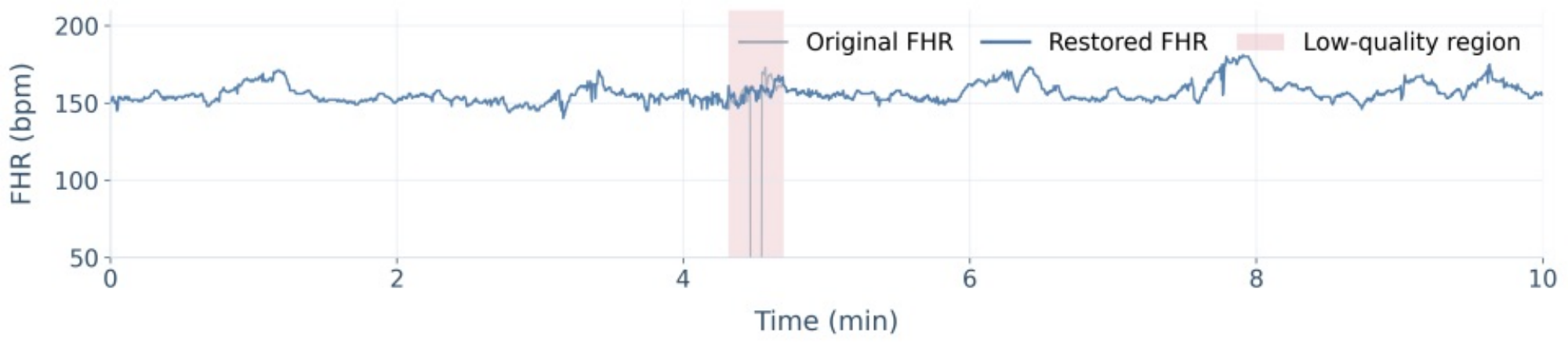}
                \caption*{(h)}
            \end{minipage}
        
            \caption{Quality assessment and restoration of fetal heart rate signals.
            (a--d) Representative FHR recordings illustrating different levels of signal quality, arranged in descending order of high-quality proportions: (a) 100.0\%, (b) 95.6\%, (c) 85.9\%, and (d) 81.4\%. Blue lines represent FHR signals, light blue shading indicates the reference FHR range (110--160 beats per minute), and light pink shading highlights low-quality segments identified by FSQI.
            (e--h) Representative examples of quality-aware FHR signal restoration. Grey-blue lines represent original FHR signals, blue lines indicate restored signals, and light pink shading highlights low-quality segments identified by FSQI. The restored signals preserve original measurements in high-quality regions while replacing low-quality segments with reconstructed FHR values.}
        
            \label{fig:fhr_quality_restoration}
        
        \end{figure}

        \begin{table}[htbp]
            \centering
            \caption{
            Blinded visual discrimination of real and GAN-imputed FHR recordings.
            Correct-real and Correct-fake indicate the numbers of real and generated traces correctly identified, respectively.
            Accuracy represents the overall classification accuracy, deception rate represents the proportion of generated traces incorrectly classified as real, and confidence indicates annotator confidence scores.
            }
            \label{tab:visual_turing_test}
        
            \small
            \begin{tabular}{lccccc}
                \toprule
                \textbf{Annotator} &
                \textbf{Correct-real} &
                \textbf{Correct-fake} &
                \textbf{Accuracy(\%)} &
                \textbf{Deception rate(\%)} &
                \textbf{Confidence(1-5)} \\
                \midrule
                Doctor-1 & 25 & 20 & 75.0\% & 33.3\% & 4.27$\pm$0.74 \\
                Doctor-2 & 17 & 14 & 51.7\% & 53.3\% & 3.87$\pm$0.41 \\
                \midrule
                Average & 21 & 17 & 63.3\% & 43.3\% & -- \\
                \bottomrule
            \end{tabular}
        \end{table}

        To improve the quality of FHR sequences used for representation learning, we employed the fetal signal quality index (FSQI) to identify low-quality segments requiring restoration. Figure \ref{fig:fhr_quality_restoration} a-d  presents four representative FHR recordings with progressively decreasing proportions of high-quality signals (100.0\%, 95.6\%, 85.9\% and 81.4\%, respectively). The identified low-quality segments ranged from isolated short intervals to prolonged periods of abrupt FHR decreases, irregular fluctuations and physiologically implausible values. These examples illustrate the application of FSQI in identifying different patterns of signal degradation and guiding subsequent quality-aware restoration.
        
        Figure \ref{fig:fhr_quality_restoration} e–h illustrates representative examples of FHR signal restoration across low-quality intervals of different durations. For short intervals, interpolation produced visually continuous transitions between the surrounding observed signals. For prolonged intervals, the physiology-informed GAN generated candidate waveforms exhibiting temporal fluctuations informed by contextual FHR statistics, rather than relying on constant values or linear interpolation. The restored waveforms showed visual continuity with the surrounding observations, illustrating the feasibility of graded signal completion across different durations of degradation. However, because artifact-free reference waveforms were unavailable within these intervals, point-wise reconstruction accuracy could not be directly assessed.
        
        To further assess the visual plausibility of GAN-imputed FHR recordings, two obstetricians independently evaluated 60 FHR traces, comprising 30 real and 30 GAN-imputed recordings, in a blinded visual discrimination experiment. As shown in Table \ref{tab:visual_turing_test}, the two evaluators achieved classification accuracies of 75.0\% and 51.7\%, with a mean accuracy of 63.3\%. The proportions of GAN-imputed recordings incorrectly classified as real were 33.3\% and 53.3\%, respectively, yielding a mean deception rate of 43.3\%. These results indicate that some GAN-imputed recordings were visually difficult to distinguish from real recordings, although discrimination performance varied between evaluators. Given the limited number of evaluators and the absence of artifact-free reference waveforms, these findings provide preliminary evidence of visual plausibility rather than validation of physiological fidelity or clinical reliability.

    \subsection*{FHRFounder identifies predictive information across diverse tasks}

\begin{figure}[htbp]
            \centering
        
            \begin{minipage}[t]{0.49\linewidth}
                \centering
                \includegraphics[width=\linewidth]
                    {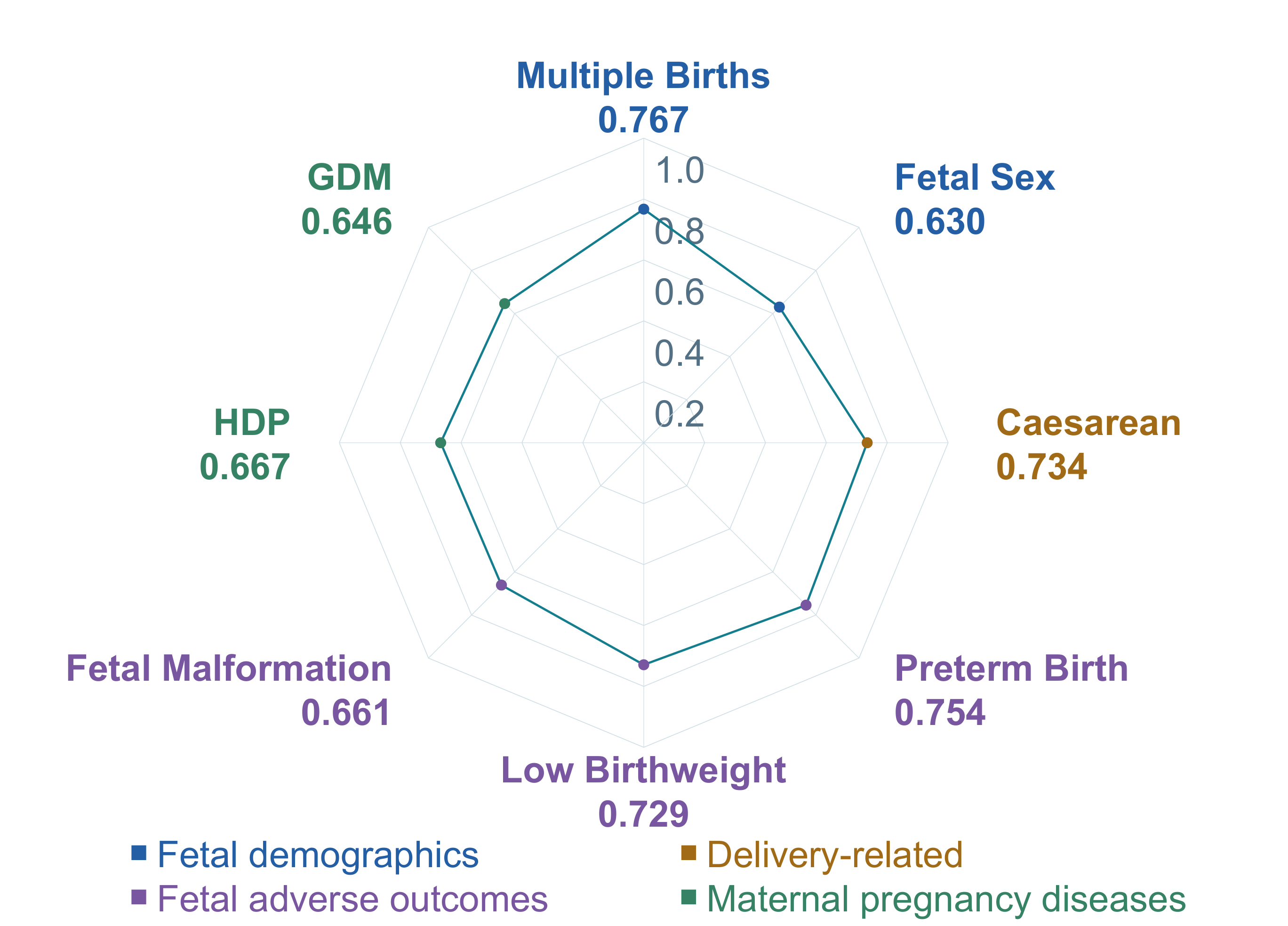}
                \par\smallskip
                \textbf{(a)} Classification performance
            \end{minipage}\hfill
            \begin{minipage}[t]{0.49\linewidth}
                \centering
                \includegraphics[width=\linewidth]
                    {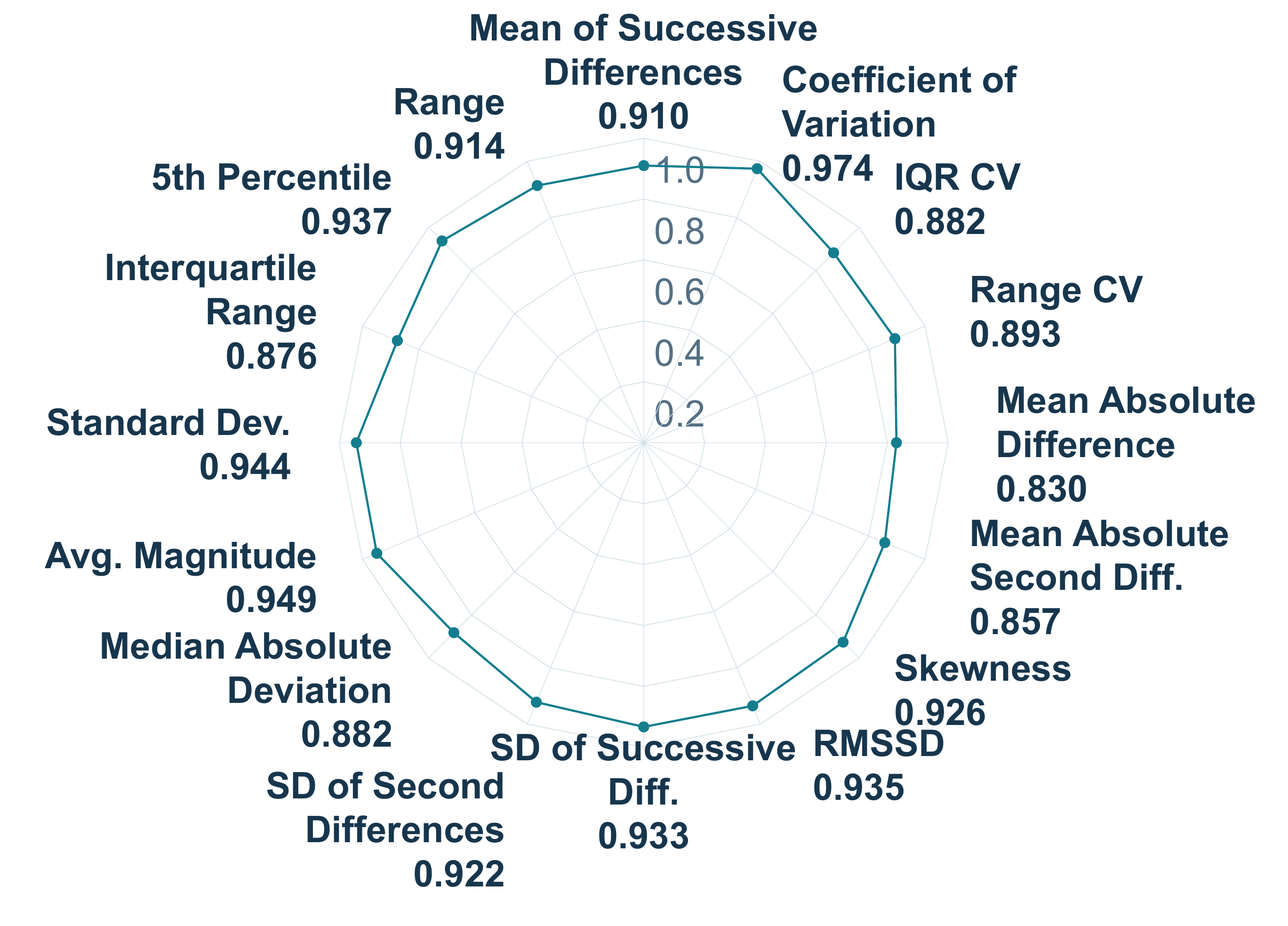}
                \par\smallskip
                \textbf{(b)} Regression performance
            \end{minipage}
        
            \par\medskip
        
            \includegraphics[width=\linewidth]
                {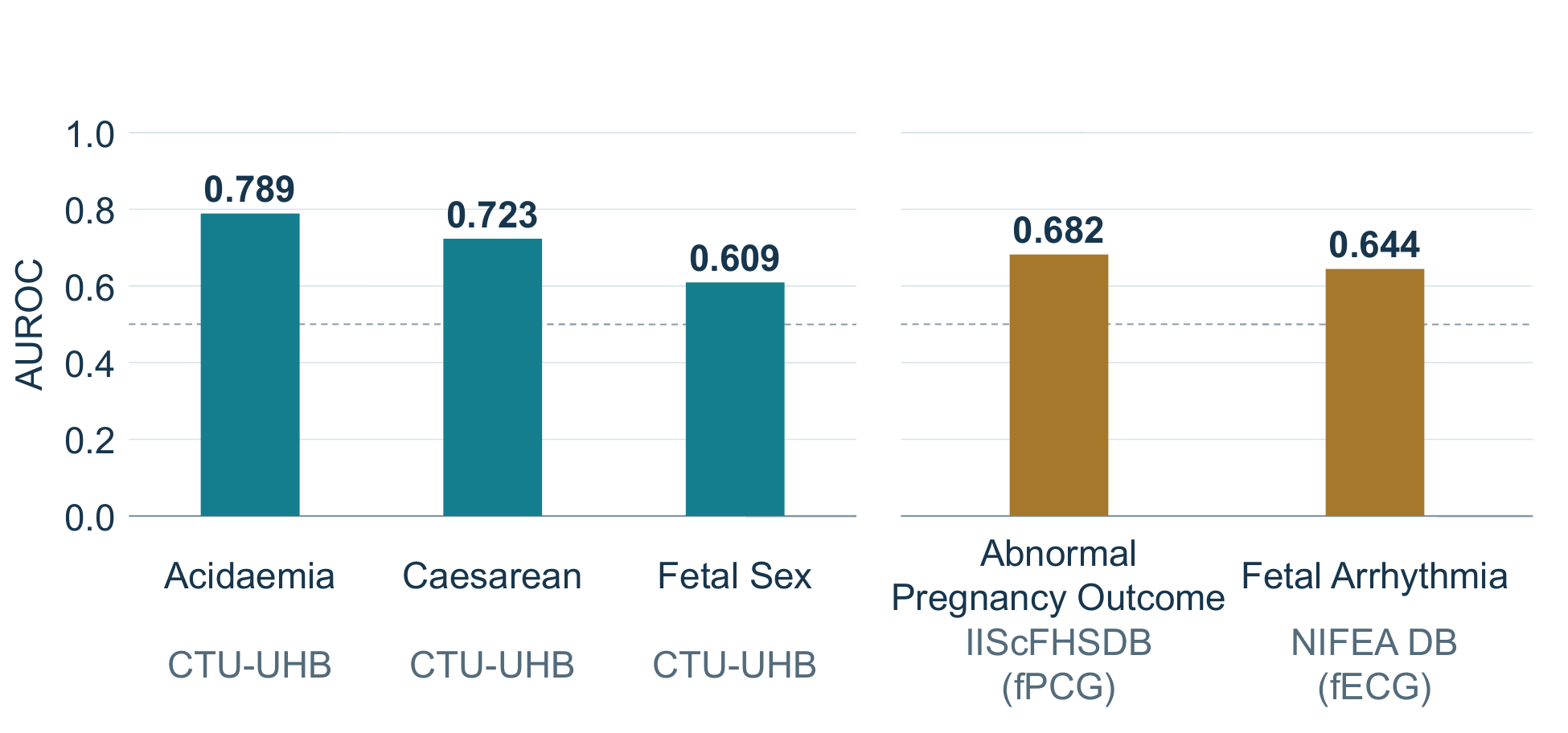}
            \par\smallskip
            \textbf{(c)} Cross-dataset and cross-modal adaptation
        
            \caption{Downstream performance and encoder reuse of FHRFounder.
            \textbf{a,} AUROC for eight selected classification tasks spanning fetal demographics, delivery-related outcomes, fetal adverse outcomes, and maternal pregnancy diseases. Colors indicate task categories.
            \textbf{b,} Coefficient of determination ($R^2$) for 16 selected FHR statistical features. Full classification and regression results are reported in Supplementary Tables~1 and~2, respectively.
            \textbf{c,} AUROC for tasks evaluated using the same frozen pretrained encoder with task-specific prediction heads. The left panel shows cross-dataset adaptation using the FHR channel of intrapartum CTG recordings from CTU-UHB. The right panel shows cross-modal adaptation using FHR derived from fetal phonocardiography in IIScFHSDB and fetal electrocardiography in NIFEA DB. The dashed line marks an AUROC of 0.50.}
            \label{fig:downstream_evaluation}
        \end{figure}

        The highest AUROCs were observed for multiple births (0.767), preterm birth (0.754), caesarean delivery (0.734), and low birthweight (0.729), spanning fetal demographics, delivery-related tasks, and fetal adverse outcomes (Figure~\ref{fig:downstream_evaluation}a). Discrimination was more modest for the other tasks shown, including hypertensive disorders of pregnancy (0.667), fetal malformation (0.661), gestational diabetes mellitus (0.646), and fetal sex (0.630). These results show that predictive performance varied across tasks, including within the same task category. The full classification results are reported in Supplementary Table~1.

        The regression analysis showed that the learned representation captured several measures of FHR variability. Of the 26 statistical features evaluated, 16 had an $R^2$ above 0.8 (Figure~\ref{fig:downstream_evaluation}b), including the coefficient of variation ($R^2 = 0.974$), standard deviation ($R^2 = 0.944$), and root mean square of successive differences ($R^2 = 0.935$). The full regression results are reported in Supplementary Table~2.

        In the primary clinical cohort, discrimination varied across subgroups defined by maternal age, pre-pregnancy BMI, gestational age at monitoring, and CTGage-gap (Supplementary Table~4). Several strata had too few observations for reliable AUROC estimation, so the subgroup comparisons were interpreted as exploratory.

    \subsection*{The incremental predictive value of FHR varies across tasks, models, and training set sizes}

        \begin{table*}[htbp]
            \centering
            \caption{Incremental predictive value of FHR and comparison with baseline models.}
            \label{tab:incremental_and_baseline}
        
            \begin{subtable}{\linewidth}
                \centering
                \phantomcaption
                \label{tab:fhr_incremental_value}
                \textbf{Panel A. Feature combinations}\par\smallskip
                \begin{minipage}{\linewidth}
                    \footnotesize
                    Comparison of predictive performance across feature combinations under a unified experimental setting. Each cell reports the original-test AUROC and the corresponding Brier score (in parentheses) after validation-fitted sigmoid calibration. All feature combinations share the same classifier, preprocessing, data split, and validation selection protocol.
                \end{minipage}
                \par\smallskip
        
                \resizebox{\linewidth}{!}{
                        \begin{tabular}{lccccc}
                            \toprule
                            Task
                            & Clinical
                            & Traditional26
                            & FHR
                            & Clinical + Traditional26
                            & Clinical + FHR \\
                            \midrule
                            Multiple Births
                            & 0.756 (0.032)
                            & 0.688 (0.032)
                            & 0.635 (0.032)
                            & \textbf{0.792} (0.031)
                            & \underline{0.769} (0.031) \\
                            Preterm Birth
                            & \underline{0.760} (0.025)
                            & 0.555 (0.026)
                            & 0.458 (0.026)
                            & \textbf{0.764} (0.025)
                            & 0.754 (0.025) \\
                            Caesarean
                            & 0.680 (0.266)
                            & 0.635 (0.267)
                            & 0.501 (0.271)
                            & \underline{0.711} (0.266)
                            & \textbf{0.734} (0.271) \\
                            Low Birthweight
                            & 0.632 (0.003)
                            & 0.444 (0.003)
                            & 0.664 (0.003)
                            & \underline{0.669} (0.003)
                            & \textbf{0.724} (0.003) \\
                            HDP
                            & \underline{0.635} (0.039)
                            & 0.456 (0.034)
                            & 0.491 (0.029)
                            & 0.505 (0.043)
                            & \textbf{0.665} (0.032) \\
                            GDM
                            & \underline{0.633} (0.159)
                            & 0.425 (0.129)
                            & 0.467 (0.131)
                            & 0.601 (0.154)
                            & \textbf{0.647} (0.159) \\
                            Fetal Sex
                            & 0.516 (0.254)
                            & 0.526 (0.251)
                            & \underline{0.615} (0.214)
                            & 0.526 (0.250)
                            & \textbf{0.626} (0.207) \\
                            \bottomrule
                        \end{tabular}
                    }
                
                    \vspace{2mm}
                    \begin{minipage}{\linewidth}
                        \footnotesize
                        \textit{Note:} Values are presented as AUROC (Brier score).
                            Clinical refers to clinical characteristics;
                            Traditional26 refers to 26 conventional handcrafted features
                            directly computed from FHR signals;
                            FHR refers to FHRFounder-derived representations.
                            Higher AUROC and lower Brier scores indicate better performance.
                            Bold and underlined values indicate the best and second-best
                            AUROC values, respectively, for each task.
                    \end{minipage}
            \end{subtable}
        
            \par\medskip
        
            \begin{subtable}{\linewidth}
                \centering
                \phantomcaption
                \label{tab:comparison}
                \textbf{Panel B. Baseline comparison}\par\smallskip
                \begin{minipage}{\linewidth}
                    \footnotesize
                    Baseline comparison across seven tasks. All models use identical test recordings within each task. Preterm test recordings are restricted to gestational age below 37 weeks. Competing pipelines use FHR and clinical covariates. Bold and underlining indicate the best and second-best estimates.
                \end{minipage}
                \par\smallskip
        
                \resizebox{\linewidth}{!}{\begin{tabular}{lccccccc}
                    \toprule
                    Model
                    & Multiple Births
                    & Preterm Birth
                    & Caesarean
                    & Low Birthweight
                    & HDP
                    & GDM
                    & Fetal Sex \\
                    \midrule
            
                    CAP-L\textsuperscript{\cite{lin2026artificial}}
                    & $0.772 \pm 0.017$
                    & $0.755 \pm 0.037$
                    & $0.673 \pm 0.064$
                    & $0.626 \pm 0.096$
                    & $0.602 \pm 0.087$
                    & $0.625 \pm 0.078$
                    & $0.402 \pm 0.077$ \\
            
                    CAP-T\textsuperscript{\cite{lin2026artificial}}
                    & $0.758 \pm 0.017$
                    & $0.755 \pm 0.035$
                    & $0.682 \pm 0.064$
                    & $0.602 \pm 0.090$
                    & $0.603 \pm 0.085$
                    & $0.626 \pm 0.078$
                    & $0.406 \pm 0.080$ \\
            
                    CAP-CfC\textsuperscript{\cite{lin2026artificial}}
                    & $\underline{0.779 \pm 0.018}$
                    & $\underline{0.756 \pm 0.035}$
                    & $0.642 \pm 0.067$
                    & $\underline{0.679 \pm 0.101}$
                    & $\underline{0.616 \pm 0.081}$
                    & $\underline{0.630 \pm 0.078}$
                    & $\underline{0.479 \pm 0.092}$ \\
            
                    DFFN\textsuperscript{\cite{xiao2022deep}}
                    & $\mathbf{0.790 \pm 0.018}$
                    & $0.698 \pm 0.042$
                    & $\underline{0.690 \pm 0.065}$
                    & $0.651 \pm 0.073$
                    & $0.510 \pm 0.105$
                    & $0.595 \pm 0.085$
                    & $0.431 \pm 0.100$ \\
            
                    DeepCTG 2.0\textsuperscript{\cite{m2025deepctg}}
                    & $0.773 \pm 0.018$
                    & $0.732 \pm 0.038$
                    & $0.569 \pm 0.069$
                    & $0.530 \pm 0.081$
                    & $0.543 \pm 0.092$
                    & $0.609 \pm 0.075$
                    & $0.381 \pm 0.072$ \\
            
                    PatchCTG\textsuperscript{\cite{khan2025patchctg}}
                    & $0.771 \pm 0.018$
                    & $\mathbf{0.760 \pm 0.035}$
                    & $0.664 \pm 0.064$
                    & $0.664 \pm 0.087$
                    & $0.599 \pm 0.083$
                    & $0.625 \pm 0.078$
                    & $0.470 \pm 0.079$ \\
            
                    PRISM-CTG\textsuperscript{\cite{wong2026prism}}
                    & $0.719 \pm 0.023$
                    & $0.669 \pm 0.046$
                    & $0.579 \pm 0.071$
                    & $0.575 \pm 0.104$
                    & $0.347 \pm 0.188$
                    & $0.445 \pm 0.090$
                    & $0.444 \pm 0.101$ \\
            
                    \textbf{FHRFounder}
                    & $0.766 \pm 0.019$
                    & $0.754 \pm 0.036$
                    & $\mathbf{0.734 \pm 0.063}$
                    & $\mathbf{0.728 \pm 0.092}$
                    & $\mathbf{0.667 \pm 0.063}$
                    & $\mathbf{0.645 \pm 0.088}$
                    & $\mathbf{0.629 \pm 0.082}$ \\
            
                    \bottomrule
                \end{tabular}
                }
            
                \vspace{2mm}
                \begin{minipage}{\linewidth}
                    \footnotesize
                    \textit{Note:} Each task used 2,000 recording-level bootstrap resamples with replacement. Resamples containing a single outcome class were omitted when calculating AUROC. Models and predictions remained fixed throughout resampling. Several published architectures were locally adapted rather than reproduced exactly.
                    \end{minipage}
            \end{subtable}
        \end{table*}

        \paragraph{Clinical characteristics and FHR provide complementary predictive information.}
        Under a unified downstream protocol, clinical characteristics alone yielded higher AUROC than either FHR-only configuration for multiple births, preterm birth, caesarean delivery, hypertensive disorders of pregnancy (HDP), and gestational diabetes mellitus (GDM). For low birthweight and fetal sex, FHRFounder representations alone yielded higher AUROC than clinical characteristics alone (Table~\ref{tab:fhr_incremental_value}). The Clinical + FHR configuration yielded higher AUROC than Clinical in six of seven tasks, with the largest gains for fetal sex ($+0.110$), low birthweight ($+0.092$), and caesarean delivery ($+0.054$). For preterm birth, AUROC decreased from 0.760 to 0.754. For caesarean delivery, the Brier score increased from 0.266 to 0.271 despite the gain in AUROC, indicating better discrimination but worse probabilistic accuracy.
        
        \paragraph{The gain from adding FHR varies across models.}
        In the comparison of model pipelines, FHRFounder yielded a larger AUROC gain over the Clinical configuration than the best competing pipeline for caesarean delivery, low birthweight, HDP, GDM, and fetal sex (Table~\ref{tab:comparison}). A competing pipeline yielded a larger gain for multiple births. For preterm birth, the best competing pipeline matched the Clinical AUROC, while FHRFounder yielded a slightly lower AUROC. The evaluated pipelines differed in their inputs and preprocessing, so these results reflect differences across the full pipelines.
        
        \paragraph{The gain from adding FHR varies with its representation.}
        Adding 26 handcrafted FHR features to clinical characteristics yielded higher AUROC than the Clinical + FHR configuration for multiple births and preterm birth. The configuration using learned FHR representations yielded higher AUROC for the other five tasks (Table~\ref{tab:fhr_incremental_value}). For preterm birth, adding handcrafted features increased AUROC from 0.760 to 0.764. Across the seven tasks, at least one of the two FHR feature configurations yielded a higher AUROC point estimate than Clinical alone, with the larger gain coming from different representations depending on the task.
        
\begin{figure}[p]
            \centering
        
            \includegraphics[
                width=\linewidth
            ]{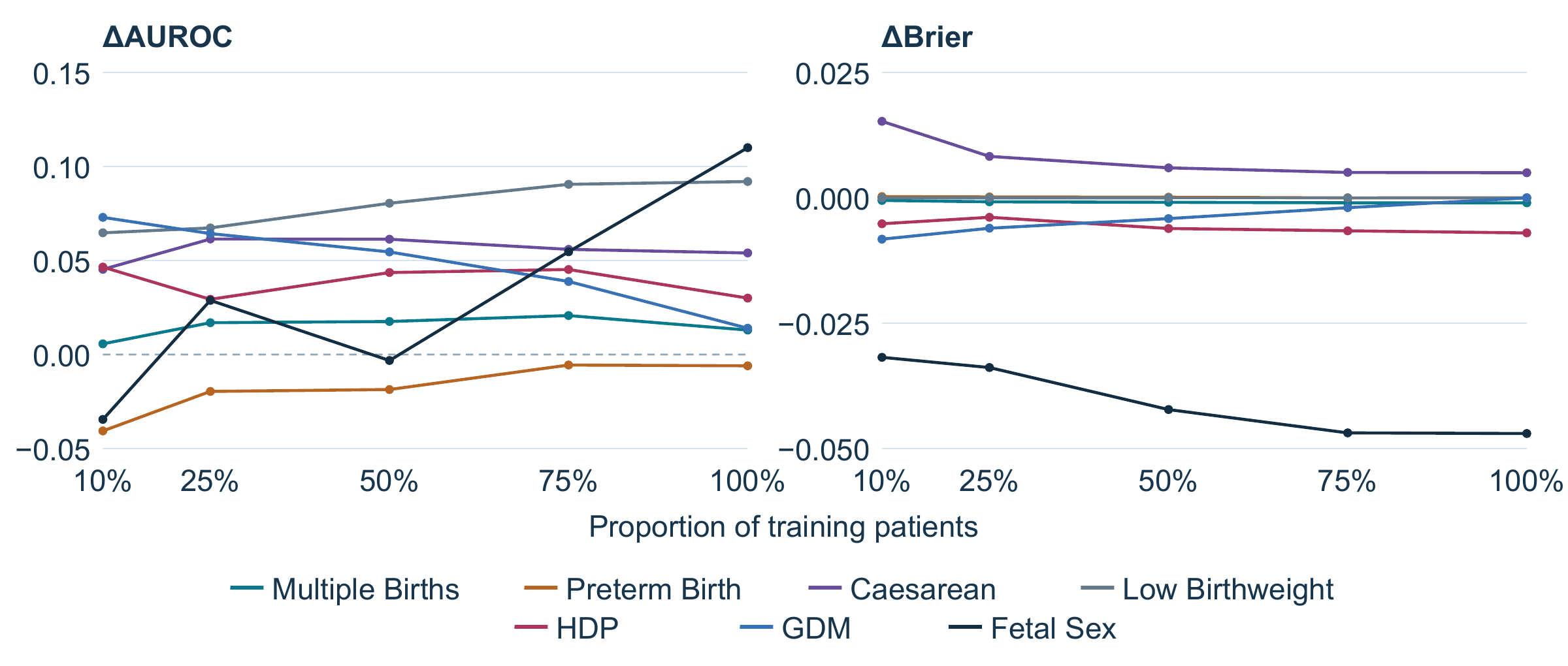}
            \par\smallskip
            \textbf{(a)}
        
            \par\medskip
        
            \begin{minipage}[b]{0.24\linewidth}
                \centering
                \includegraphics[width=\linewidth,height=0.14\textheight,keepaspectratio]
                    {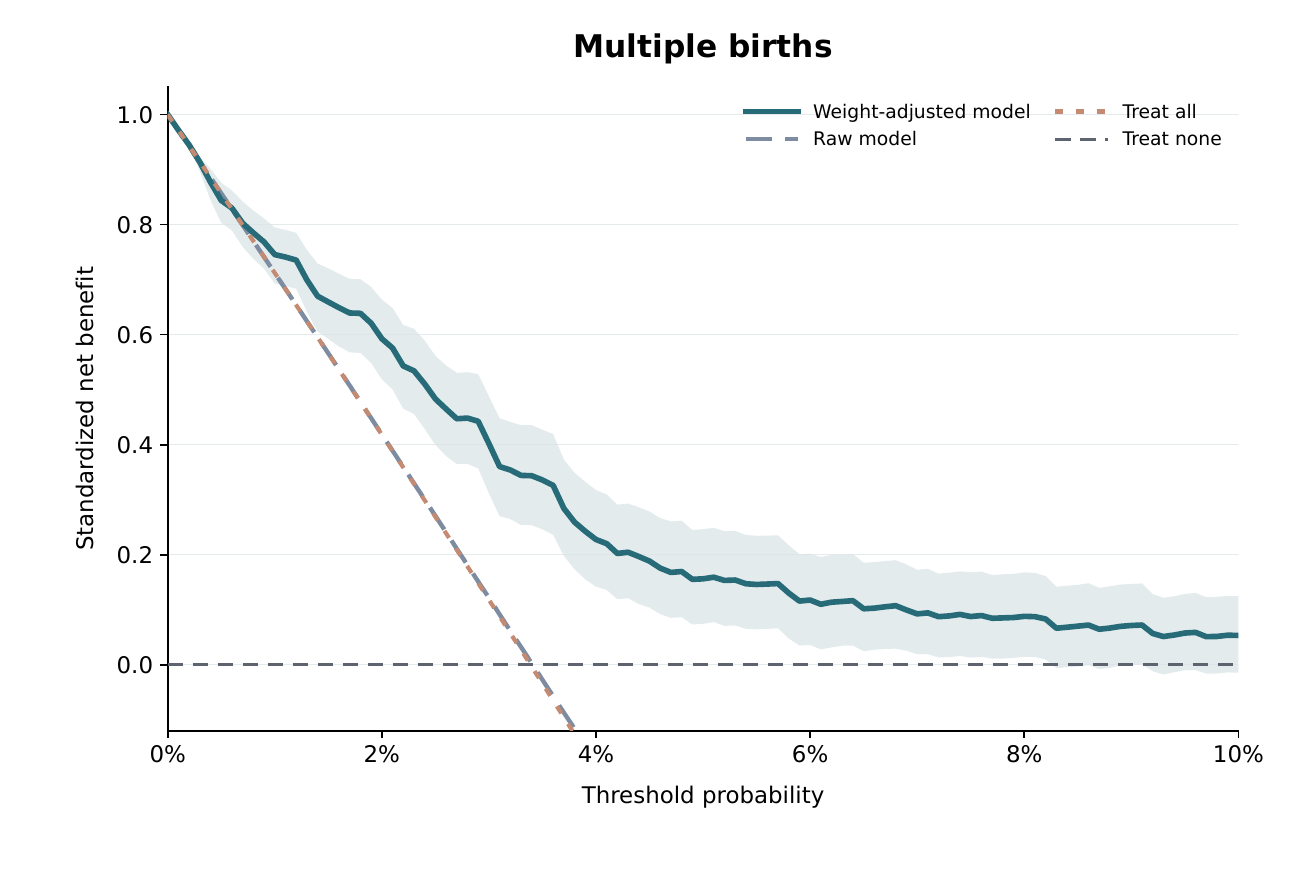}
                \par\smallskip\textbf{(b)}
            \end{minipage}\hfill
            \begin{minipage}[b]{0.24\linewidth}
                \centering
                \includegraphics[width=\linewidth,height=0.14\textheight,keepaspectratio]
                    {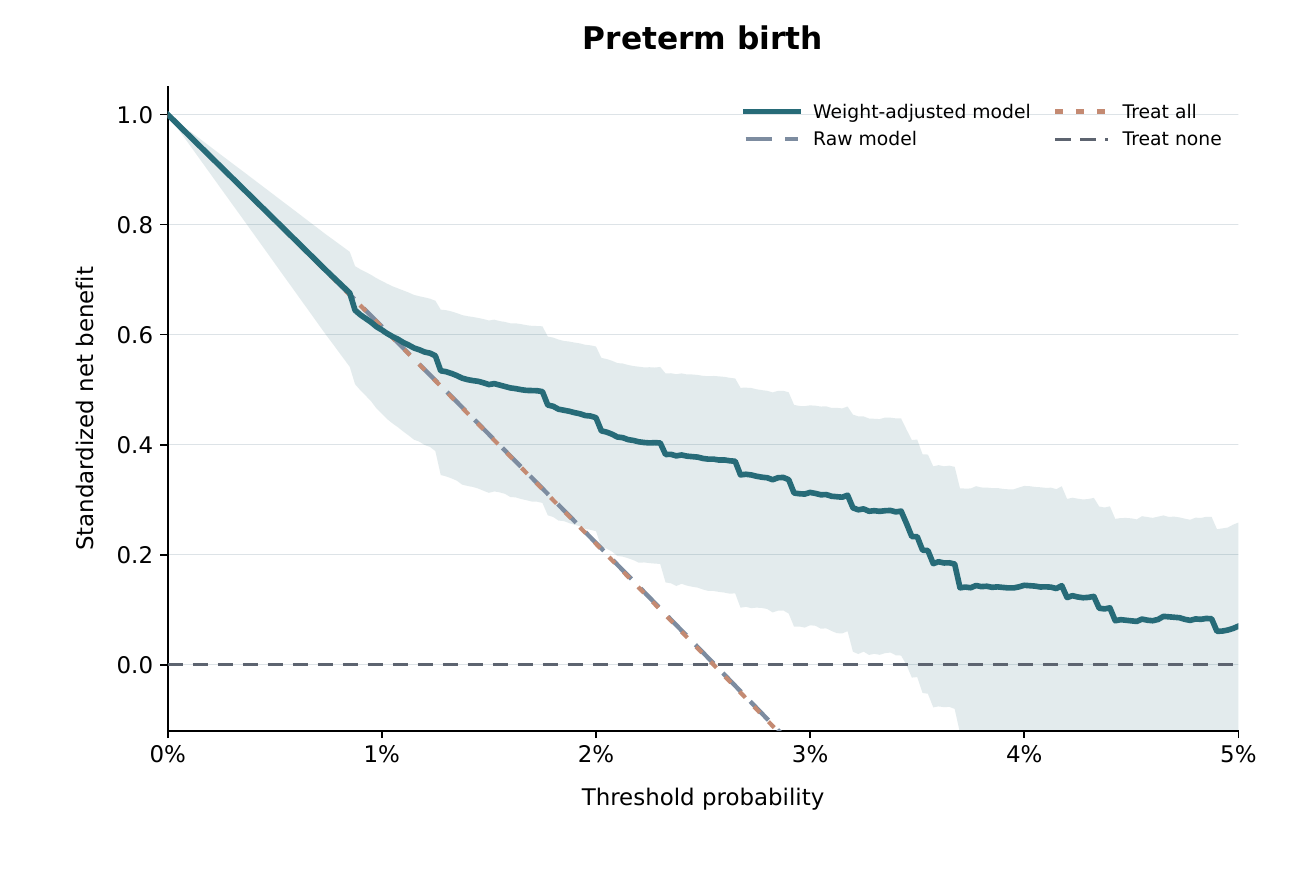}
                \par\smallskip\textbf{(c)}
            \end{minipage}\hfill
            \begin{minipage}[b]{0.24\linewidth}
                \centering
                \includegraphics[width=\linewidth,height=0.14\textheight,keepaspectratio]
                    {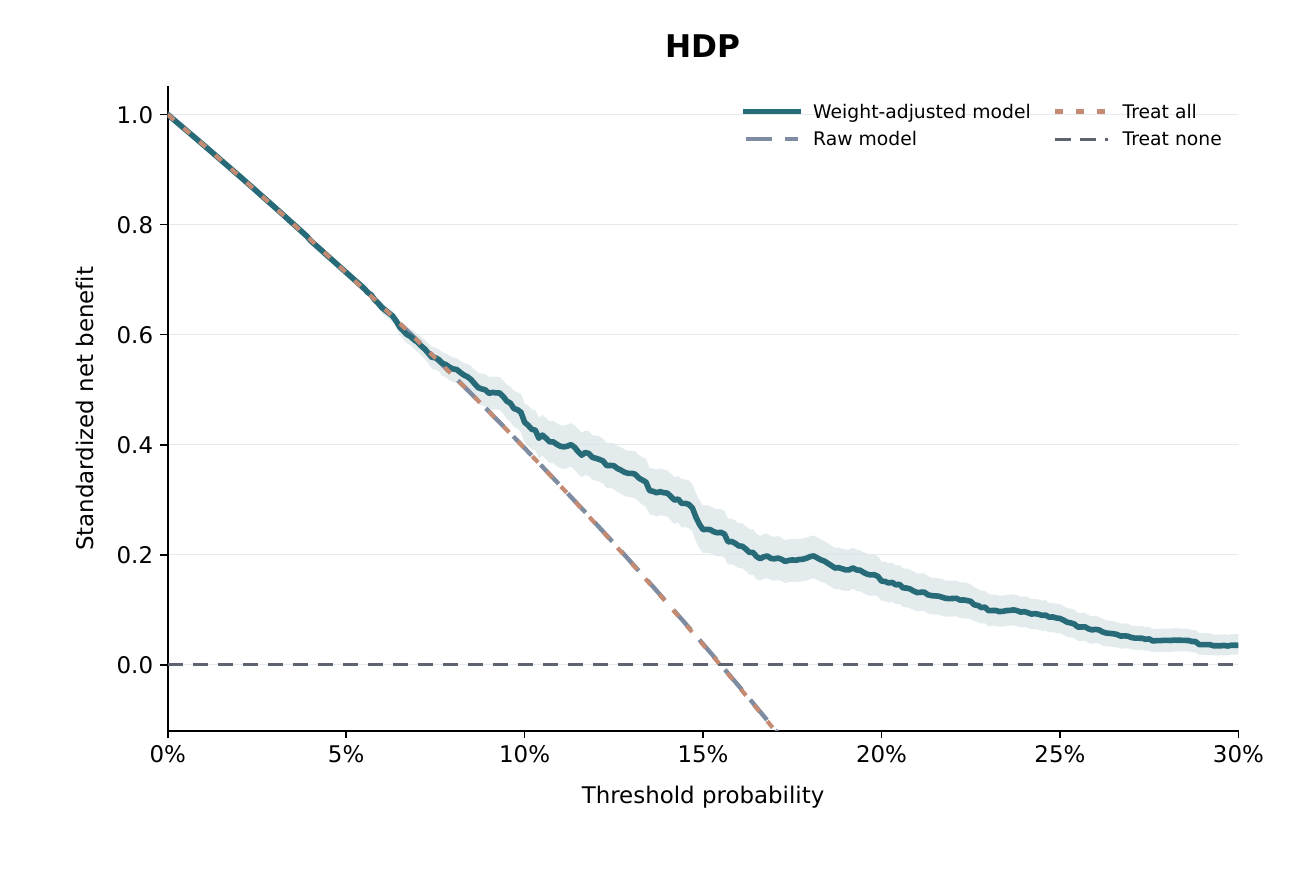}
                \par\smallskip\textbf{(d)}
            \end{minipage}\hfill
            \begin{minipage}[b]{0.24\linewidth}
                \centering
                \includegraphics[width=\linewidth,height=0.14\textheight,keepaspectratio]
                    {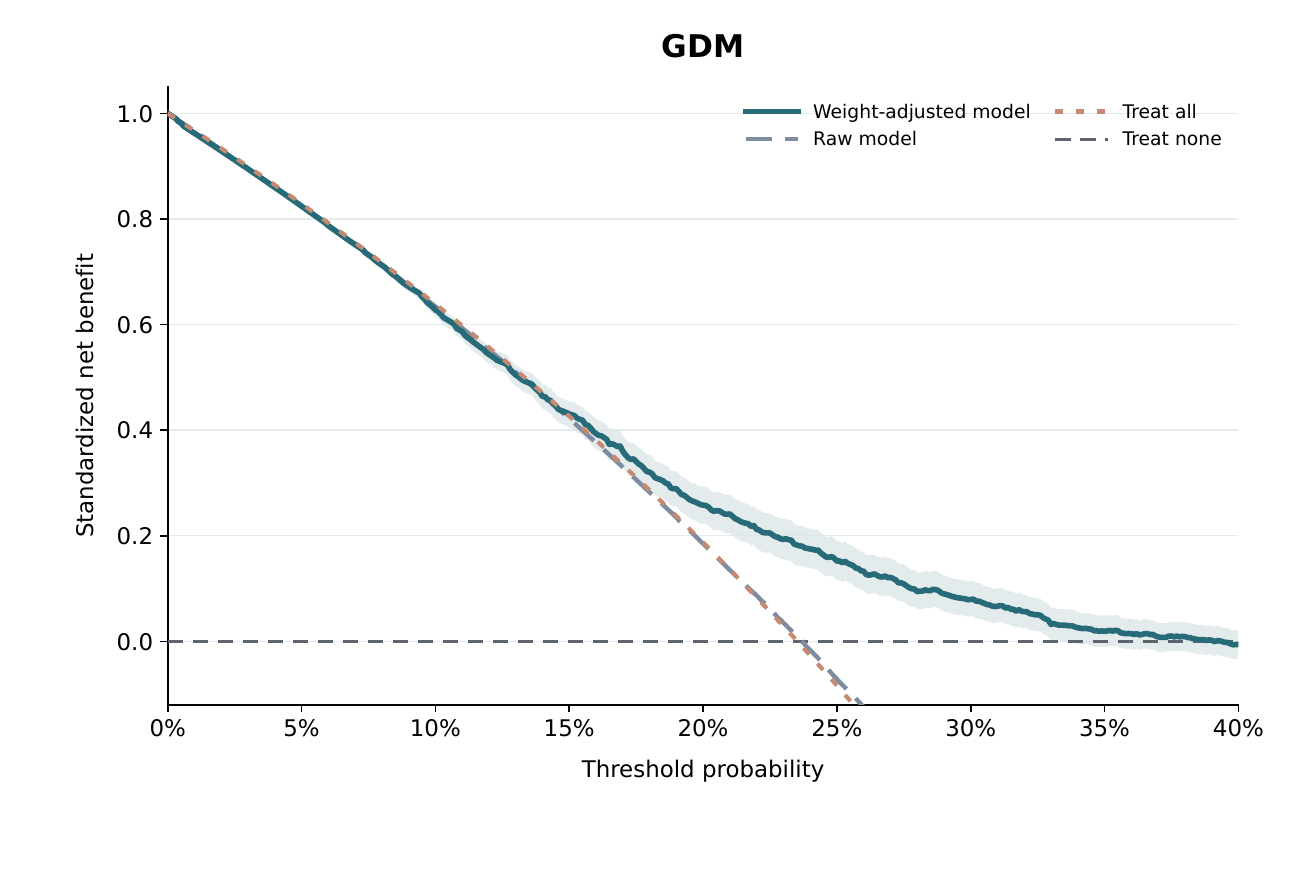}
                \par\smallskip\textbf{(e)}
            \end{minipage}
        
            \par\medskip
        
            \begin{minipage}[b]{0.48\linewidth}
                \centering
                \includegraphics[width=\linewidth,height=0.14\textheight,keepaspectratio]
                    {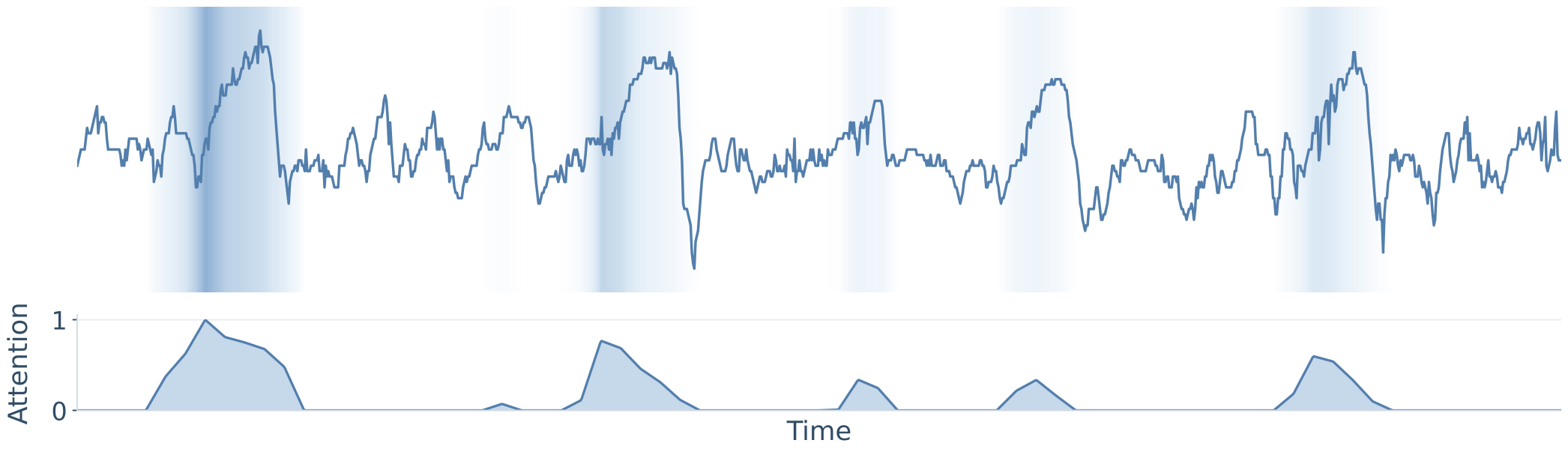}
                \par\smallskip\textbf{(f)}
            \end{minipage}\hfill
            \begin{minipage}[b]{0.48\linewidth}
                \centering
                \includegraphics[width=\linewidth,height=0.14\textheight,keepaspectratio]
                    {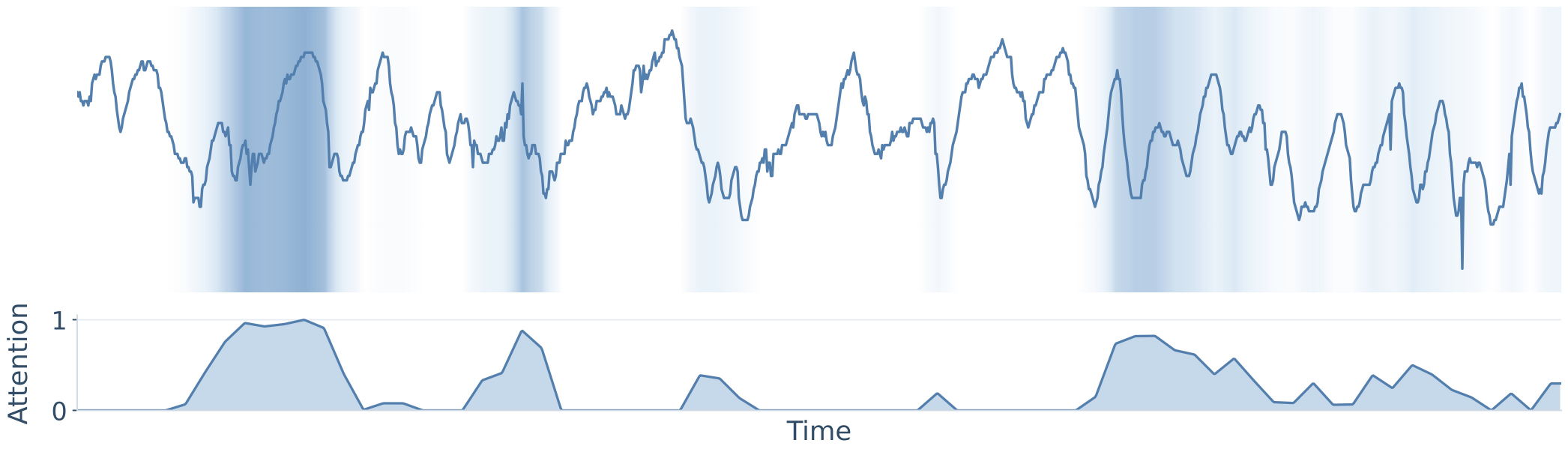}
                \par\smallskip\textbf{(g)}
            \end{minipage}
        
            \par\smallskip
        
            \begin{minipage}[b]{0.48\linewidth}
                \centering
                \includegraphics[width=\linewidth,height=0.14\textheight,keepaspectratio]
                    {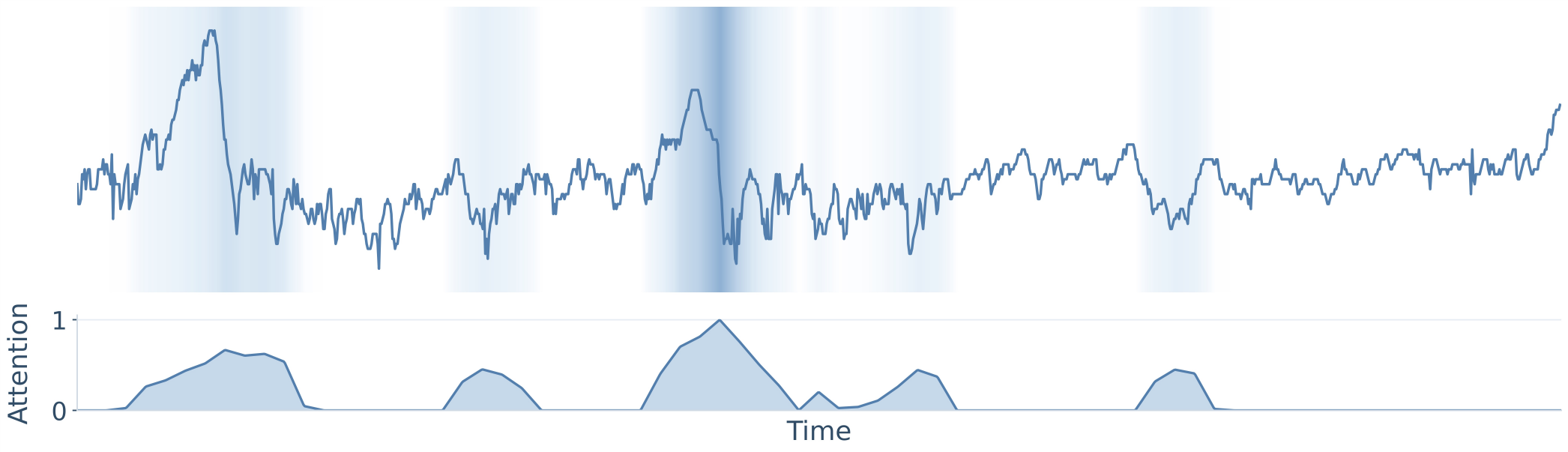}
                \par\smallskip\textbf{(h)}
            \end{minipage}\hfill
            \begin{minipage}[b]{0.48\linewidth}
                \centering
                \includegraphics[width=\linewidth,height=0.14\textheight,keepaspectratio]
                    {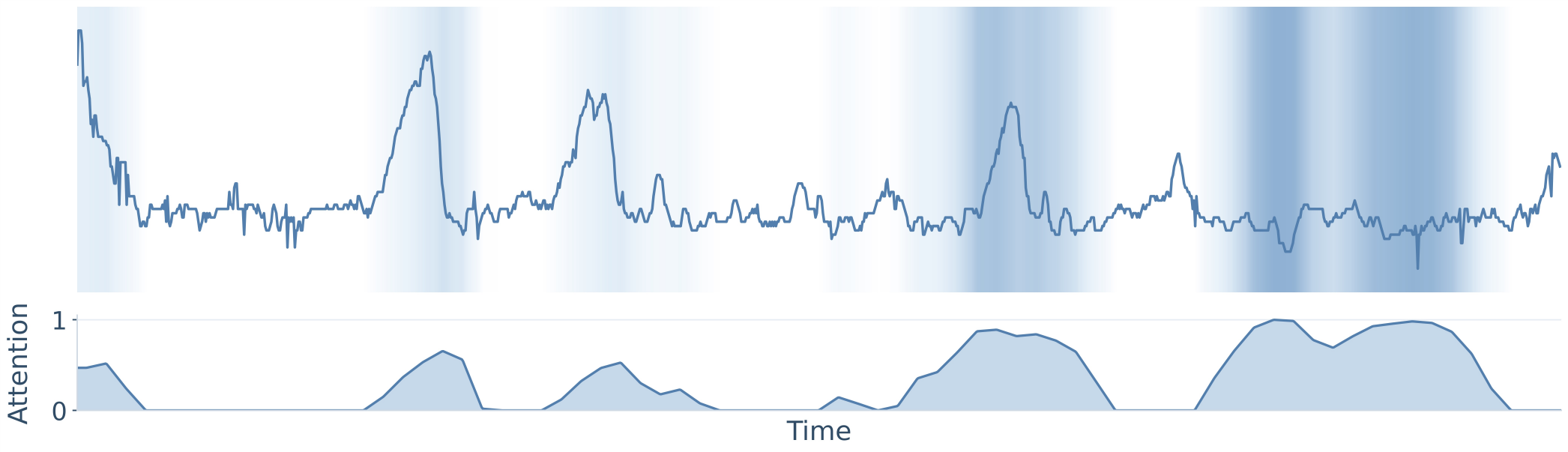}
                \par\smallskip\textbf{(i)}
            \end{minipage}
        
            \caption{Incremental predictive value, decision curves, and temporal attribution of FHRFounder.
            \textbf{a,} Differences in AUROC and Brier score between Clinical + FHR and Clinical across five training set sizes for seven classification tasks. Positive $\Delta$AUROC indicates better discrimination and negative $\Delta$Brier indicates better probabilistic accuracy. Estimates at 10\%, 25\%, 50\%, and 75\% are means across ten training subsets. The full-training estimates are based on a single fit per configuration.
            \textbf{b--e,} Standardized net benefit across threshold probabilities for multiple births, preterm birth, HDP, and GDM, respectively. Curves compare the raw and class-weight-adjusted model probabilities, alongside treat-all and treat-none strategies.
            \textbf{f--i,} Representative Grad-CAM examples from the test set. Each panel shows an FHR waveform, a temporal attribution map, and an attribution curve. Higher normalized scores indicate greater attribution to the model output.}
            \label{fig:fhr_increment_training_size}
        \end{figure}

        \paragraph{The FHR increment changes differently across tasks as training data increase.} 
        With validation and test cohorts held fixed within each task, the AUROC difference between Clinical + FHR and Clinical increased overall with training set size for fetal sex and low birthweight, while it varied little for multiple births (Figure~\ref{fig:fhr_increment_training_size}a). The AUROC difference became less negative for preterm birth, peaked at an intermediate training size for caesarean delivery, and declined as the training set grew for GDM. For HDP, the AUROC difference fluctuated across training sizes, with little change in the Brier score difference. For fetal sex, the reduction in Brier score with the combined configuration became larger overall as training size increased. Thus, the effect of increasing training size on the incremental predictive value of FHR varied by task and metric.

        \paragraph{Decision curve analysis and temporal attribution.}
        Decision curves compared the raw and class-weight-adjusted model probabilities with treat-all and treat-none strategies (Figure~\ref{fig:fhr_increment_training_size}b--e). For multiple births and preterm birth, the model curves retained positive standardized net benefit over part of the threshold range after the net benefit of the treat-all strategy fell to zero. For HDP and GDM, the model curves were close to the treat-all strategy at low thresholds and separated as the threshold increased. Their net benefit approached zero toward the upper end of the displayed threshold ranges. The raw and class-weight-adjusted curves were generally close across the four tasks.

        Grad-CAM maps for representative recordings highlighted the segments of the FHR trace that received the highest attribution scores (Figure~\ref{fig:fhr_increment_training_size}f--i). These examples illustrate how temporal attribution varies across individual predictions.

    \subsection*{Limits of FHR-based discrimination across training set sizes, representations, and models}

\begin{figure*}[p]
            \centering
        
            \begin{minipage}{0.80\textwidth}
                \centering
        
                \begin{subfigure}[b]{0.51\linewidth}
                    \centering
                    \includegraphics[width=\linewidth]{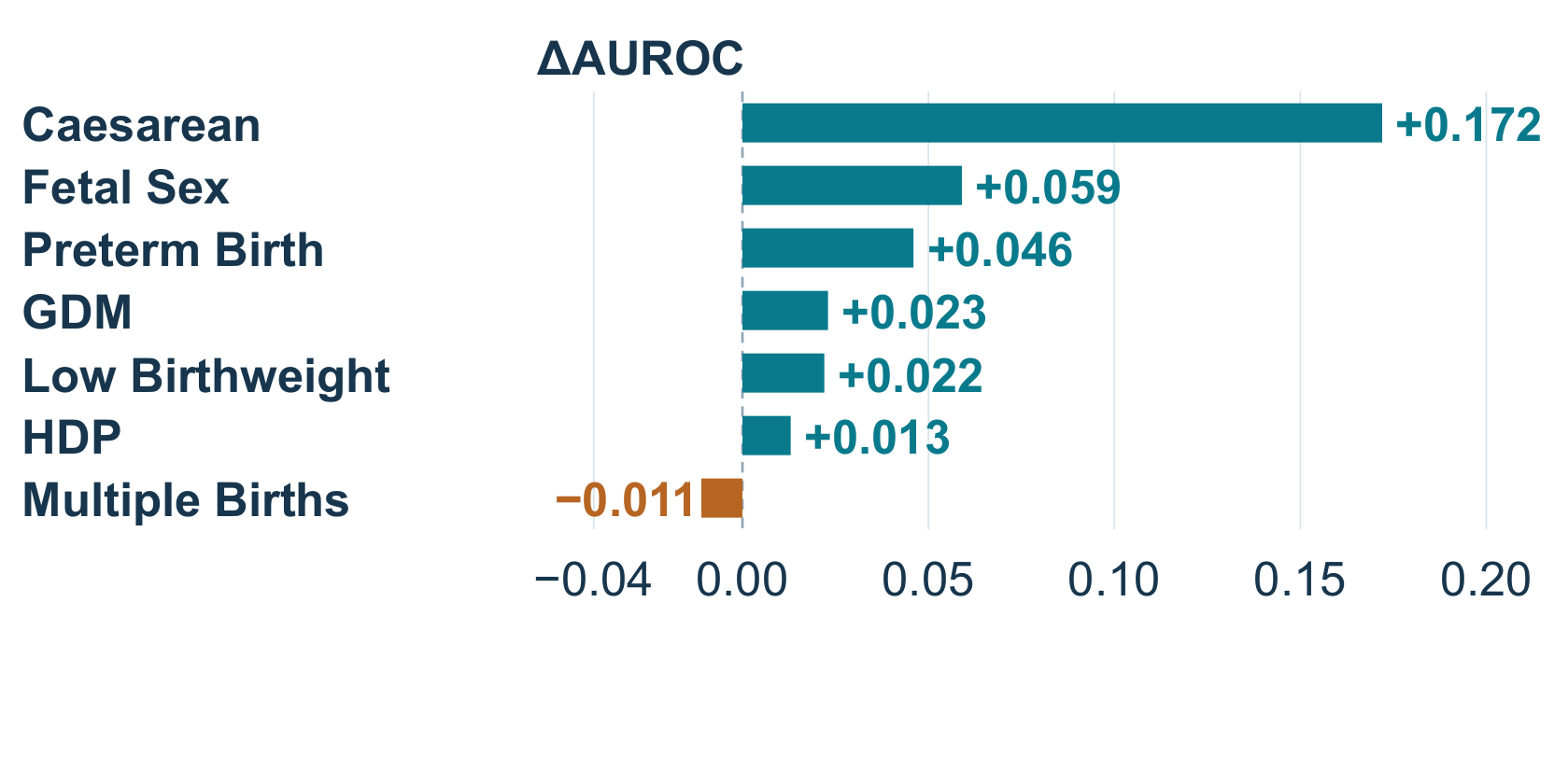}
                    \caption{Pretraining ablation across seven tasks.}
                    \label{fig:boundary_pretraining_ablation}
                \end{subfigure}\hfill
                \begin{subfigure}[b]{0.46\linewidth}
                    \centering
                    \includegraphics[width=\linewidth]{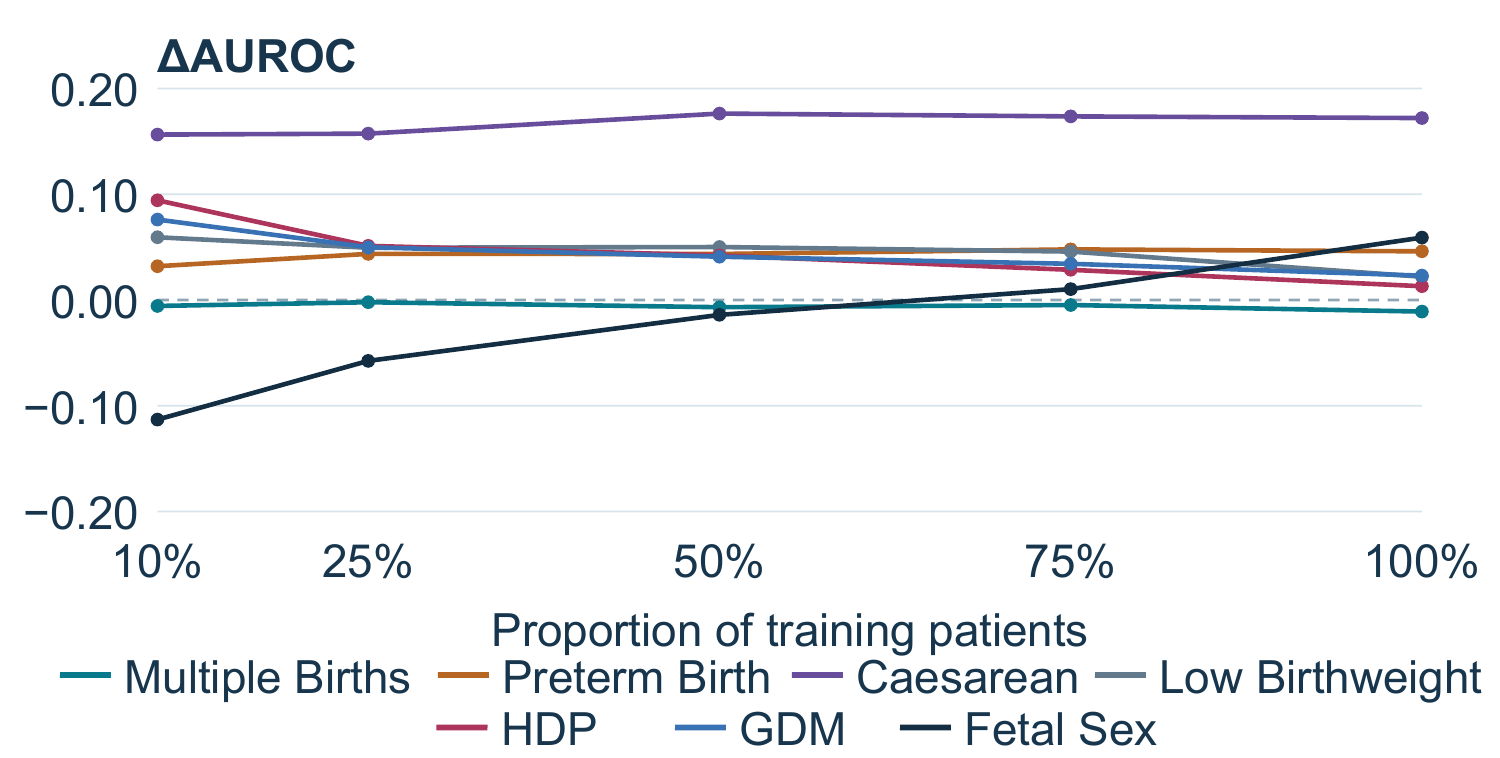}
                    \caption{Pretraining effects across training set sizes.}
                    \label{fig:pretraining_training_size}
                \end{subfigure}
        
                \par\medskip
        
                \begin{subfigure}[b]{\linewidth}
                    \centering
                    \includegraphics[width=\linewidth]{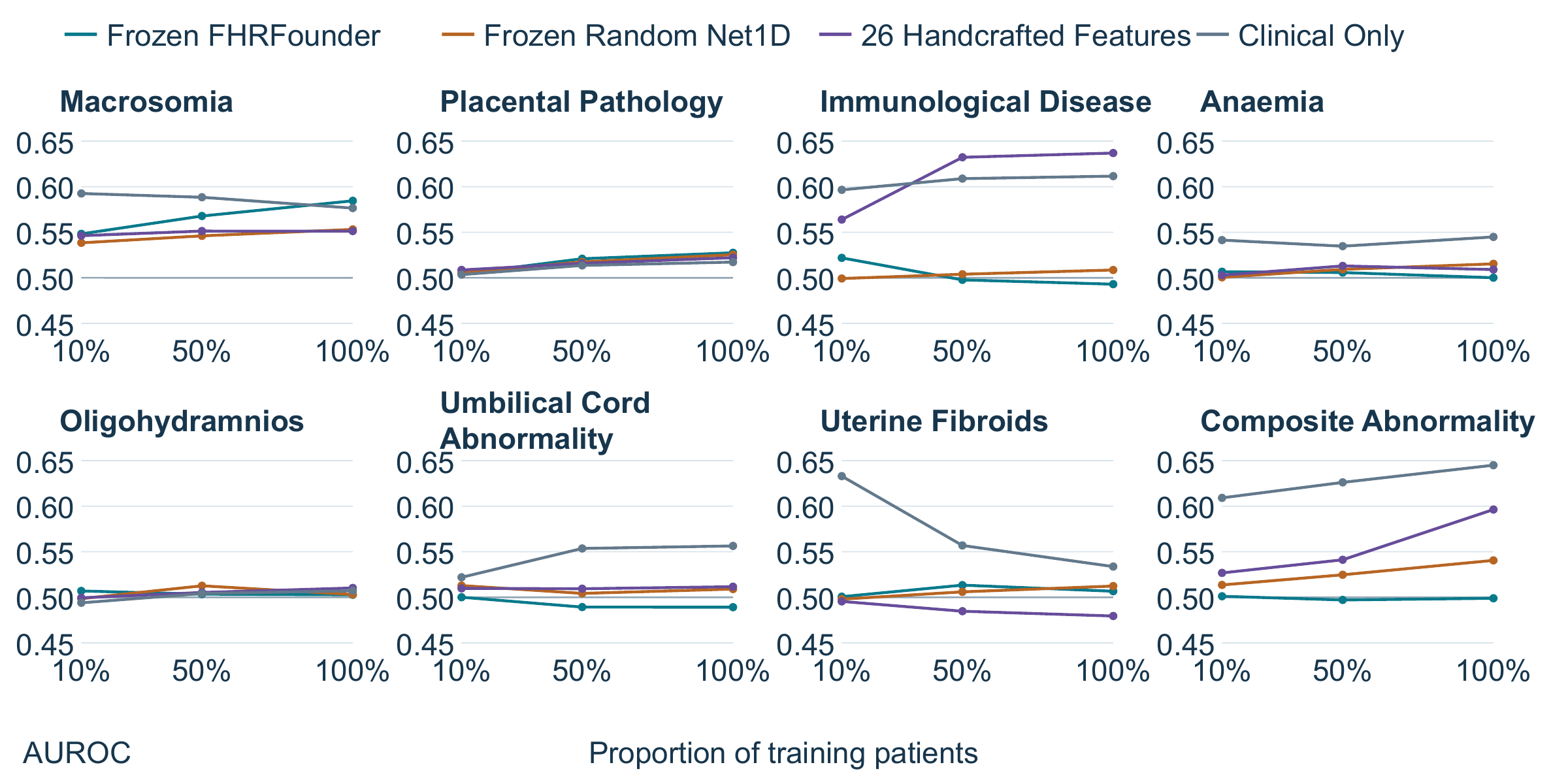}
                    \caption{Training size and input representation.}
                    \label{fig:boundary_learning_curves}
                \end{subfigure}
        
                \par\medskip
        
                \begin{subfigure}[b]{\linewidth}
                    \centering
                    \includegraphics[width=\linewidth]{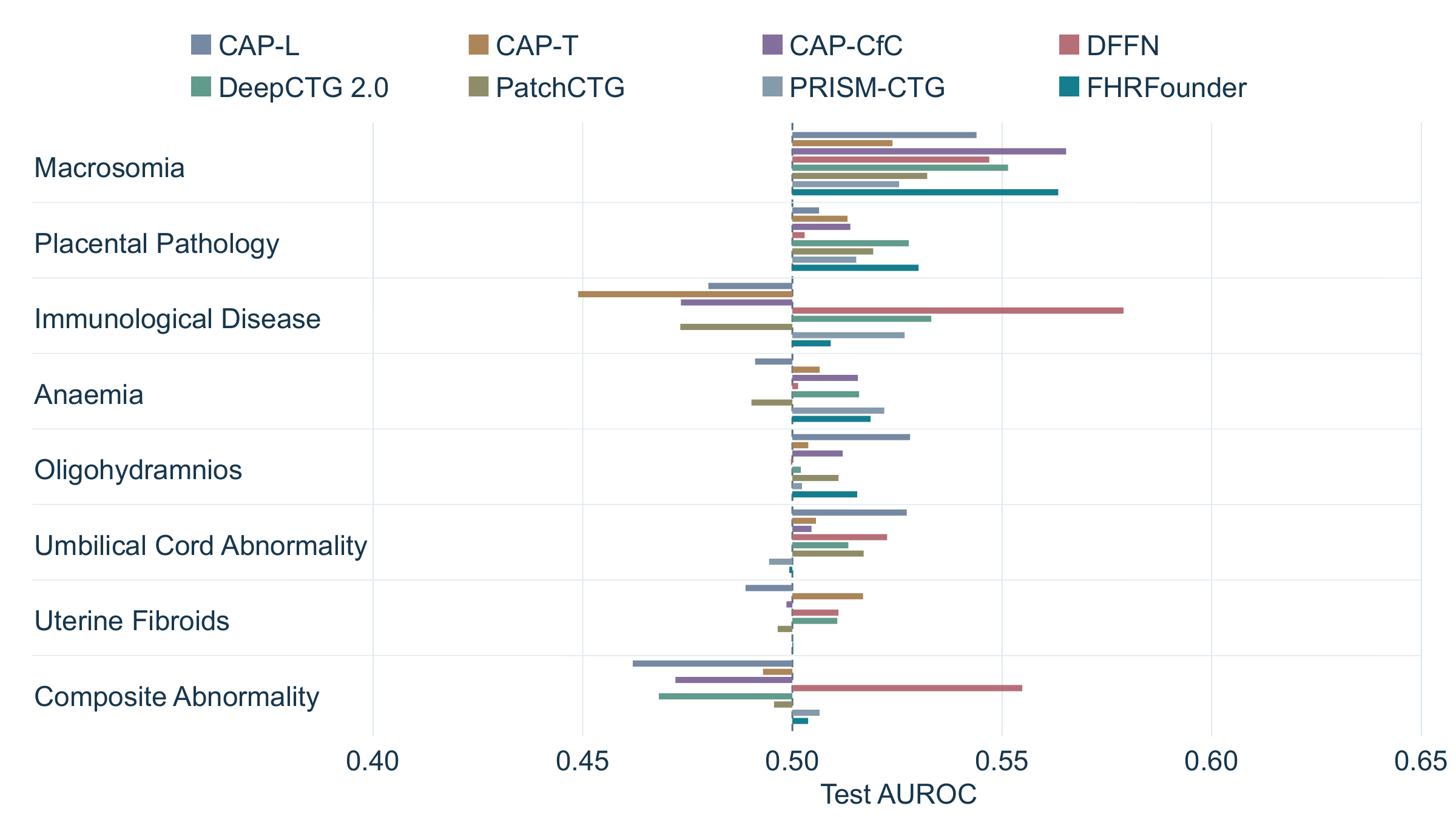}
                    \caption{Discrimination across models.}
                    \label{fig:boundary_model_auroc}
                \end{subfigure}
            \end{minipage}
        
            \caption{Limits of FHR-based discrimination across training set sizes,
            representations, and models.
            \textbf{(a)} AUROC with pretraining minus AUROC without pretraining.
            \textbf{(b)} The difference was evaluated across five training set sizes.
            \textbf{(c)} Test AUROC for three FHR representations and a clinical-only
            reference across eight tasks with limited initial discrimination.
            Validation and test cohorts were fixed within each task.
            \textbf{(d)} Test AUROC for eight models trained on the full training set.
            The dashed line marks chance-level discrimination (AUROC = 0.50).}
            \label{fig:fhr_information_boundary}
        \end{figure*}

        Pretraining improved discrimination in six of the seven representative tasks (Figure~\ref{fig:boundary_pretraining_ablation}). The largest AUROC gains were observed for caesarean delivery ($+0.172$), fetal sex ($+0.059$), and preterm birth ($+0.046$), while AUROC decreased slightly for multiple births ($-0.011$). In a separate comparison, the AUROC difference between pretrained and randomly initialized frozen encoders varied with training set size (Figure~\ref{fig:pretraining_training_size}). The difference increased with training size for fetal sex, remained relatively stable for caesarean delivery, and narrowed for low birthweight. The trends describe within-task changes across training sizes.
        
        With frozen FHRFounder representations, AUROC increased across the
        evaluated training set sizes for macrosomia and placental pathology.
        The other six tasks showed no sustained improvement with these
        representations. For immunological disease and the composite abnormality
        task, AUROC increased with training set size when using handcrafted FHR
        features, while the frozen FHRFounder representations showed no
        corresponding improvement (Figure~\ref{fig:boundary_learning_curves}).
        The effect of adding training data therefore varied across both tasks
        and FHR representations.
        
        Across FHRFounder and seven competing models trained on the full training set, the highest test AUROC for each of the eight tasks ranged from 0.517 to 0.579 (Figure~\ref{fig:boundary_model_auroc}). The best model varied by task, but discrimination remained close to chance for several outcomes, including anaemia, oligohydramnios, umbilical cord abnormalities, and uterine fibroids. Across the training sizes, representations, and models evaluated, the amount of discriminative information recovered from FHR was therefore limited for several tasks, with selective improvements depending on how the signal was represented.        

    \subsection*{Cross-dataset adaptation to CTG-derived FHR}
        
        On CTU-UHB ($n = 552$), FHRFounder achieved AUROCs of $0.789$ for fetal acidaemia detection (umbilical arterial pH $< 7.15$), $0.723$ for caesarean delivery, and $0.609$ for fetal sex identification (Figure~\ref{fig:downstream_evaluation}c). This evaluation used the FHR channel already present in the CTG recordings, with task-specific heads fitted on labeled CTU-UHB data. Detailed results are reported in Supplementary Table~5.
        
        These results show that the pretrained encoder can be adapted to multiple downstream tasks on CTU-UHB. Unlabeled CTU-UHB recordings were included in the pretraining corpus. Future studies will assess whether the encoder generalizes to CTG cohorts excluded from pretraining.
    
    \subsection*{Cross-modal adaptation to fetal electrocardiography and phonocardiography}

        FHRFounder supported downstream prediction from FHR sequences derived from both fetal electrocardiography (fECG) and fetal phonocardiography (fPCG) (Figure~\ref{fig:downstream_evaluation}c). We converted recordings from each modality into standardized FHR sequences and fitted dataset-specific prediction heads on the same frozen FHRFounder encoder. On the fECG-derived sequences from NIFEA DB ($n = 26$), the model achieved an AUROC of $0.644$ for fetal arrhythmia identification. On the fPCG-derived sequences from IIScFHSDB ($n = 60$), it achieved an AUROC of $0.682$ for abnormal pregnancy outcome identification. Detailed results are reported in Supplementary Table~5.
        
        These results provide preliminary evidence that a shared FHR representation can be reused across electrical and acoustic fetal monitoring after conversion to a common FHR time series. The small evaluation cohorts, particularly NIFEA DB, limit the precision of the estimates. Both datasets contributed unlabeled signals to pretraining, so the findings characterize adaptation to labeled tasks within these data sources.

\section*{DISCUSSION}

    By linking routinely collected fetal heart rate (FHR) recordings to diverse clinical phenotypes, we examined the predictive value of routine FHR monitoring across a broader range of maternal and fetal health tasks. FHRFounder, pretrained on approximately 270,000 standardized FHR sequences, provided a shared representation for clinical classification and regression of FHR statistical features. Adding FHR-derived information to routinely available clinical characteristics improved discrimination for several tasks. For others, FHR-based discrimination remained limited even with larger training sets and alternative representations and models. The same pretrained encoder also supported downstream adaptation using the FHR channel of intrapartum cardiotocography (CTG) and FHR sequences derived from fetal electrocardiography and fetal phonocardiography.

    Clinical characteristics describe the patient and the context of monitoring, while FHR records how fetal cardiac activity changes over time. These sources can be complementary. For caesarean delivery, for example, FHR alone provided little discrimination, yet adding FHR-derived information to clinical characteristics improved the ranking of cases. This gain may reflect fetal physiology, monitoring indications, or patterns of clinical management. Because the combined configuration includes CTGage-gap, the observed gain reflects the joint contribution of the learned FHR representation and the FHR-derived biomarker. The Brier score for caesarean delivery increased alongside AUROC, illustrating that better ranking can coexist with less accurate predicted probabilities. This distinction matters when a probability threshold determines whether a patient is referred for further assessment. Decision curves provide a threshold-specific view of potential net benefit, and Grad-CAM illustrates which parts of individual FHR recordings contributed to model predictions.

    The clearest evidence of a practical information boundary came from tasks that remained difficult after the amount of labelled training data, the FHR representation, or the model architecture was changed. Among the maternal conditions examined, model discrimination was generally weak. For anaemia and uterine fibroids, performance remained close to chance across the evaluated models, suggesting that routine FHR recordings contain little discriminative information for these conditions that the current approaches could recover. HDP and GDM showed modest gains when learned FHR information was added to clinical characteristics in the unified comparison, suggesting that limited standalone performance can coexist with complementary value in a combined model. Increasing training size helped the frozen representation for macrosomia and placental pathology, and handcrafted features performed better for immunological disease. These exceptions show that the amount of information recovered can depend on the task and representation \cite{zhang2026ecgomics}. The observed boundary is therefore specific to the monitoring windows, labels, training sizes, and models evaluated here.

    Standardizing recordings as FHR time series also enabled the same pretrained encoder to be reused with dataset-specific prediction heads. In the intrapartum CTG dataset, the encoder used the existing FHR channel. In the fetal electrocardiography and phonocardiography datasets, FHR was first derived from the recorded signals. This approach extends the use of FHR-based representations to monitoring technologies with limited labelled data and provides a basis for testing which signal properties support transfer across acquisition settings. The public datasets contributed unlabelled recordings to pretraining, and some adaptation cohorts were small. Independent evaluation in cohorts excluded from pretraining is needed to establish how well the encoder generalizes to unseen sources.

    This study has several limitations. The primary downstream evaluation was retrospective and based on a single clinical centre. Several outcomes had few positive patients, limiting the precision of performance estimates and the stability of comparisons across training sizes. The blinded assessment evaluated the visual plausibility of the GAN-imputed FHR traces. Its physiological fidelity and its effect on downstream prediction remain to be quantified, including whether restoration preserves clinically relevant FHR patterns. We did not conduct a sensitivity analysis of the signal restoration hyperparameters, so the robustness of the restored signals and downstream results to these settings remains unknown. Future work will assess signal restoration quantitatively across hyperparameter settings, validate the model in independent multicentre cohorts, and prospectively evaluate whether adding FHR improves decisions in prespecified clinical pathways.

\section*{METHODS}

    \begin{longtable}{cccc}
        \caption{Baseline Characteristics of the Study Population}
        \label{tab:baseline}\\
        \toprule
        Dataset & Characteristics & Mean $\pm$ SD & Count (\%) \\
        \midrule
        \endfirsthead
        
        \toprule
        Dataset & Characteristics & Mean $\pm$ SD & Count (\%) \\
        \midrule
        \endhead
        PKU People's Hospital\\
          & Age (years) & 33.0 $\pm$ 4.1 & --- \\
          & Gestational Age (days) & 257.2 $\pm$ 14.4 & --- \\
          & Pre-pregnancy BMI & 22.3 $\pm$ 3.6 & ---  \\

          & Abnormal & --- & 34,806 (97.2\%) \\
          & Pregnancy Diseases & --- & 33,802 (94.4\%) \\
          & Caesarean & --- & 21,112 (59.0\%) \\
          & Fetal Sex (male) & --- & 17,128 (52.1\%) \\
          & Umbilical Cord Abnormalities & --- & 13,848 (38.7\%) \\
          & Anaemia & --- & 12,546 (35.0\%) \\
          & GDM & --- & 7,688 (21.4\%) \\
          & Placental Pathology & --- & 5,600 (15.6\%) \\
          & Uterine Fibroid & --- & 5,175 (14.5\%) \\
          & HDP & --- & 4,840 (13.4\%) \\
          & Macrosomia & --- & 2,565 (7.2\%) \\
          & Immunological Disease & --- & 1,223 (3.4\%) \\
          & Multiple Births & --- & 1,096 (3.0\%) \\
          & Preterm Birth & --- & 805 (2.2\%) \\
          & Stillbirth & --- & 508 (1.4\%) \\
          & Neonatal Asphyxia & --- & 402 (1.1\%) \\
          & Polyhydramnios & --- & 250 (0.7\%) \\
          & Fetal Malformation & --- & 240 (0.7\%) \\
          & Fetal Distress & --- & 238 (0.7\%) \\
          & Low Birthweight & --- & 120 (0.3\%) \\
        \midrule
        JNU-CTG \\
          & Age (years) & 29.6 $\pm$ 4.3 & ---\\
          & Gestational Age (weeks)  & 39.2 $\pm$ 1.6 & --- \\
          & Vaginal delivery & --- & 17,384 (83.7\%) \\
          & Anaemia & --- & 3,510 (16.9\%) \\
          & Caesarean & --- & 3,385 (16.3\%) \\
          & GDM & --- & 3,323 (16.0\%) \\
          & Oligohydramnios & --- & 727 (3.5\%) \\
          & Meconium-stained Amniotic Fluid & --- & 582 (2.8\%) \\
          & HDP & --- & 249 (1.2\%) \\          
        \midrule
        CTU-UHB \\
          & Age (years) & 29.7 $\pm$ 4.5 & --- \\
          & Gestational Age (weeks)  & 40.0 $\pm$ 1.1 & --- \\
          & Birth Weight (g) & 3,400 $\pm$ 455 & --- \\
          & Umbilical Artery PH & 7.23 $\pm$ 0.1 & --- \\

          & Fetal Sex (male) & --- & 286 (51.8\%) \\
          & Induced Labor  & --- & 217 (39.3\%) \\
          & Abnormal Amniotic Fluid  & --- & 147 (26.6\%) \\
          & PH < 7.15 (Acidemia)  & --- & 113 (20.5\%) \\
          & Meconium-stained Fluid  & --- & 64 (11.6\%) \\
          & Labor Arrest (no progress)  & --- & 55 (10.0\%) \\
          & Non-cephalic Presentation  & --- & 53 (9.6\%) \\
          & Caesarean & --- & 46 (8.3\%) \\
          & Hypertension  & --- & 44 (8.0\%) \\
          & Diabetes  & --- & 37 (6.7\%) \\
          & Preeclampsia & --- & 17 (3.1\%) \\
        \midrule
        IIScFHSDB \\
          & Age (years) & 25.4 $\pm$ 4.0 & --- \\
          & Gestational Age (weeks) & 37.0 $\pm$ 2.2 & --- \\
          & Height (cm) & 156.0 $\pm$ 7.3 & --- \\
          & Weight (kg) & 67.5 $\pm$ 11.6 & --- \\
          & Gravidity & 2.5 $\pm$ 1.2 & --- \\
          & Parity & 0.8 $\pm$ 0.8 & --- \\
          & FHR (bpm) & 141.1 $\pm$ 7.6 & --- \\
          
          & Abdominal Pain & --- & 5 (8.3\%) \\
          & Reduced Fetal Movements & --- & 4 (6.7\%) \\
          & Hypertension & --- & 3 (5.0\%) \\
          & Gestational Diabetes & --- & 2 (3.3\%) \\
          & Thrombocytopenia & --- & 2 (3.3\%) \\
          & PROM & --- & 2 (3.3\%) \\
          & Anaemia & --- & 2 (3.3\%) \\
        \bottomrule
    \end{longtable}

    \subsection*{Datasets for FHRFounder}
        
        \begin{figure}[h] 
            \centering 
            \includegraphics[width=\textwidth]{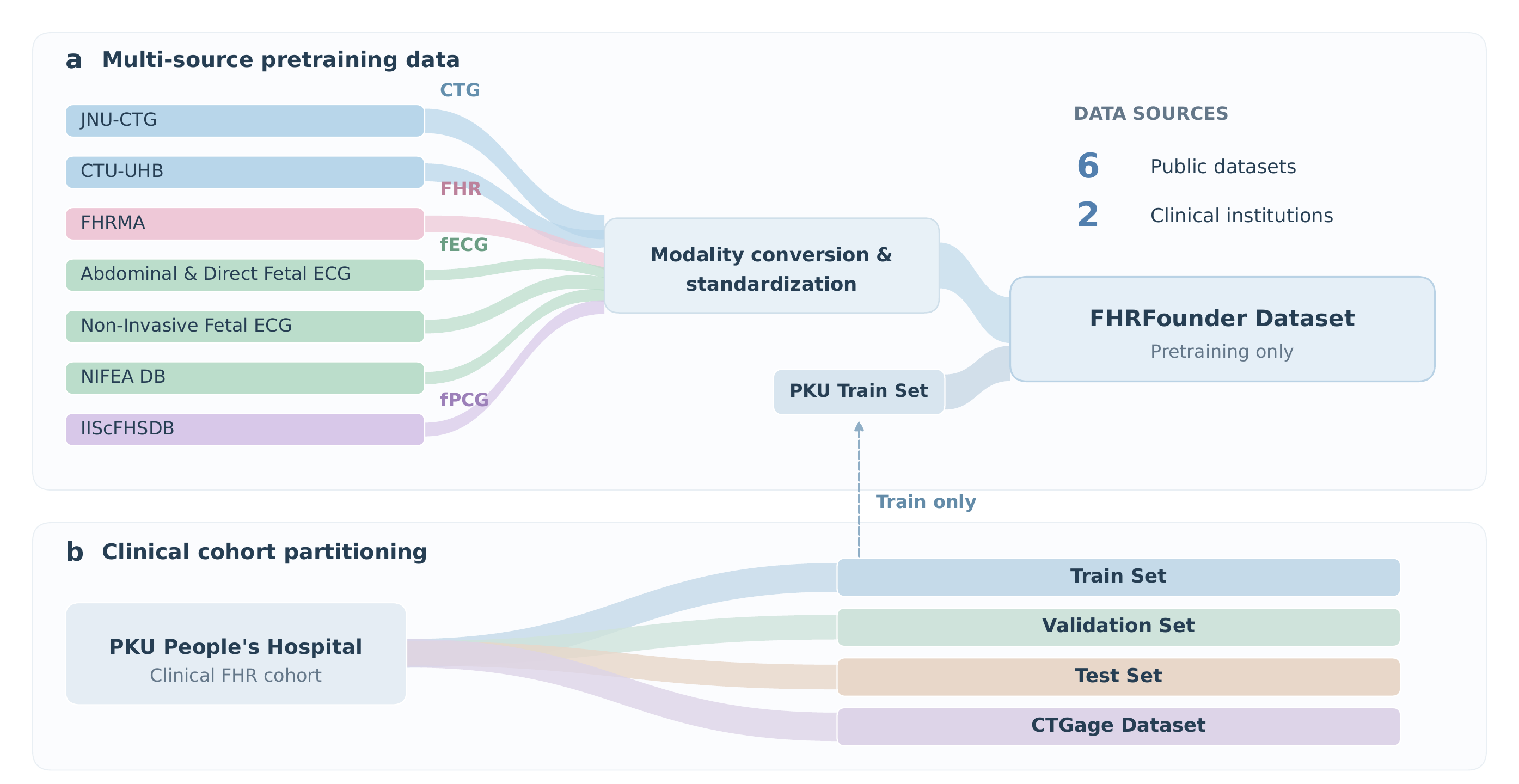} 
            \caption{Dataset composition and construction of the FHRFounder pretraining corpus. a, Data sources and pretraining corpus construction. Six publicly available datasets (CTU-UHB, n = 552; FHRMA, n = 290; IIScFHSDB, n = 60; NIFEA DB, n = 26; Abdominal and Direct Fetal ECG Database, n = 10; and Non-Invasive Fetal ECG Database, n = 55), together with the JNU-CTG dataset (n = 20,769), provide fetal monitoring signals spanning four modalities: cardiotocography (CTG), fetal heart rate (FHR), fetal electrocardiography (fECG) and fetal phonocardiography (fPCG). Following modality conversion and standardization, these data are integrated with the training subset of the private clinical dataset to construct the FHRFounder pretraining corpus. b, Partitioning of the private clinical dataset collected at Peking University People's Hospital (n = 61,140) into four subsets: training (n = 28,669), validation (n = 3,500), testing (n = 3,630) and CTGage (n = 25,341). Only the training subset contributes to the FHRFounder pretraining corpus, whereas the remaining subsets are retained for validation, testing and downstream evaluation. Flow widths are transformed to visually represent differences in dataset size and are not proportional to the original record counts.} 
            \label{fig:datasets} 
        \end{figure}

        The private dataset of this study covers detailed obstetric information collected from Peking University People's Hospital from 2018 to 2022, aiming to provide comprehensive data support for fetal health assessment and research on adverse pregnancy outcomes. The dataset contains 61,140 FHR signals from 11,385 subjects, and data are collected at a frequency of 4 Hz, with each data point representing a fetal heartbeat value. This dataset was collected without any preprocessing steps and maintains the integrity of the original data. Each record also includes detailed information of the pregnant woman, pregnancy monitoring data, delivery situation, and neonatal health indicators. This study was approved by the Institutional Review Board of Peking University People's Hospital (approval number 2022PHB169-001). Due to the retrospective nature of the study and the use of anonymized patient data, the need for informed consent was waived by the Institutional Review Board. This study adhered to the Declaration of Helsinki.

        The basic information in this dataset includes maternal age, gestational weeks, monitoring time, case number, and discharge diagnosis. The maternal age ranges from 15 to 54 years, with a mean age of approximately 33 years. These variables support patient screening and timeline calibration for subsequent analytical experiments. Additionally, the dataset records fetal adverse outcomes including fetal malformation, fetal distress, neonatal asphyxia, and low birthweight, which enable comprehensive evaluation of neonatal health status and corresponding clinical risk stratification. For preterm birth prediction, outcome labels were defined according to gestational age at delivery, with preterm birth defined as delivery before 37 completed weeks of gestation. To ensure that predictions were made before the gestational threshold defining the outcome, the revised preterm validation and test cohorts were restricted to recordings acquired before 37 completed weeks of gestation, using identical gestational-age eligibility criteria for positive and negative samples; the original training cohort was unchanged. Labor status and delivery date were not verified in the available analysis data, so exclusion of recordings during labor or on the day of delivery cannot be claimed. The interval between FHR acquisition and delivery varied across recordings. For individuals with multiple FHR recordings, each recording was linked to its corresponding pregnancy outcome. All recordings from the same individual were assigned to the same data partition to prevent patient-level data leakage. Furthermore, maternal health conditions were fully documented. Collectively, these multidimensional records support systematic assessment of both maternal and fetal conditions, with detailed data distributions presented in Table \ref{tab:baseline}.

        JNU-CTG is based on the clinical data collected by the First Affiliated Hospital of Jinan University from 2019 to 2022. The JNU-CTG dataset from Jinan University includes 30-minute continuous CTG records from 12,606 different pregnancies, totaling 20,769 records, with an average of 1.65 records per pregnancy. Among all the included pregnancies, 59.4\% provided only one CTG record, while the remaining pregnancies provided multiple records during routine prenatal monitoring. Fetal monitoring was performed using commercially available clinical CTG systems (LM-F0, LM-F1B, LM-F3, and LM-F5) equipped with external Doppler ultrasound transducers for fetal heart rate (FHR) acquisition and tocodynamometry (UC) transducers for uterine contraction monitoring. Raw CTG signals were exported from the hospital information system as JSON files containing hex-encoded FHR and UC waveform values sampled at a constant frequency of 4 Hz. This dataset represents the regular tertiary medical obstetrics and gynecology population. The average maternal age was 29.55 ± 4.27 years, and the average gestational age at CTG examination was 39.22 weeks. This study has been approved by the Ethics Committee of the First Affiliated Hospital of Jinan University (Approval Number: JNUKY-2022-018). Given that the study adopts a retrospective design and uses completely anonymous clinical data, the ethics committee has waived the requirement for informed consent.

        This study integrated a total of six public datasets, covering four main acquisition modalities of fetal heart rate monitoring: CTG, FHR, fECG, and fPCG. Firstly, the CTU-UHB dataset is the most widely used public benchmark dataset in the field of in-utero CTG analysis, containing 552 in-utero CTG records and corresponding umbilical artery blood gas analysis results \cite{chudavcek2014open}. Secondly, in the fECG modality, this study utilized three public datasets. The Abdominal and Direct Fetal ECG Database contains recordings from five participants of synchronized non-invasive abdominal and scalp direct fECG records, providing high-precision fetal heart beat annotations as a reference standard \cite{jezewski2012determination}. The Non-Invasive Fetal ECG Database includes widely used abdominal fECG records \cite{goldberger2000physiobank}. The Non-Invasive Fetal ECG Arrhythmia Database (NIFEADB) focuses on cases of fetal arrhythmia and contains 26 fECG records \cite{behar2019noninvasive}. In the fPCG modality, this study adopted the Indian Institute of Science Fetal Heart Sound Database (IIScFHSDB), which contains 60 fPCG records collected in hospital environments, with a sampling frequency of 2 kHz, aiming to provide real-scenario data including clinical noise for the development of FHR signal processing algorithms \cite{PhysioNet-fetalheartsounddata-1.0}. Additionally, the Fetal Heart Rate Morphological Analysis (FHRMA) dataset contains FHR recordings with expert annotations of the baseline, accelerations, and decelerations \cite{boudet2024fetal}. We used the preprocessed FHR waveforms for self-supervised pretraining without using the expert annotations \cite{fridman2026foundation}.
        
        The clinical dataset from Peking University People's Hospital was partitioned at the patient level into training (28,669 recordings), validation (3,500 recordings), testing (3,630 recordings) and CTGage (25,341 recordings) subsets, as illustrated in Figure \ref{fig:datasets}. Patient-level partitioning was performed before sliding-window segmentation, ensuring that all recordings and derived sequences from the same individual remained within the same subset. Only the training subset was included in the FHRFounder pretraining corpus, together with JNU-CTG and the six public datasets. Following modality conversion, signal standardization and sliding-window segmentation, approximately 270,000 FHR sequences were constructed for self-supervised pretraining.
        
        The generative signal restoration model was trained exclusively on data permitted for model training. The data used to train the CTGage model were also kept separate from the FHRFounder test set. For the cross-modal adaptation experiments, the public datasets used for downstream evaluation had previously contributed unlabeled FHR sequences to the pretraining corpus, including recordings subsequently used for downstream testing. Therefore, these experiments were designed to investigate the feasibility of adapting a shared pretrained FHR encoder across acquisition modalities rather than to establish independent external generalization.
        
    \subsection*{Data preprocessing for pretraining}

        \subsubsection*{Modality conversion and FHR standardization}
            
            The publicly available datasets included in this study cover various modalities such as CTG, fECG, and fPCG, and need to be uniformly converted to generate standardized FHR time series signals before they can be used for the pretraining of the base model. For fECG signals, since the amplitude of the maternal electrocardiogram signal is much stronger than that of the fetus, FastICA independent component analysis is first used to separate the fetal electrocardiogram component from the mixed signal. Through the channel correlation minimization screening strategy, the pure fECG is automatically extracted. Then, discrete wavelet soft threshold denoising and RLS adaptive filtering are used to further suppress residual noise. Finally, the GQRS professional QRS detection algorithm is used to locate the R peak and calculate the FHR. For fPCG signals, baseline correction is first performed using a 4th-order Butterworth bandpass filter and median filtering. Then, the heart sound envelope is extracted using Hilbert transform. The heart rate period is estimated through the method of sliding window frame and cross-correlation function and FFT frequency domain dual verification. Finally, the physiological range of 80–180 bpm is limited to generate the FHR time series \cite{bhaskaran2022heart}. Following the conversion of signals from different acquisition modalities, standardized one-dimensional FHR sequences were obtained as a common physiological input for representation learning.

        \subsubsection*{FSQI signal quality index screening}
            
            To ensure the quality reliability of the pretraining data, this study quantitatively evaluated and screened the FHR signals using the Fetal Signal Quality Index (FSQI) \cite{wang2023signal}. The FSQI employs a sliding window strategy (window length of 60 seconds, step size of 4 seconds, sampling rate of 4 Hz) to conduct multi-dimensional quality assessment of the signals within each window, taking into account abnormal features such as the mean deviation from the physiological range (80–200 bpm), the minimum value being lower than 60 bpm, and the ratio of the maximum value to the minimum value exceeding 1.5. The quality status of each window is marked and the abnormal score is accumulated. A score of 50 is set as the threshold for distinguishing between high-quality and low-quality segments, that is, segments with an abnormal cumulative score not exceeding 50 are judged as high-quality, otherwise they are classified as low-quality and need to enter the repair process.

        \subsubsection*{Low-quality graded restoration}
            
            For low-quality segments identified by FSQI, we adopted a graded restoration strategy based on segment duration, using 15 seconds as the threshold. Short low-quality segments ($\leq$15 seconds) were repaired using a combination of Prophet-based time-series estimation and linear interpolation. Specifically, the surrounding high-quality FHR observations were used to estimate the local signal trend, followed by interpolation to complete the missing interval. For long low-quality segments (>15 seconds), where interpolation alone may inadequately represent FHR fluctuations, we employed a physiology-informed generative adversarial network (GAN). The GAN incorporates FHR-derived statistical features to guide candidate waveform generation, and the generated values are inserted into the low-quality regions while preserving the observed signal outside these regions.

        \subsubsection*{Physiology-informed GAN for long low-quality segments}
            
            To address prolonged low-quality segments (>15 seconds) in FHR recordings, we developed a physiology-informed generative adversarial network (GAN) that incorporates FHR-derived statistical features to guide signal generation. The generator employs a fully connected neural network, integrating random noise with three statistical features: the mean, standard deviation, and mean absolute successive difference of the FHR signal. Through successive fully connected layers, the generator produces a candidate FHR waveform. The discriminator consists of four one-dimensional convolutional layers, followed by adaptive average pooling and fully connected layers, with statistical features incorporated into the discrimination process.
            
            The model is trained using a Wasserstein-style adversarial objective with gradient penalty regularization and an output-range regularization term. The generator and discriminator are optimized using Adam with alternating updates and gradient clipping to improve training stability. During signal completion, the generated waveform is combined with the original recording using a binary mask, replacing only the low-quality region while preserving the observed signal outside the mask. This approach provides a generative strategy for completing prolonged low-quality FHR segments and reducing the need to discard recordings containing substantial signal degradation. Restored segments were assessed by visual inspection of the FHR traces.

            To assess the visual plausibility of GAN-imputed FHR recordings, two obstetricians independently reviewed 60 FHR traces, comprising 30 real and 30 GAN-imputed recordings. The source of each trace was withheld from the reviewers. Each reviewer classified each trace as real or GAN-imputed and rated their confidence on a five-point scale. For each reviewer, we calculated the overall classification accuracy and the proportion of GAN-imputed traces incorrectly classified as real.
    
    \subsection*{Self-supervised contrastive pretraining based on multi-source data}
        
        To study the general physiological characteristics of the FHR signal, this research employs the SimCLR framework for self-supervised contrastive pretraining. The encoder uses Net1D as the backbone network \cite{hong2020holmes}, which is a one-dimensional convolutional neural network based on a ResNet variant, using sequential convolutional blocks with residual connections \cite{he2016deep}. This enables the signal to be directly transmitted while bypassing some layers, which helps alleviate the gradient vanishing problem in deep networks and improve training stability. Additionally, Net1D introduces the Squeeze-and-Excitation module \cite{hu2018squeeze}, which adaptively re-adjusts channel weights to enhance the network's ability to focus on important features and can dynamically adjust the importance of feature channels, thereby improving the model's feature extraction capability. Finally, the encoder outputs a 128-dimensional feature vector. On top of the encoder, a projection head with two fully connected layers is constructed to map the features to the contrast loss space. 

        Data augmentation employed a combination of amplitude scaling and Gaussian noise addition. For each sample, a random scaling factor was uniformly sampled from $[0.95, 1.05]$, and Gaussian noise with standard deviation equal to $1\%$ of the original signal's standard deviation was added. During training, each sample was independently augmented twice to generate positive pairs, while negative pairs consisted of other samples within the same batch. The contrastive loss used the NT-Xent (Normalized Temperature-scaled Cross Entropy Loss) function. For a batch of $N$ samples, yielding $2N$ augmented views, the loss for a positive pair $(i, j)$ is defined as:

        $$
        \ell_{i,j} = -\log \frac{\exp(\text{sim}(\mathbf{z}_i, \mathbf{z}_j) / \tau)}{\sum_{k=1}^{2N} \mathbb{1}_{[k \neq i]} \exp(\text{sim}(\mathbf{z}_i, \mathbf{z}_k) / \tau)}
        $$
        
        where $\text{sim}(\mathbf{u}, \mathbf{v}) = \mathbf{u}^\top \mathbf{v} / \|\mathbf{u}\| \|\mathbf{v}\|$ denotes cosine similarity, $\tau = 0.5$ is the temperature parameter, and $\mathbb{1}_{[k \neq i]}$ is an indicator function that excludes the anchor sample itself. The total loss is averaged over all positive pairs in the batch:
        
        $$
        \mathcal{L}_{\text{NT-Xent}} = \frac{1}{2N} \sum_{i=1}^{2N} \ell_{i, j(i)}
        $$

        The pretraining data integrates multi-source heterogeneous FHR signals, including high-quality FHR sequences that have been screened by FSQI and restored by GAN, as well as standardized FHR time series records generated from fECG and fPCG conversions. Sliding-window-based data augmentation was applied during dataset construction. All signals are uniformly cropped to 1,200 time points (corresponding to a 5-minute window), and are normalized to the range of [0, 1] using minimum-maximum normalization. The final pretraining dataset consists of nearly 270,000 samples, covering diverse fetal heart monitoring scenarios with different gestational weeks and clinical outcomes. 

        The training was conducted using the Adam optimizer (with a learning rate of $1\times 10^{-4}$), a batch size of 128, and was carried out for a total of 200 rounds. Mixed-precision training was employed to accelerate and save memory. The encoder weights were saved every 10 rounds, and the final best model was saved for downstream task adaptation. Through this self-supervised contrastive pretraining, the model was able to learn the general representation of FHR signals without labels, laying the foundation for efficient adaptation to subsequent downstream tasks involving FHR sequences from heterogeneous acquisition modalities.
    
    \subsection*{Downstream task adaptation}

        After self-supervised pretraining, the pretrained Net1D encoder was transferred to multiple downstream tasks. During downstream adaptation, all parameters of the pretrained encoder were frozen, and task-specific prediction heads were trained using the 128-dimensional FHR representations extracted by the encoder.

        In the deep-learning Clinical + FHR configuration, clinical covariates were combined with the learned FHR embedding and CTGage-gap. CTGage-gap is an FHR-derived biomarker calculated as the difference between gestational age estimated from FHR by a deep learning model and clinical gestational age at monitoring. It was included as an additional feature alongside the FHR embedding.

        For the issue of class imbalance, for binary classification tasks, we used BCEWithLogitsLoss with positive sample weights. For a batch of $N$ samples with ground-truth label $y_i \in \{0, 1\}$ and model output logit $o_i$, the weighted binary cross-entropy loss is defined as:

        $$
        \mathcal{L}_{\text{BCE}} = -\frac{1}{N} \sum_{i=1}^{N} \left[ w \cdot y_i \log(\sigma(o_i)) + (1 - y_i) \log(1 - \sigma(o_i)) \right]
        $$
        
        where $\sigma(\cdot)$ is the sigmoid function, $w = N_{\text{neg}} / N_{\text{pos}}$ is the weight assigned to positive samples to balance the contribution of minority class, with $N_{\text{pos}}$ and $N_{\text{neg}}$ denoting the number of positive and negative samples, respectively.
        
        For multi-class classification tasks, we adopted CrossEntropyLoss with class weights and label smoothing. For a batch of $N$ samples with ground-truth label $y_i \in \{1, \dots, K\}$ and model output logits $\mathbf{o}_i \in \mathbb{R}^K$, the loss is defined as:
        
        $$
        \mathcal{L}_{\text{CE}} = -\frac{1}{N} \sum_{i=1}^{N} \sum_{k=1}^{K} \tilde{y}_{i,k} \log\left(\frac{\exp(o_{i,k})}{\sum_{j=1}^{K} \exp(o_{i,j})}\right)
        $$
        
        where $\tilde{y}_{i,k}$ is the smoothed label vector: $\tilde{y}_{i,k} = (1 - \epsilon) \cdot y_{i,k} + \epsilon / K$, with $\epsilon = 0.1$ as the label smoothing parameter, and $y_{i,k}$ is the one-hot encoded ground-truth. Class weights were set inversely proportional to class frequencies to address imbalance.
        
        The optimizer was AdamW with a learning rate of $1 \times 10^{-4}$ and weight decay of $1 \times 10^{-4}$. The learning rate scheduler adopted the ReduceLROnPlateau strategy, which reduces the learning rate by a factor of 0.5 when the validation loss plateaued for 2 consecutive epochs.
    
    \subsection*{Benchmarking against existing FHR models}

        We compared FHRFounder with seven FHR-based configurations: CAP-L, CAP-T, CAP-CfC, DFFN, DeepCTG 2.0, PatchCTG and PRISM-CTG. Published architectures were implemented or locally adapted to the available signals and downstream labels.
        
        All models were evaluated on the same task-specific test recordings. Competing models used FHR signals, maternal age, gestational age and pre-pregnancy BMI and CTGage-gap and retained their original preprocessing. This comparison evaluates the implemented prediction pipelines rather than isolating architectural effects under identical input and training conditions. For preterm birth, test recordings acquired at or beyond 37 weeks were excluded.
        
        Model selection was performed using the validation set, and final performance was evaluated on the held-out test set. AUROC was used as the primary metric for comparing discriminative performance across models and downstream tasks.
        
    \subsection*{Assessment of the incremental predictive value of FHR-derived information}

        We evaluated five feature configurations across seven representative downstream tasks to assess the standalone predictive value of FHR features and their contribution beyond clinical covariates. The Clinical configuration included maternal age, gestational age at monitoring, and pre-pregnancy BMI. Traditional26 used 26 handcrafted statistical features computed from the FHR sequences. The FHR configuration used 128-dimensional representations obtained by passing the FHR sequences through the frozen FHRFounder encoder. Clinical + Traditional26 combined the clinical covariates with the handcrafted features. Clinical + FHR combined the clinical covariates with the learned FHR representations and CTGage-gap. The comparison between Clinical + FHR and Clinical therefore assessed the joint contribution of the learned representations and CTGage-gap.
        
        Within each task, the five configurations used the same patient-level training, validation, and test partitions, classifier, preprocessing procedure, and hyperparameter selection rule. Preprocessing parameters were estimated from the training data for each configuration. Classifier hyperparameters were selected using validation AUROC. A monotonic sigmoid calibration function was fitted separately for each configuration using validation predictions and was applied unchanged to the corresponding test predictions. For preterm birth, validation and test recordings obtained at or beyond 37 weeks of gestation were excluded, and the original training cohort was retained. Gestational age at recording was the criterion used for this restriction.
        
        AUROC and Brier score were calculated from the same calibrated prediction vector for each configuration on identical test recordings within each task. We compared each FHR-only configuration with Clinical to assess standalone discrimination, and each combined configuration with Clinical to assess incremental predictive value. We also compared handcrafted features with learned FHR-derived information in the standalone and combined settings. Higher AUROC and lower Brier scores indicated better discrimination and smaller squared probability error, respectively.

    \subsection*{Training set size and FHR representation analyses}

        To assess whether the incremental predictive value of FHR varied with training set size, we compared Clinical and Clinical + FHR across seven representative classification tasks using 10\%, 25\%, 50\%, 75\%, and 100\% of the available training patients. Validation and test cohorts were held fixed within each task. We sampled patients rather than individual recordings and retained all eligible recordings from each selected patient. At each partial training size, we drew ten training subsets and used the same subset for both configurations within each repeat. At 100\%, each configuration was fitted once. We calculated $\Delta$AUROC and $\Delta$Brier by subtracting the Clinical score from the corresponding Clinical + FHR score and averaged the paired differences across repeats at each partial training size.  
        
        To examine how the effect of pretraining varied with training set size, we compared two Clinical + FHR configurations at the same five training proportions. The FHR embedding was extracted from either the frozen pretrained FHRFounder encoder or a frozen, randomly initialized encoder with the same Net1D architecture. The encoders remained fixed during downstream fitting. We quantified the effect of pretraining as the difference in test AUROC between the pretrained and randomly initialized configurations.
        
        For eight tasks with limited initial discrimination, we examined whether increasing the amount of training data improved performance across four input configurations. These comprised frozen FHRFounder embeddings, embeddings from a frozen randomly initialized Net1D encoder, 26 handcrafted FHR features, and clinical covariates alone. We used 10\%, 50\%, and 100\% of the available training patients, with five repeated subsets at each partial training size and one fit at the full training size. The configurations shared the same training subsets, downstream fitting protocol, and fixed validation and test cohorts within each task. We compared absolute test AUROC across training sizes and input configurations. In a separate full-training comparison, we evaluated FHRFounder and seven competing models using FHR as the sole input to assess whether limited discrimination persisted across model architectures.
    
    \subsection*{Downstream evaluation and statistical analysis}

        This study evaluated a comprehensive set of downstream clinical tasks, covering fetal demographic characteristics (fetal sex and multiple births), caesarean delivery, fetal adverse outcomes (low birthweight, preterm birth, macrosomia, stillbirth, neonatal asphyxia, fetal distress, and fetal malformations), and maternal pregnancy diseases (HDP, GDM, anaemia, immunological diseases, uterine fibroids, polyhydramnios, oligohydramnios, umbilical cord abnormalities, and placental pathology). The binary \textit{Abnormal} task distinguished pregnancies with at least one documented adverse outcome from those with no documented adverse outcomes. In addition, we further assessed the model’s ability to reconstruct FHR statistical indicators for in-depth signal characteristic analysis.

        Classification performance was assessed using the area under the receiver operating characteristic curve (AUROC), together with task-specific classification metrics. For analyses involving probabilistic prediction accuracy, the Brier score was calculated as the mean squared difference between predicted probabilities and observed binary labels. Classification thresholds were selected on validation data by minimizing the absolute sensitivity-specificity difference, then fixed for testing. Regression performance for FHR statistical features was evaluated using the coefficient of determination (R²), mean absolute error (MAE) and root mean squared error (RMSE).
    
    \subsection*{Decision curve analysis}

        Decision curve analysis (DCA) was performed to assess the potential decision-making value of FHRFounder for selected binary classification tasks. Predictions and ground-truth labels from the test set were used to calculate standardized net benefit across task-specific threshold probability ranges.

        Net benefit was defined as
        $$
        \mathrm{NB}(p_t) = \frac{\mathrm{TP}}{N} - \frac{\mathrm{FP}}{N} \frac{p_t}{1-p_t},
        $$
        where $\mathrm{TP}$ and $\mathrm{FP}$ denote true-positive and false-positive counts, respectively, $N$ denotes the number of test observations, and $p_t$ is the threshold probability.
        
        Standardized net benefit was calculated as
        $$
        \mathrm{sNB}(p_t) = \frac{\mathrm{NB}(p_t)}{\pi},
        $$
        where $\pi$ denotes the observed outcome prevalence in the test set.
        
        In addition to the original predicted probabilities $p$, we evaluated a probability-adjusted strategy defined by
        $$
        p_{\mathrm{adj}} = \frac{p}{w(1-p)+p},
        $$
        where $w=N_{\mathrm{negative}}/N_{\mathrm{positive}}$ for tasks meeting the prespecified class-imbalance criterion and $w=1$ otherwise.
        
        For multiple births, preterm birth, hypertensive disorders of pregnancy, and gestational diabetes mellitus, we calculated standardized net benefit across task-specific threshold probabilities using the original model probabilities and the corresponding class-weight-adjusted probabilities. Both curves were compared with the treat-all and treat-none strategies. For preterm birth, the analysis was restricted to test recordings acquired before 37 completed weeks of gestation.

    \subsection*{Gradient-weighted class activation mapping}
    
        One-dimensional gradient-weighted class activation mapping (Grad-CAM) was employed to visualize temporal attribution patterns
        in FHRFounder predictions.
        
        Gradients of the target prediction score with respect to the feature maps of the final convolutional layer of the Net1D encoder
        were globally averaged to obtain channel-specific importance weights. The resulting weighted combination of feature maps was
        passed through a rectified linear activation function and interpolated to the original input length.
        
        The temporal attribution map was calculated as
        
        $$
        \alpha_k = \frac{1}{T} \sum_{t=1}^{T} \frac{\partial y^c}{\partial A_t^k}
        $$
        
        $$
        L_{\mathrm{GradCAM}}^c(t) = \mathrm{ReLU} \left( \sum_k \alpha_k A_t^k \right)
        $$
        
        where $A_t^k$ denotes the activation of the $k$-th feature map at temporal position $t$, $T$ is the temporal length of the
        feature maps, and $y^c$ denotes the target prediction score for class $c$.
        
        The resulting attribution values were normalized to the range $[0,1]$ for visualization. Four representative recordings
        were selected from the independent test set to illustrate temporal attribution patterns.

\section*{DATA AVAILABILITY}

    Five public datasets used in this study are available from PhysioNet:
    the CTU-UHB Intrapartum Cardiotocography Database
    (\url{https://doi.org/10.13026/C22013}),
    the Abdominal and Direct Fetal ECG Database
    (\url{https://doi.org/10.13026/C2RP4B}),
    the Non-Invasive Fetal ECG Database
    (\url{https://doi.org/10.13026/C2X30H}),
    the Non-Invasive Fetal ECG Arrhythmia Database
    (\url{https://doi.org/10.13026/C2CT0S}),
    and the Indian Institute of Science Fetal Heart Sound Database
    (\url{https://doi.org/10.13026/9vvw-cx05}).
    For FHRMA, we used the processed dataset distributed by CTGDL on Zenodo
    (\texttt{CTGDL\_FHRMA\_proc\_csv.tar.gz},
    \url{https://doi.org/10.5281/zenodo.19510407}).
    The private clinical datasets are available from the authors upon reasonable request.

    The codes are open source and available at \url{https://github.com/Gss0217/FHRFounder} and \url{https://github.com/PKUDigitalHealth/FHRFounder}.

\section*{ACKNOWLEDGMENTS}

    This work was supported by the Beijing Nova Program (202604841257), the Beijing Municipal Science and Technology Commission (Z251100000725008), the Capital’s Funds for Health Improvement and Research (CFH2026-1-4092), the Research Project of Peking University in the State Key Laboratory of Vascular Homeostasis and Remodeling (2025-SKLVHR-YCTS-02), the National Natural Science Foundation of China Regional Innovation and Development Joint Fund for Research on Theory and Method of Array-based Transabdominal Electrical-signal Dynamic Fetal Monitoring (U20A20388), the 2025 Beijing Municipal Clinical Key Specialty Construction Program with support from the government budget, and the National Natural Science Foundation of China (62671274). 
    The funders of the study had no role in the study design, data collection, data analysis, data interpretation, or writing of the report.

\section*{DECLARATION OF INTERESTS}

    The authors declare no competing interests.

\newpage
\printbibliography

\bigskip

\end{document}


\begin{longtable}{ccccc}
        \caption{Ablation results of FHRFounder across 20 downstream classification tasks. Performance metrics are reported as mean ± standard deviation (SD) obtained through record-level bootstrap resampling of the held-out test set.}
        \label{tab:Ablation}\\
        \toprule
        Task & Model & AUC & Specificity & Sensitivity\\
        \midrule
        \endfirsthead
        
        \toprule
        Task & Model & AUC & Specificity & Sensitivity\\
        \midrule
        \endhead

        Multiple Births & Baseline & 0.644(±0.027) & 0.598(±0.028) & 0.598(±0.028)\\
        & without pretraining & \textbf{0.778(±0.020)} & \textbf{0.720(±0.018)} & \textbf{0.720(±0.019)}\\
        & without CTGage & 0.734(±0.023) & 0.672(±0.016) & 0.672(±0.017)\\
        & \textbf{Ours (Full Model)} & \underline{0.767(±0.019)} & \underline{0.715(±0.014)} & \underline{0.714(±0.015)}\\

        \\Preterm Birth & Baseline & 0.610(±0.037) & 0.567(±0.040) & 0.579(±0.041)\\
        & without pretraining & \underline{0.708(±0.038)} & \underline{0.658(±0.038)} & \underline{0.661(±0.042)}\\
        & without CTGage & 0.621(±0.036) & 0.577(±0.042) & 0.580(±0.043)\\
        & \textbf{Ours (Full Model)} & \textbf{0.754(±0.040)} & \textbf{0.687(±0.042)} & \textbf{0.683(±0.042)}\\

        \\Caesarean & Baseline & 0.538(±0.010) & 0.525(±0.009) & 0.525(±0.009)\\
        & without pretraining & 0.562(±0.011) & \underline{0.549(±0.009)} & \underline{0.549(±0.009)}\\
        & without CTGage & \underline{0.566(±0.010)} & 0.544(±0.008) & 0.544(±0.008)\\
        & \textbf{Ours (Full Model)} & \textbf{0.734(±0.063)} & \textbf{0.690(±0.055)} & \textbf{0.689(±0.056)}\\

        \\Low Birthweight & Baseline & 0.703(±0.074) & 0.647(±0.066) & 0.649(±0.076)\\
        & without pretraining & \underline{0.707(±0.070)} & \underline{0.674(±0.067)} & \underline{0.674(±0.076)}\\
        & without CTGage & 0.653(±0.100) & 0.652(±0.074) & 0.655(±0.100)\\
        & \textbf{Ours (Full Model)} & \textbf{0.729(±0.092)} & \textbf{0.681(±0.059)} & \textbf{0.680(±0.094)}\\

        \\HDP & Baseline & 0.530(±0.013) & 0.514(±0.010) & 0.514(±0.010)\\
        & without pretraining & 0.654(±0.014) & 0.614(±0.013) & 0.613(±0.013)\\
        & without CTGage & \textbf{0.686(±0.012)} & \textbf{0.637(±0.011)} & \textbf{0.637(±0.011)}\\
        & \textbf{Ours (Full Model)} & \underline{0.667(±0.063)} & \underline{0.634(±0.061)} & \underline{0.634(±0.061)}\\

        \\Fetal Malformation & Baseline & 0.555(±0.075) & 0.564(±0.060) & 0.564(±0.069)\\
        & without pretraining & 0.553(±0.059) & 0.540(±0.043) & 0.542(±0.053)\\
        & without CTGage & \underline{0.576(±0.044)} & \underline{0.571(±0.039)} & \underline{0.571(±0.043)}\\
        & \textbf{Ours (Full Model)} & \textbf{0.661(±0.082)} & \textbf{0.611(±0.088)} & \textbf{0.611(±0.112)}\\

        \\GDM & Baseline & 0.516(±0.011) & 0.509(±0.010) & 0.509(±0.010)\\
        & without pretraining & 0.623(±0.011) & \underline{0.603(±0.010)} & \underline{0.603(±0.010)} \\
        & without CTGage & \underline{0.624(±0.011)} & 0.592(±0.009) & 0.591(±0.009)\\
        & \textbf{Ours (Full Model)} & \textbf{0.646(±0.088)} & \textbf{0.630(±0.080)} & \textbf{0.633(±0.088)}\\
        
        \\Fetal Sex & Baseline & \underline{0.574(±0.010)} & \underline{0.565(±0.008)} & \underline{0.565(±0.008)}\\
        & without pretraining & 0.571(±0.010) & 0.554(±0.009) & 0.554(±0.009)\\
        & without CTGage & 0.561(±0.010) & 0.540(±0.009) & 0.540(±0.009)\\
        & \textbf{Ours (Full Model)} & \textbf{0.630(±0.082)} & \textbf{0.609(±0.080)} & \textbf{0.609(±0.091)}\\
        
        \\Neonatal Asphyxia & Baseline & 0.538(±0.060) & 0.490(±0.051) & 0.490(±0.059)\\
        & without pretraining & 0.532(±0.049) & \underline{0.527(±0.043)} & \underline{0.528(±0.054)}\\
        & without CTGage & \underline{0.575(±0.057)} & 0.517(±0.046) & 0.520(±0.056)\\
        & \textbf{Ours (Full Model)} & \textbf{0.589(±0.069)} & \textbf{0.569(±0.071)} & \textbf{0.571(±0.076)}\\

        \\Immune Disease & Baseline & 0.536(±0.030) & 0.532(±0.035) & 0.532(±0.035)\\
        & without pretraining & 0.553(±0.029) & 0.536(±0.026) & 0.536(±0.027)\\
        & without CTGage & \textbf{0.596(±0.030)} & \textbf{0.564(±0.027)} & \textbf{0.564(±0.028)}\\
        & \textbf{Ours (Full Model)} & \underline{0.588(±0.030)} & \underline{0.561(±0.029)} & \underline{0.560(±0.030)}\\

        \\Macrosomia & Baseline & 0.557(±0.018) & 0.535(±0.014) & 0.535(±0.014)\\
        & without pretraining & \underline{0.575(±0.019)} & \underline{0.553(±0.015)} & \underline{0.553(±0.015)}\\
        & without CTGage & 0.562(±0.018) & 0.543(±0.015) & 0.543(±0.015)\\
        & \textbf{Ours (Full Model)} & \textbf{0.585(±0.018)} & \textbf{0.578(±0.013)} & \textbf{0.578(±0.014)}\\

        \\Fetal Distress & Baseline & 0.325(±0.086) & 0.388(±0.088) & 0.384(±0.126)\\
        & without pretraining & \underline{0.552(±0.060)} & \underline{0.542(±0.048)} & \underline{0.544(±0.054)}\\
        & without CTGage & 0.439(±0.061) & 0.449(±0.050) & 0.448(±0.055)\\
        & \textbf{Ours (Full Model)} & \textbf{0.578(±0.061)} & \textbf{0.544(±0.042)} & \textbf{0.544(±0.049)}\\

        \\Abnormal & Baseline & 0.492(±0.031) & 0.503(±0.033) & 0.503(±0.031)\\
        & without pretraining & \underline{0.533(±0.029)} & \underline{0.541(±0.022)} & \underline{0.541(±0.021)}\\
        & without CTGage & 0.516(±0.030) & 0.539(±0.032) & 0.539(±0.032)\\
        & \textbf{Ours (Full Model)} & \textbf{0.577(±0.024)} & \textbf{0.561(±0.031)} & \textbf{0.561(±0.030)}\\

        \\Stillbirth & Baseline & 0.474(±0.041) & 0.466(±0.034) & 0.466(±0.036)\\
        & without pretraining & 0.516(±0.047) & 0.501(±0.047) & 0.502(±0.042)\\
        & without CTGage & \underline{0.540(±0.045)} & \textbf{0.524(±0.029)} & \textbf{0.524(±0.032)}\\
        & \textbf{Ours (Full Model)} & \textbf{0.557(±0.042)} & \underline{0.518(±0.024)} & \underline{0.517(±0.028)}\\

        \\Polyhydramnios & Baseline & 0.543(±0.086) & 0.543(±0.101) & 0.544(±0.105)\\
        & without pretraining & \textbf{0.554(±0.053)} & \textbf{0.562(±0.037)} & \textbf{0.563(±0.044)}\\
        & without CTGage & 0.506(±0.059) & 0.507(±0.043) & 0.507(±0.049)\\
        & \textbf{Ours (Full Model)} & \underline{0.553(±0.090)} & \underline{0.545(±0.079)} & \underline{0.544(±0.086)}\\

        \\Umbilical Cord & Baseline & 0.501(±0.010) & 0.499(±0.008) & 0.499(±0.008)\\
        & without pretraining & 0.526(±0.010) & \underline{0.518(±0.009)} & \underline{0.518(±0.009)}\\
        & without CTGage & \underline{0.529(±0.010)} & 0.516(±0.009) & 0.516(±0.009)\\
        & \textbf{Ours (Full Model)} & \textbf{0.552(±0.010)} & \textbf{0.535(±0.008)} & \textbf{0.535(±0.008)}\\

        \\Anemia & Baseline & 0.514(±0.010) & 0.513(±0.009) & 0.513(±0.009)\\
        & without pretraining & 0.532(±0.010) & 0.509(±0.009) & 0.509(±0.009)\\
        & without CTGage & \underline{0.541(±0.010)} & \underline{0.521(±0.009)} & \underline{0.521(±0.009)}\\
        & \textbf{Ours (Full Model)} & \textbf{0.541(±0.010)} & \textbf{0.531(±0.009)} & \textbf{0.531(±0.009)}\\

        \\Oligohydramnios & Baseline & \textbf{0.535(±0.017)} & \textbf{0.523(±0.016)} & \textbf{0.523(±0.016)}\\
        & without pretraining & 0.514(±0.018) & 0.504(±0.018) & 0.504(±0.018)\\
        & without CTGage & 0.504(±0.019) & 0.509(±0.015) & 0.509(±0.016)\\
        & \textbf{Ours (Full Model)} & \underline{0.531(±0.017)} & \underline{0.514(±0.013)} & \underline{0.514(±0.014)}\\

        \\Uterine Fibroid & Baseline & 0.491(±0.013) & 0.496(±0.011) & 0.496(±0.011)\\
        & without pretraining & 0.489(±0.013) & 0.503(±0.011) & 0.503(±0.011)\\
        & without CTGage & \textbf{0.547(±0.013)} & \textbf{0.532(±0.011)} & \textbf{0.532(±0.011)}\\
        & \textbf{Ours (Full Model)} & \underline{0.529(±0.013)} & \underline{0.514(±0.012)} & \underline{0.514(±0.012)}\\

        \\Placenta Pathology & Baseline & 0.511(±0.014) & 0.504(±0.013) & 0.504(±0.013)\\
        & without pretraining & \underline{0.526(±0.013)} & \textbf{0.520(±0.010)} & \textbf{0.520(±0.010)}\\
        & without CTGage & 0.518(±0.012) & \underline{0.519(±0.011)} & \underline{0.519(±0.011)}\\
        & \textbf{Ours (Full Model)} & \textbf{0.528(±0.014)} & 0.514(±0.012) & 0.514(±0.012)\\
        \bottomrule
    \end{longtable}

    \begin{table}[h]
        \centering
        \caption{Regression performance of FHRFounder on statistical features of FHR signals}
        \begin{tabular}{ccccc}
            \toprule
             & MAE & RMSE & R\textsuperscript{2}\\
            \midrule
            Mean of Successive Differences & 0.004 & 0.007 & 0.910\\
            Coefficient of Variation & 0.010 & 0.013 & 0.974\\
            IQR Coefficient of Variation & 0.015 & 0.026 & 0.882\\
            Range Coefficient of Variation & 0.074 & 0.106 & 0.893\\
            Mean Absolute Difference & 0.217 & 0.285 & 0.830\\
            Mean Absolute 2nd Difference & 0.337 & 0.438 & 0.857\\
            Skewness & 0.361 & 0.422 & 0.926\\
            Root Mean Square of Successive Differences & 0.511 & 0.752 & 0.935\\
            Standard Deviation of Differences & 0.519 & 0.765 & 0.933\\
            Standard Deviation of 2nd Difference & 0.763 & 1.216 & 0.922\\
            Median Absolute Deviation & 1.037 & 1.822 & 0.882\\
            Average Magnitude & 1.141 & 1.829 & 0.949\\
            Standard Deviation & 1.712 & 2.568 & 0.944\\
            Interquartile Range & 2.529 & 4.047 & 0.876\\
            Kurtosis & 3.511 & 5.348 & 0.565\\
            95th Percentile & 4.883 & 6.393 & 0.726\\
            90th Percentile & 5.449 & 7.893 & 0.627\\
            Mean & 5.459 & 6.852 & 0.457\\
            5th Percentile & 6.135 & 7.547 & 0.937\\
            75th Percentile & 6.292 & 8.145 & 0.587\\
            50th Percentile & 6.451 & 8.224 & 0.252\\
            25th Percentile & 6.518 & 8.180 & 0.297\\
            Maximum & 6.895 & 9.531 & 0.384\\
            Range & 7.732 & 13.264 & 0.914\\
            10th Percentile & 9.592 & 16.829 & 0.637\\
            Minimum & 11.808 & 21.833 & 0.705\\
            \bottomrule
        \end{tabular}
        \label{tab:fhr}
    \end{table}

    \begin{figure}[htbp]
      \centering
      \begin{subfigure}{0.32\textwidth}
        \includegraphics[width=\linewidth]{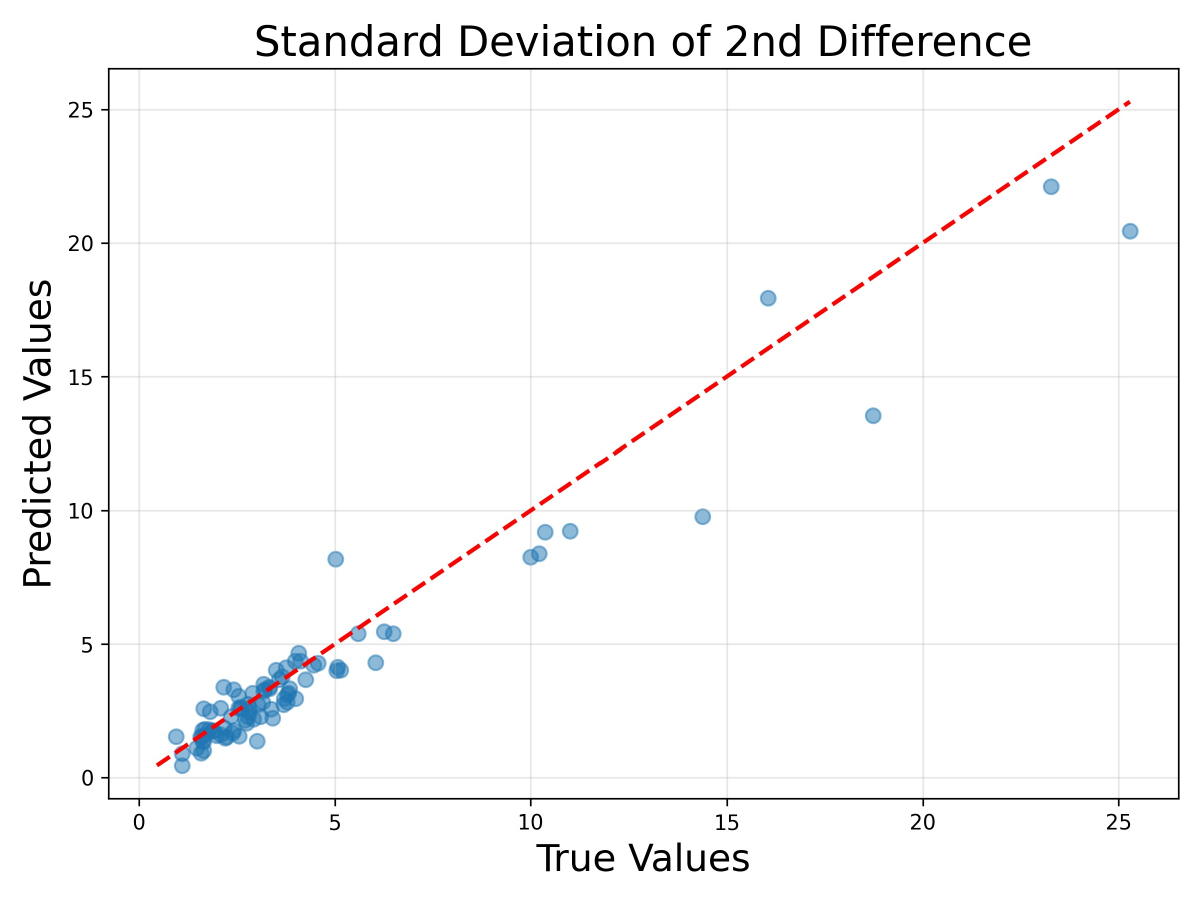}
      \end{subfigure}
      \hfill
      \begin{subfigure}{0.32\textwidth}
        \includegraphics[width=\linewidth]{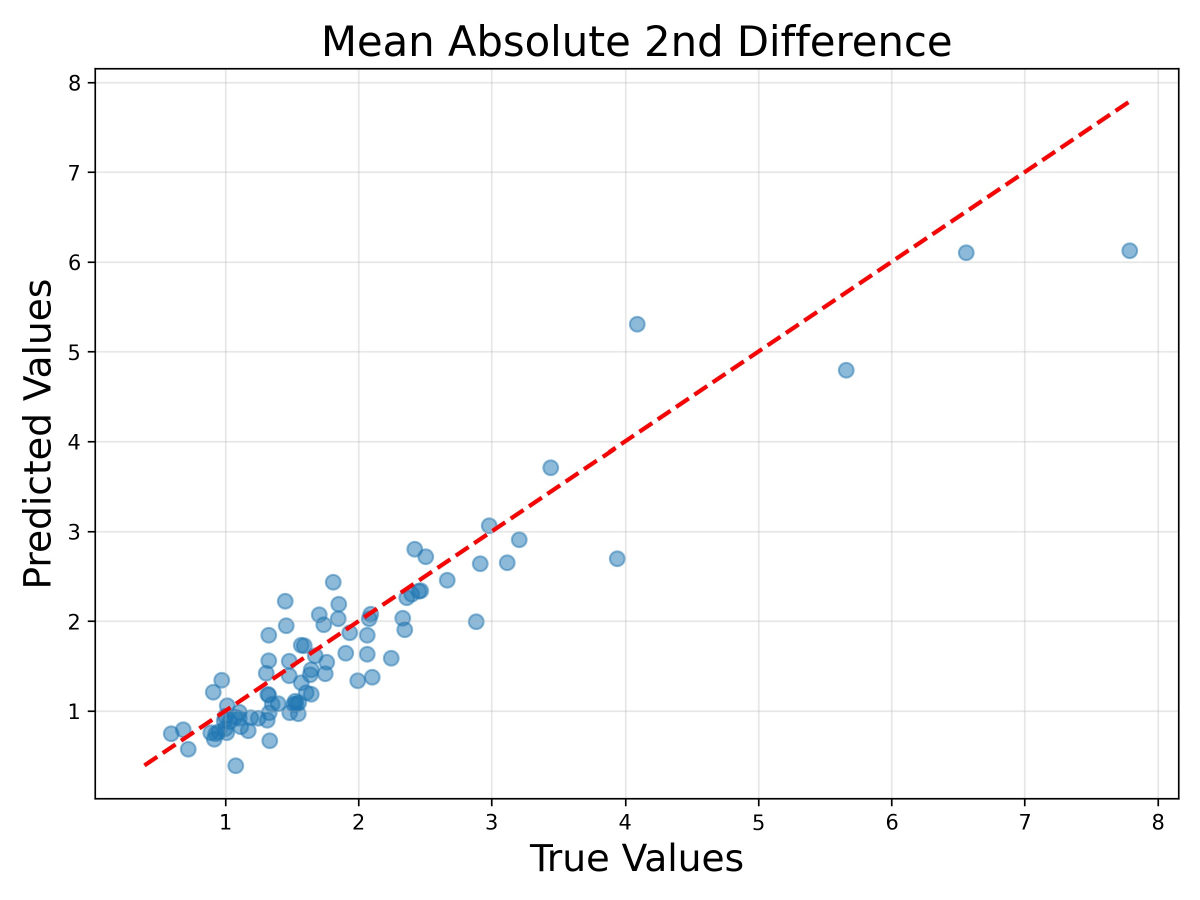}
      \end{subfigure}
      \hfill
      \begin{subfigure}{0.32\textwidth}
        \includegraphics[width=\linewidth]{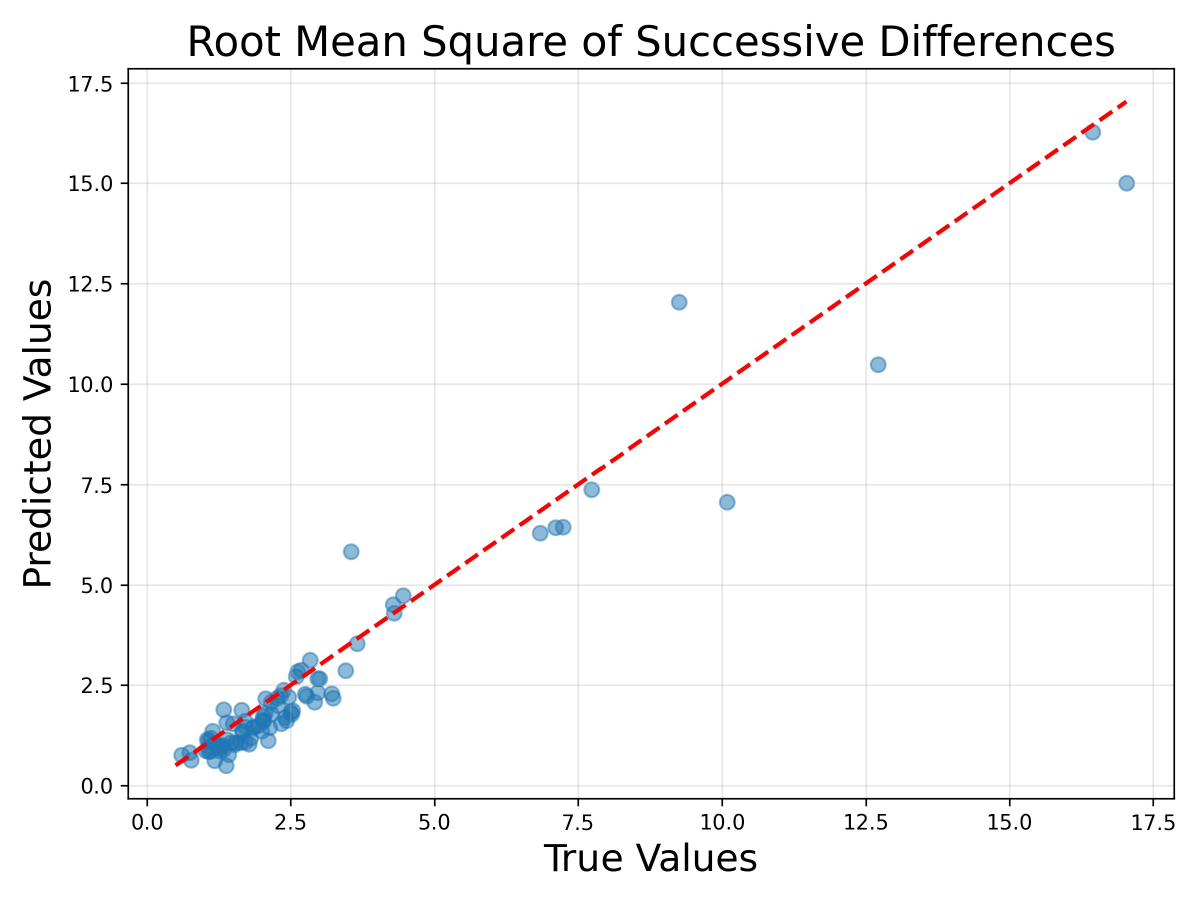}
      \end{subfigure}
      
      \vspace{1em}
      
      \begin{subfigure}{0.32\textwidth}
        \includegraphics[width=\linewidth]{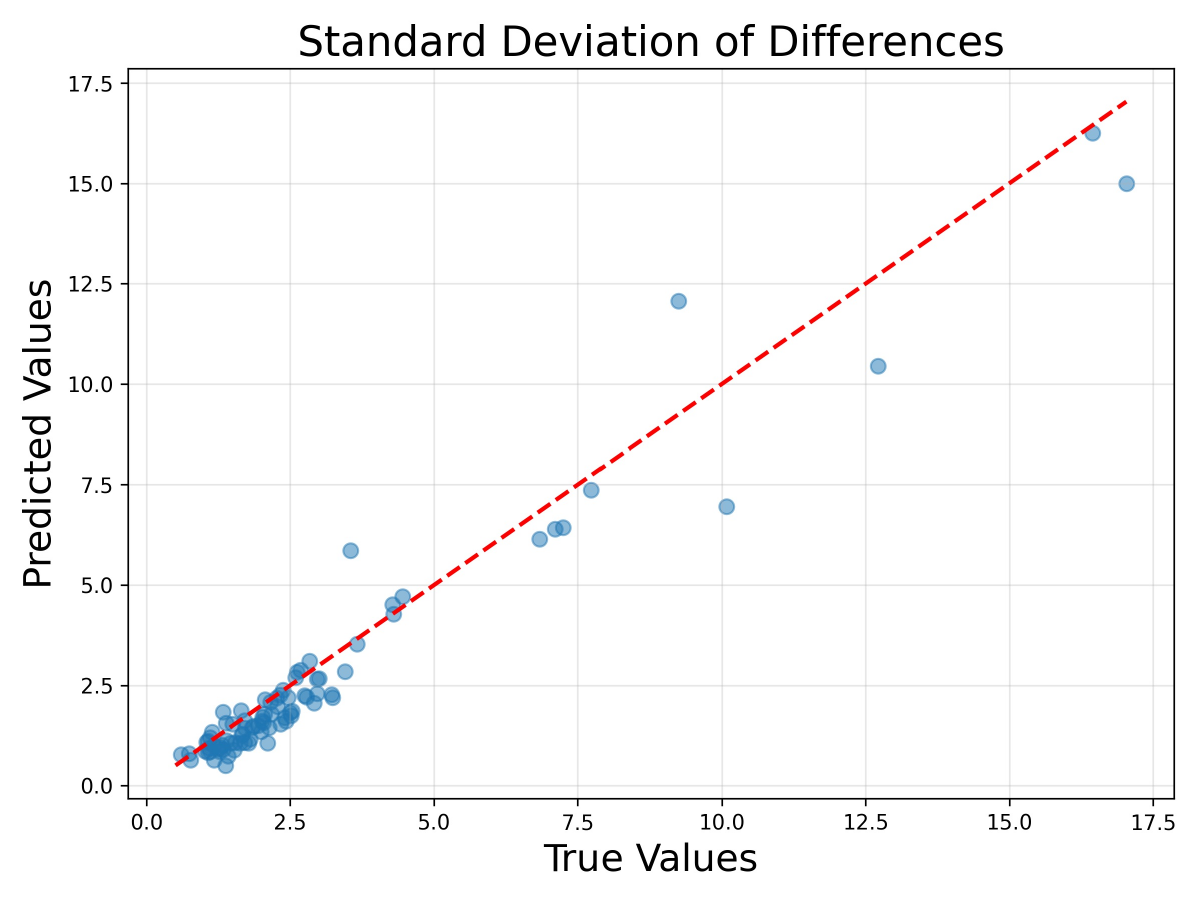}
      \end{subfigure}
      \hfill
      \begin{subfigure}{0.32\textwidth}
        \includegraphics[width=\linewidth]{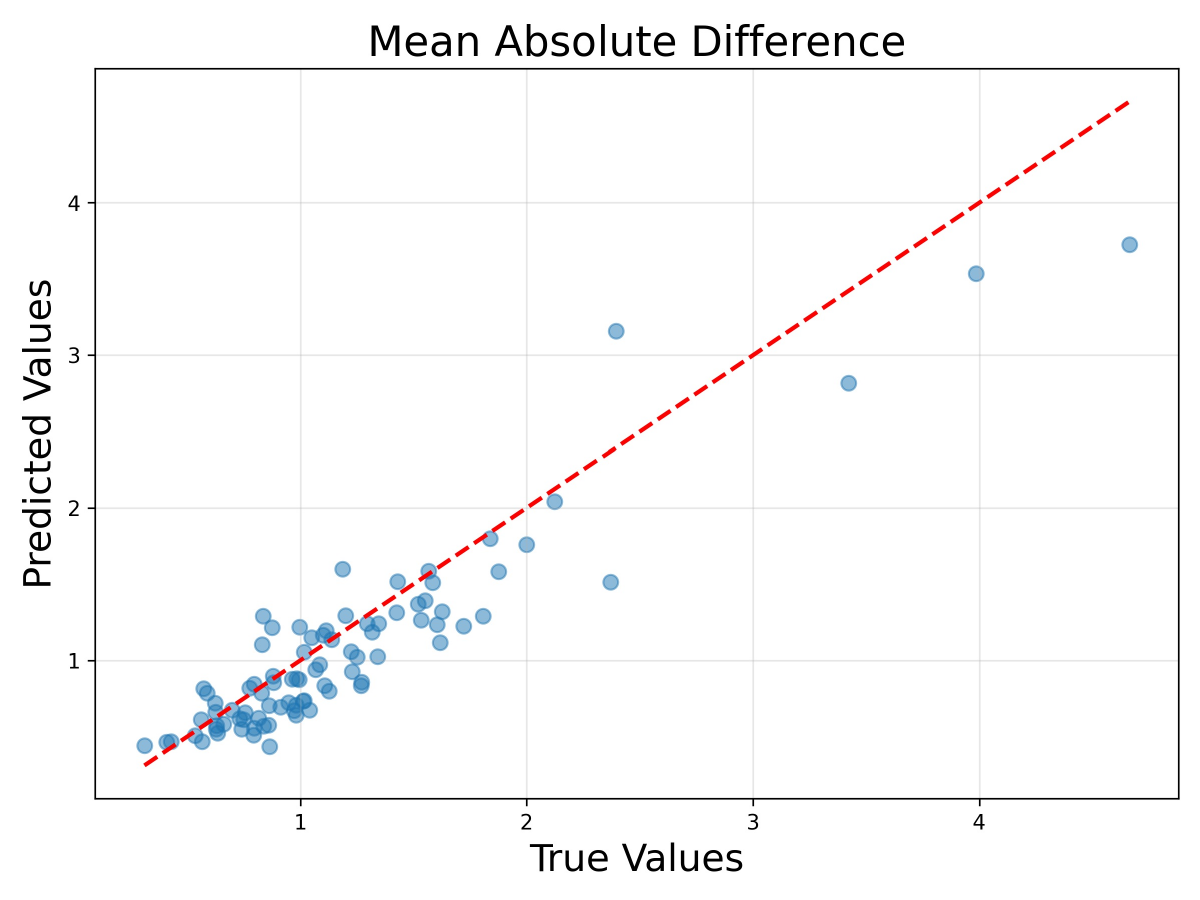}
      \end{subfigure}
      \hfill
      \begin{subfigure}{0.32\textwidth}
        \includegraphics[width=\linewidth]{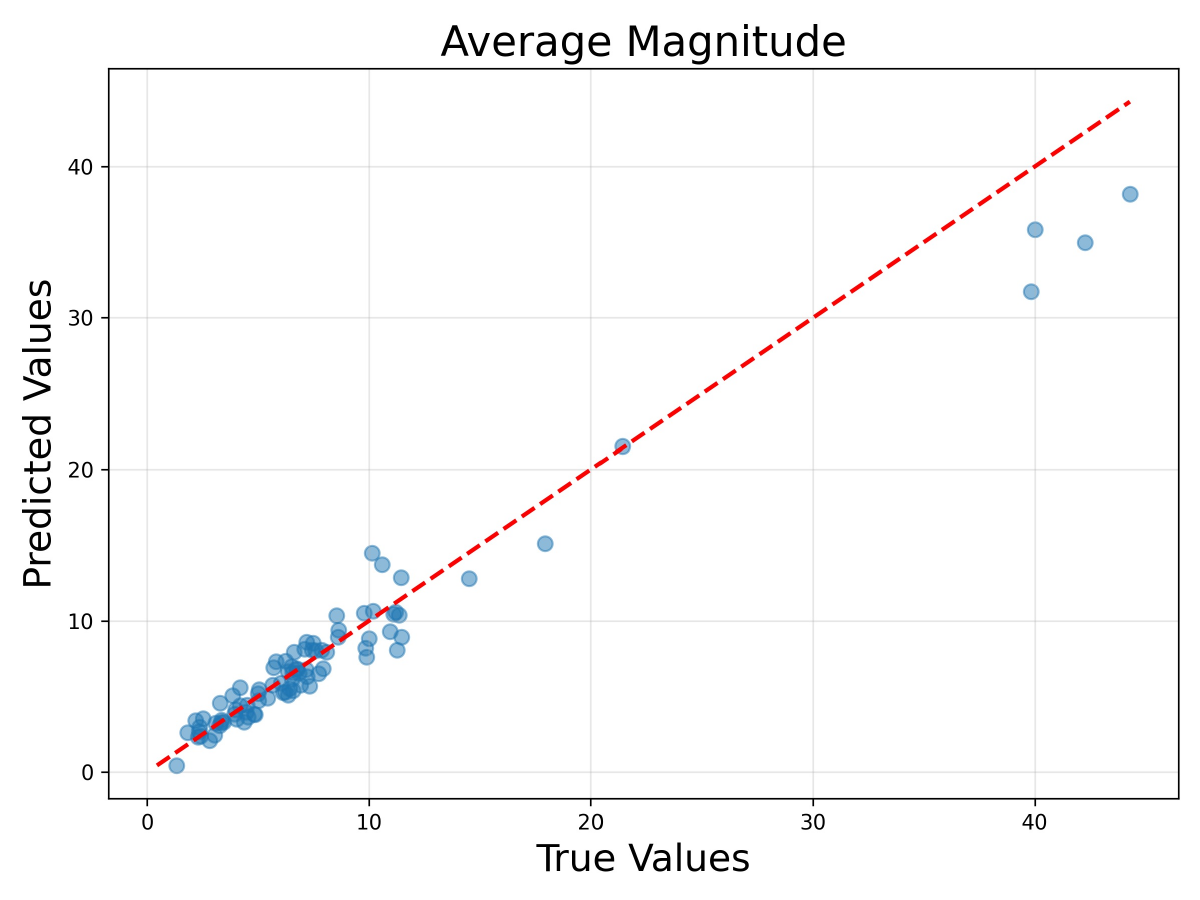}
      \end{subfigure}
      
      \vspace{1em}
      
      \begin{subfigure}{0.32\textwidth}
        \includegraphics[width=\linewidth]{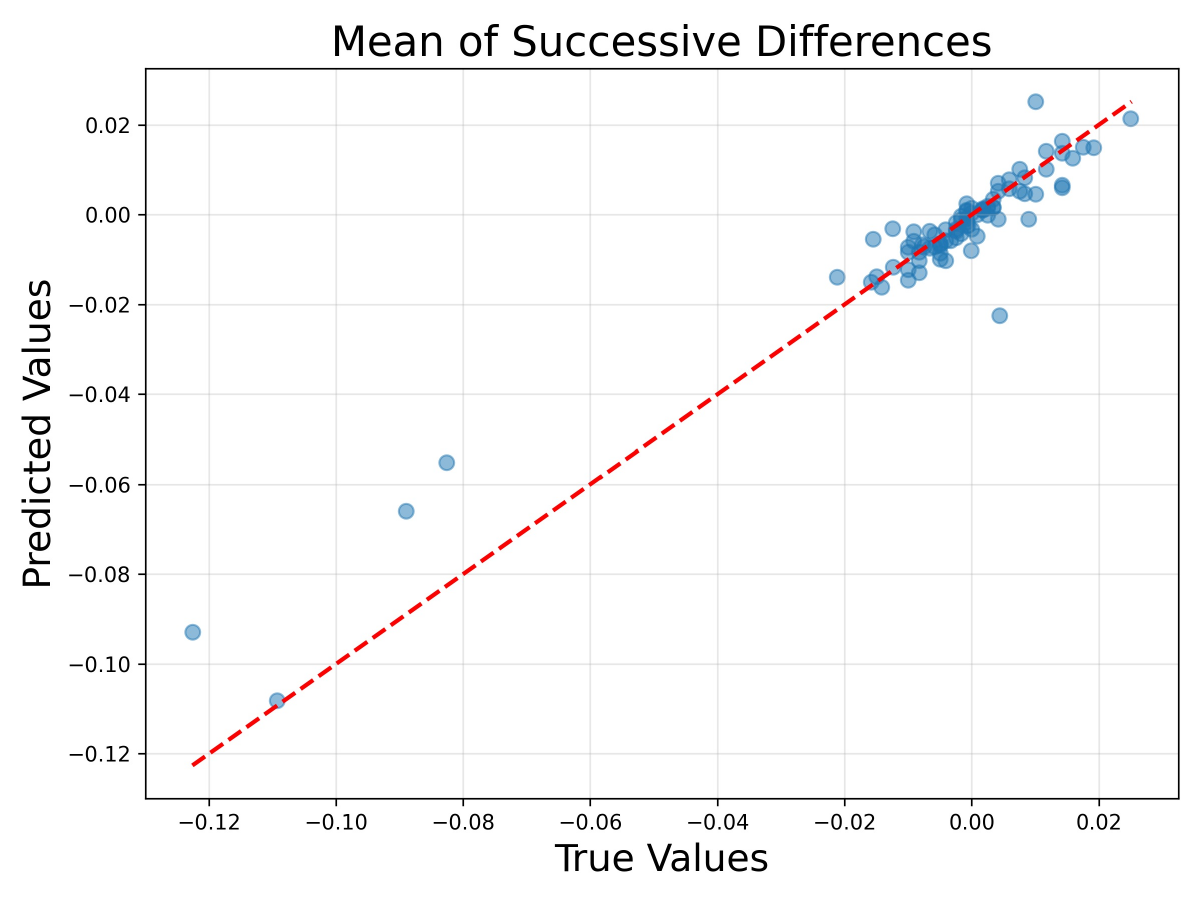}
      \end{subfigure}
      \hfill
      \begin{subfigure}{0.32\textwidth}
        \includegraphics[width=\linewidth]{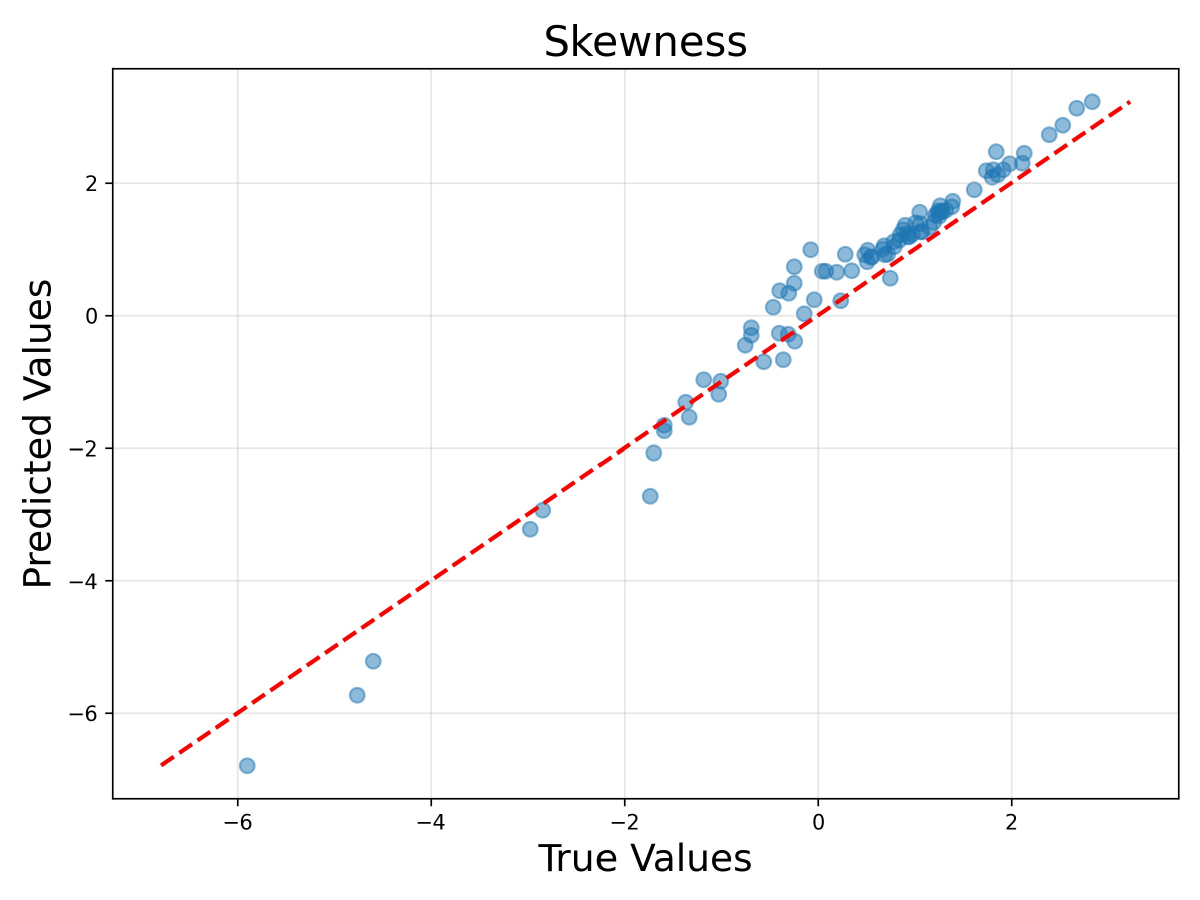}
      \end{subfigure}
      \hfill
      \begin{subfigure}{0.32\textwidth}
        \includegraphics[width=\linewidth]{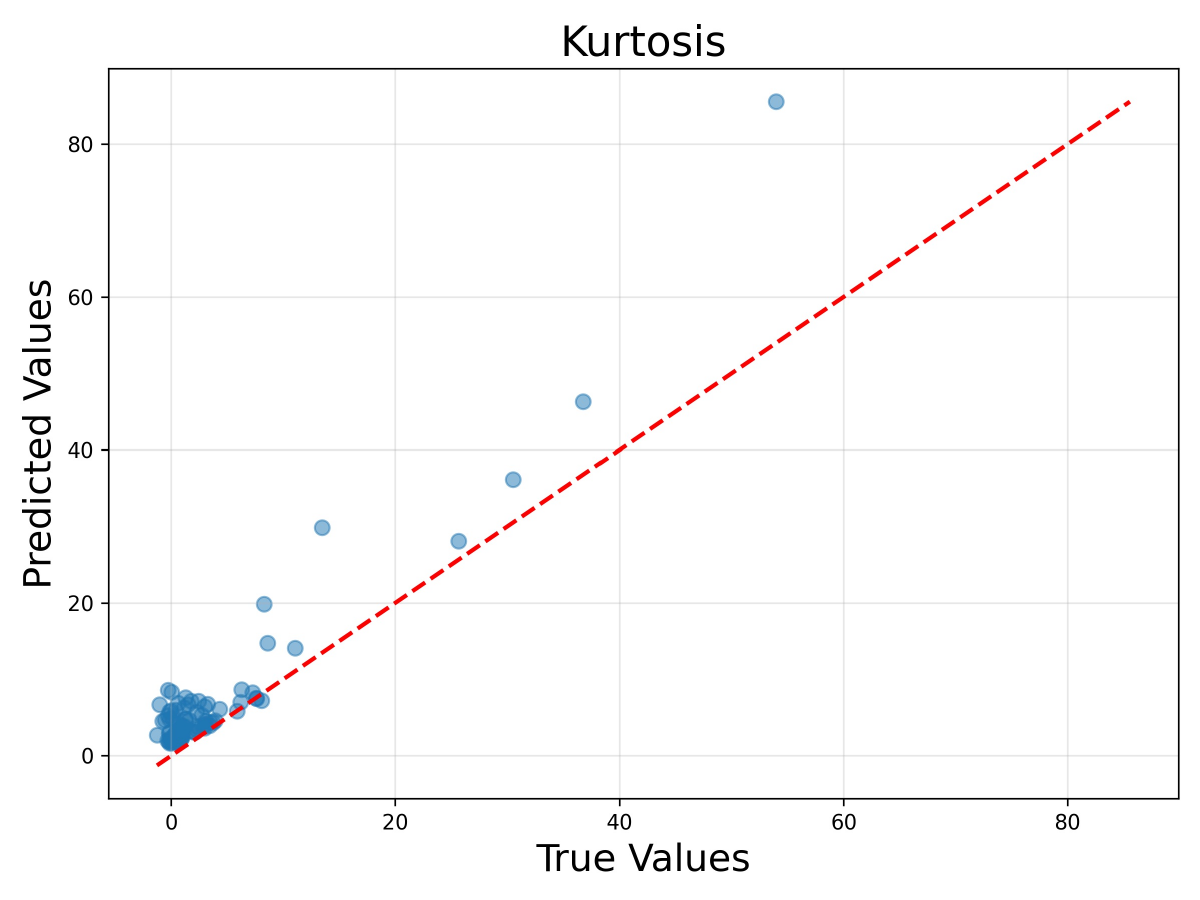}
      \end{subfigure}
      
      \vspace{1em}
      
      \begin{subfigure}{0.32\textwidth}
        \includegraphics[width=\linewidth]{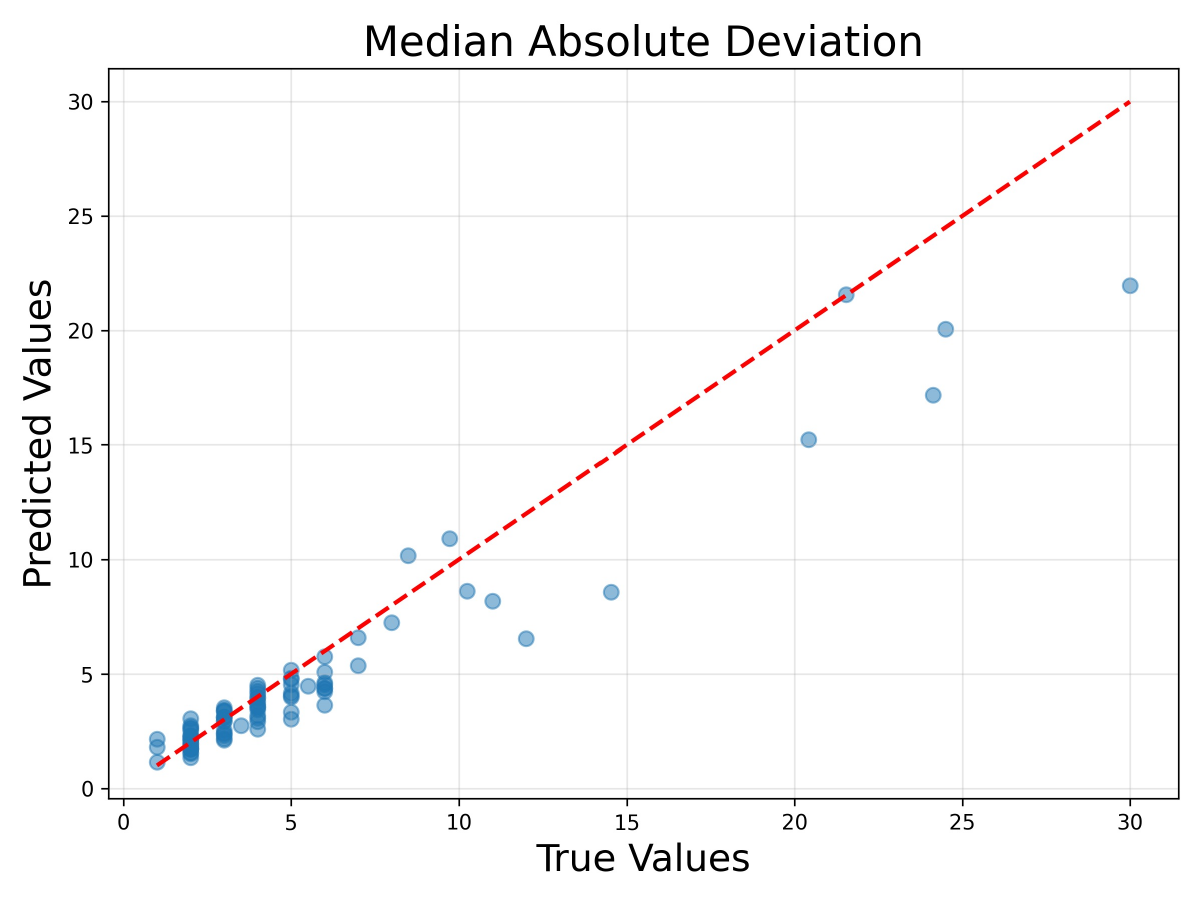}
      \end{subfigure}
      \hfill
      \begin{subfigure}{0.32\textwidth}
        \includegraphics[width=\linewidth]{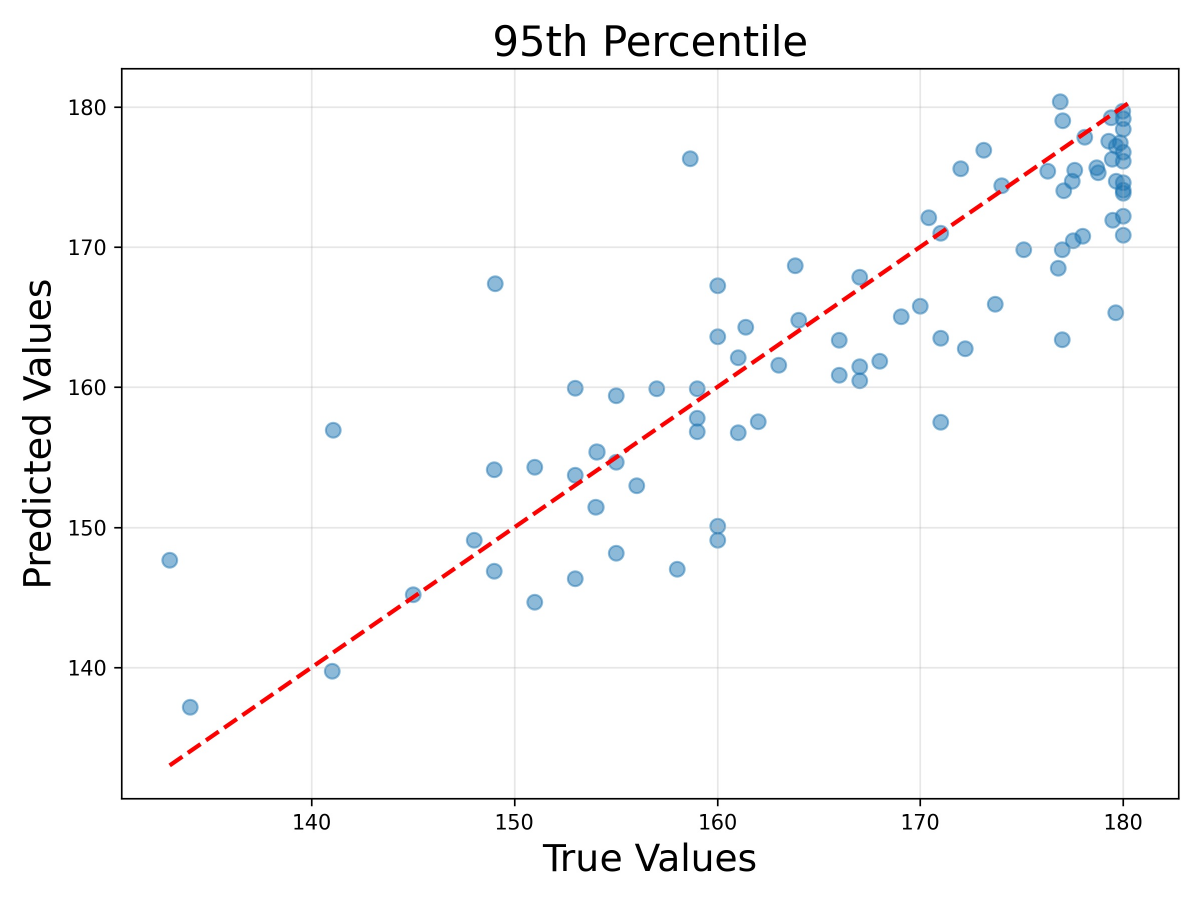}
      \end{subfigure}
      \hfill
      \begin{subfigure}{0.32\textwidth}
        \includegraphics[width=\linewidth]{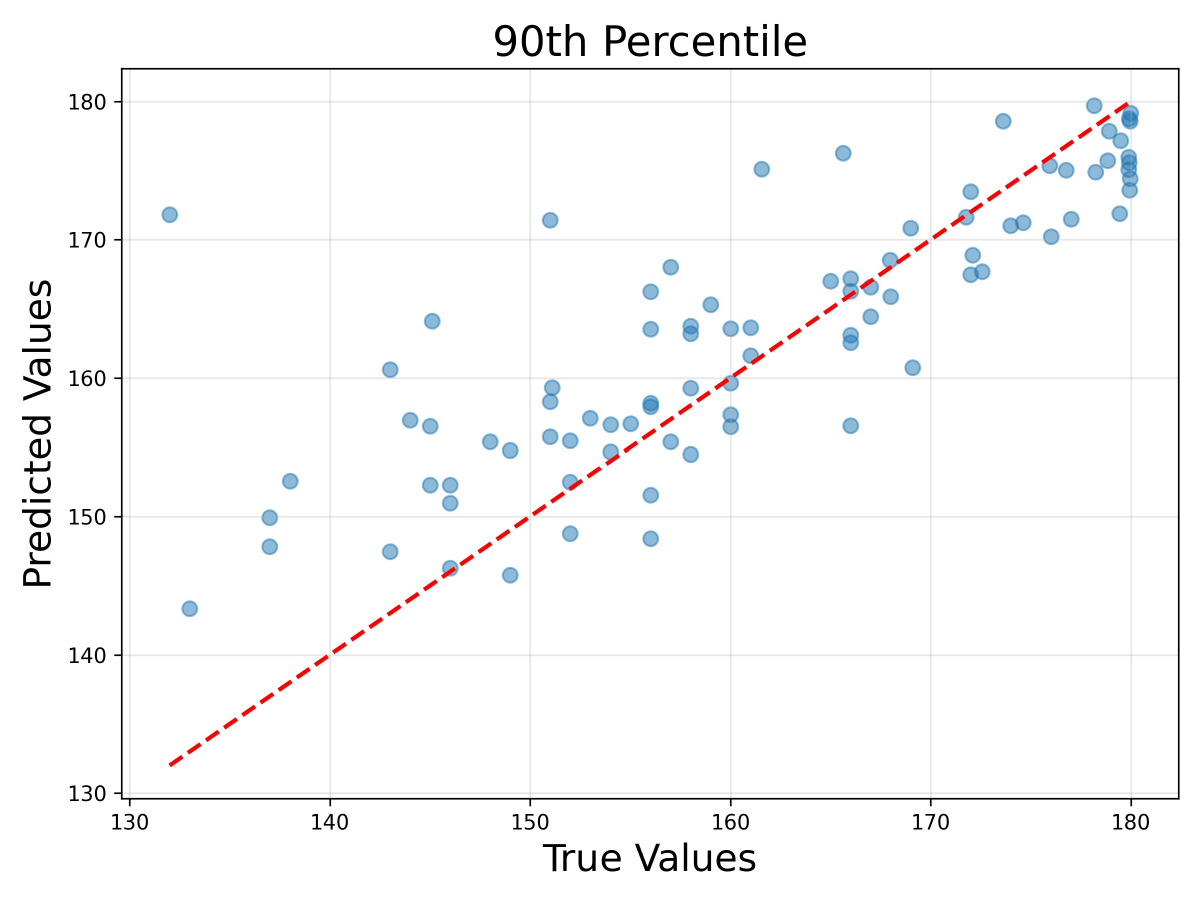}
      \end{subfigure}
      
      \vspace{1em}
      
      \begin{subfigure}{0.32\textwidth}
        \includegraphics[width=\linewidth]{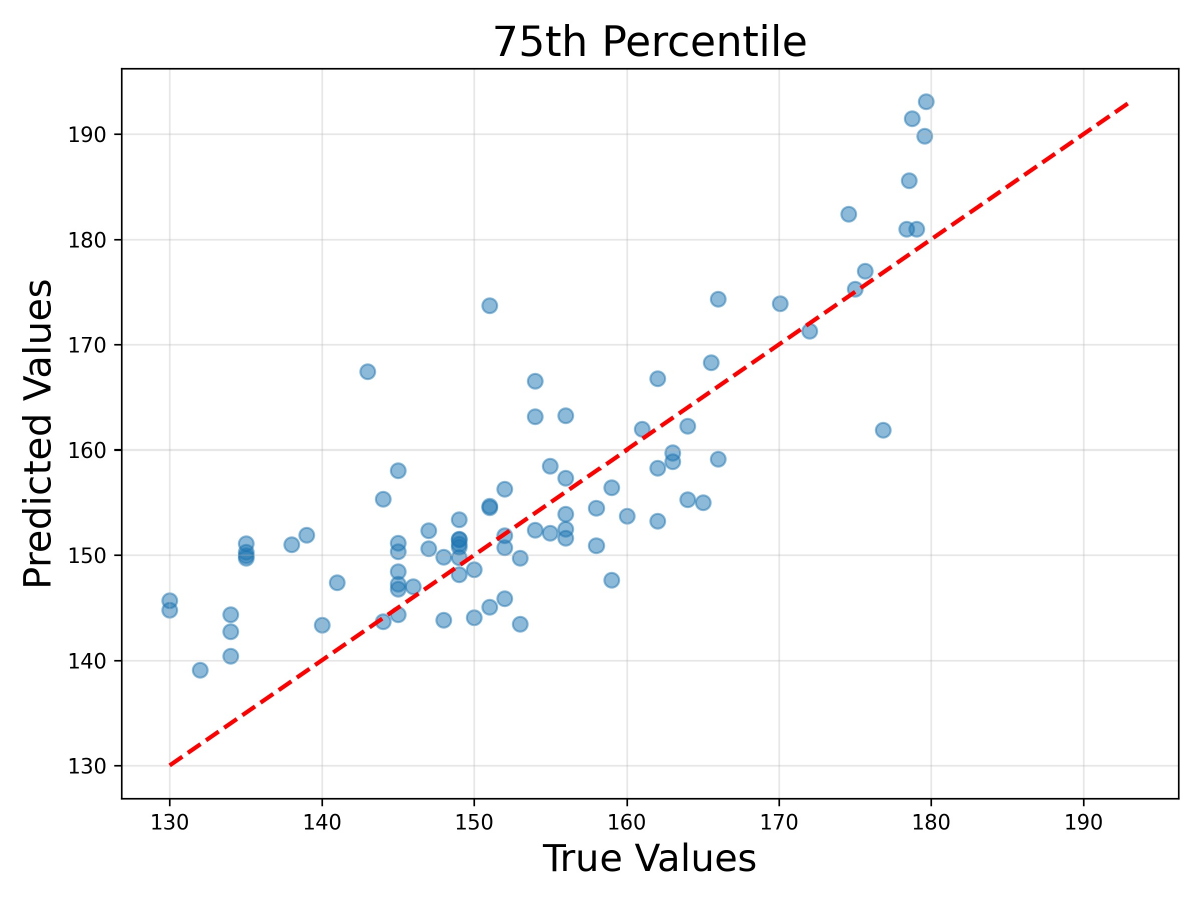}
      \end{subfigure}
      \hfill
      \begin{subfigure}{0.32\textwidth}
        \includegraphics[width=\linewidth]{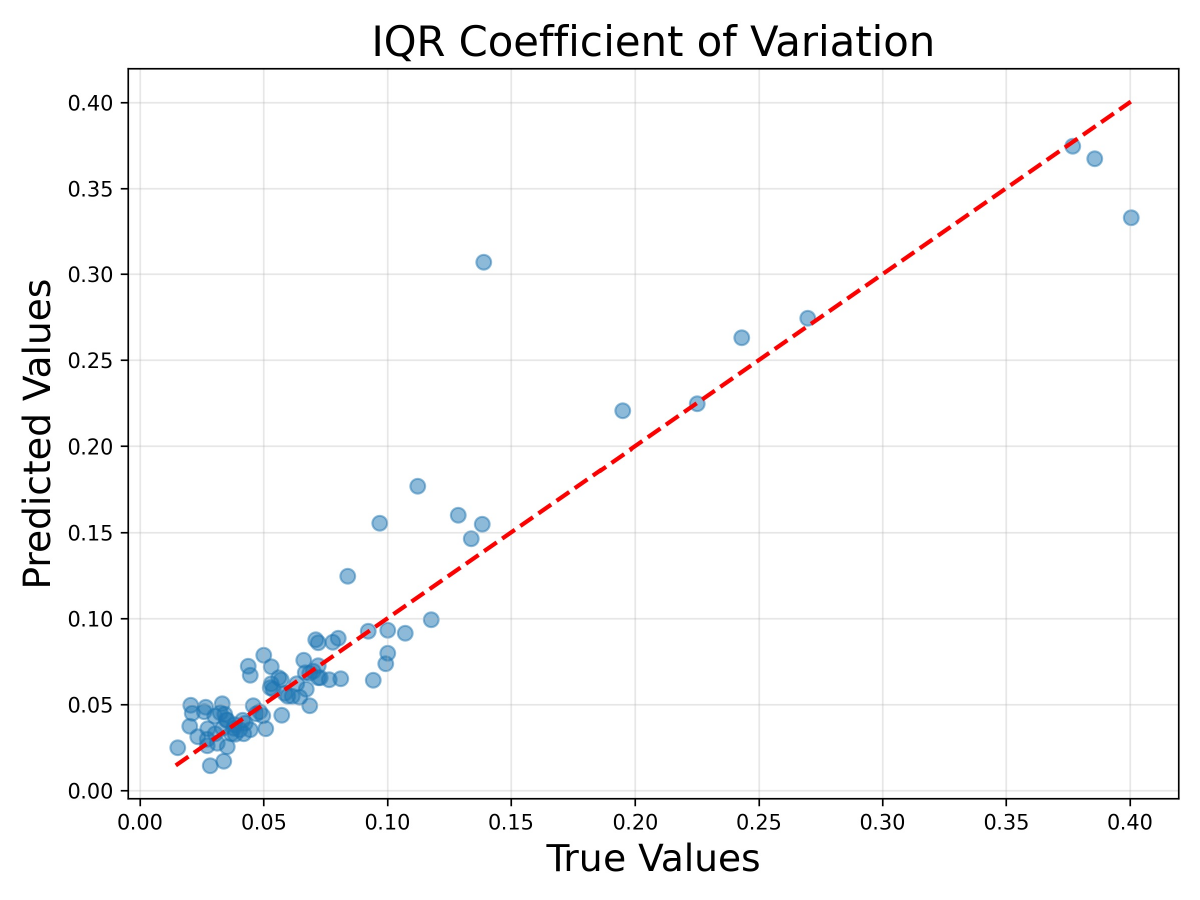}
      \end{subfigure}
      \hfill
      \begin{subfigure}{0.32\textwidth}
        \includegraphics[width=\linewidth]{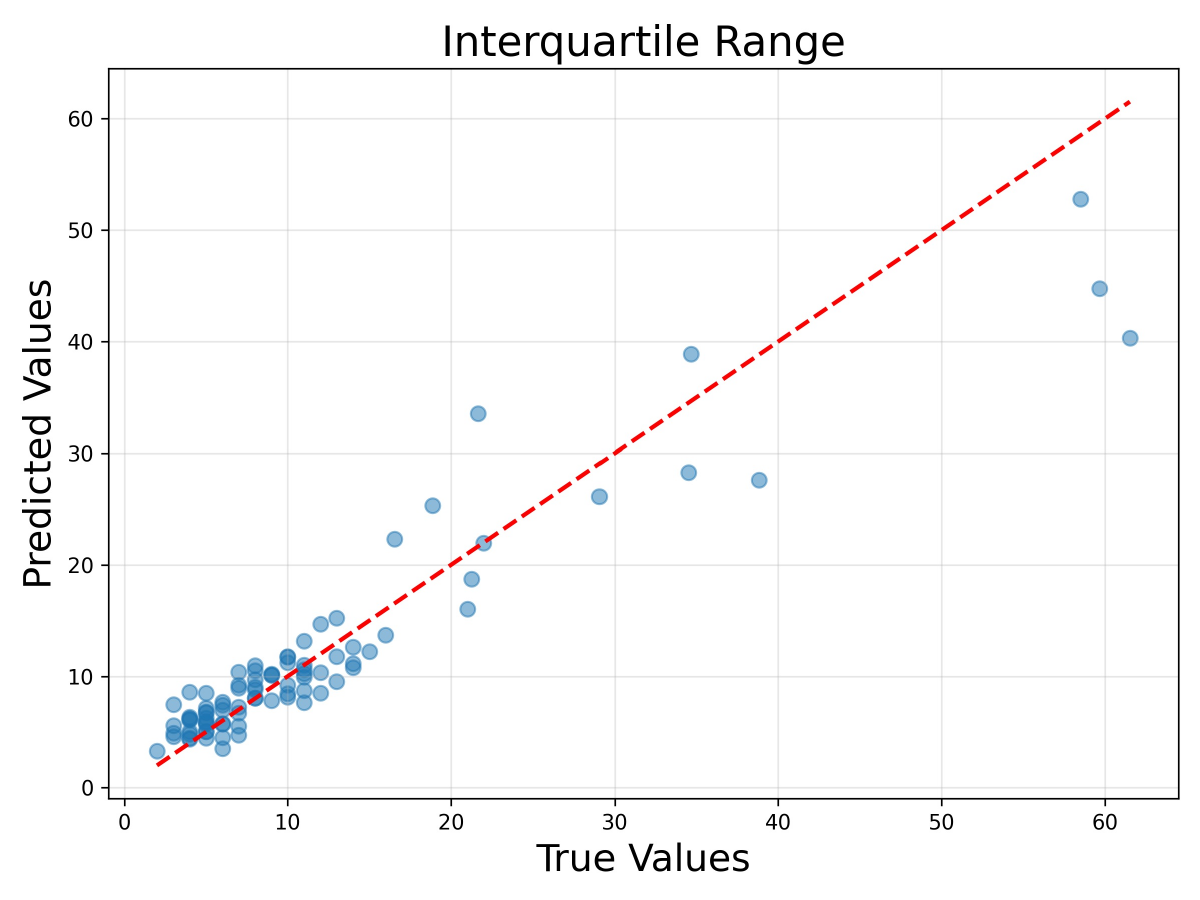}
      \end{subfigure}
      \caption{Scatter plots of predicted versus ground-truth FHR statistical features. Each point represents one test sample. The diagonal dashed line indicates perfect prediction (y = x).}
      \label{fig:regression_predictions}
    \end{figure}
      
    \begin{figure}[htbp]
      \ContinuedFloat
      \centering
      
      \begin{subfigure}{0.32\textwidth}
        \includegraphics[width=\linewidth]{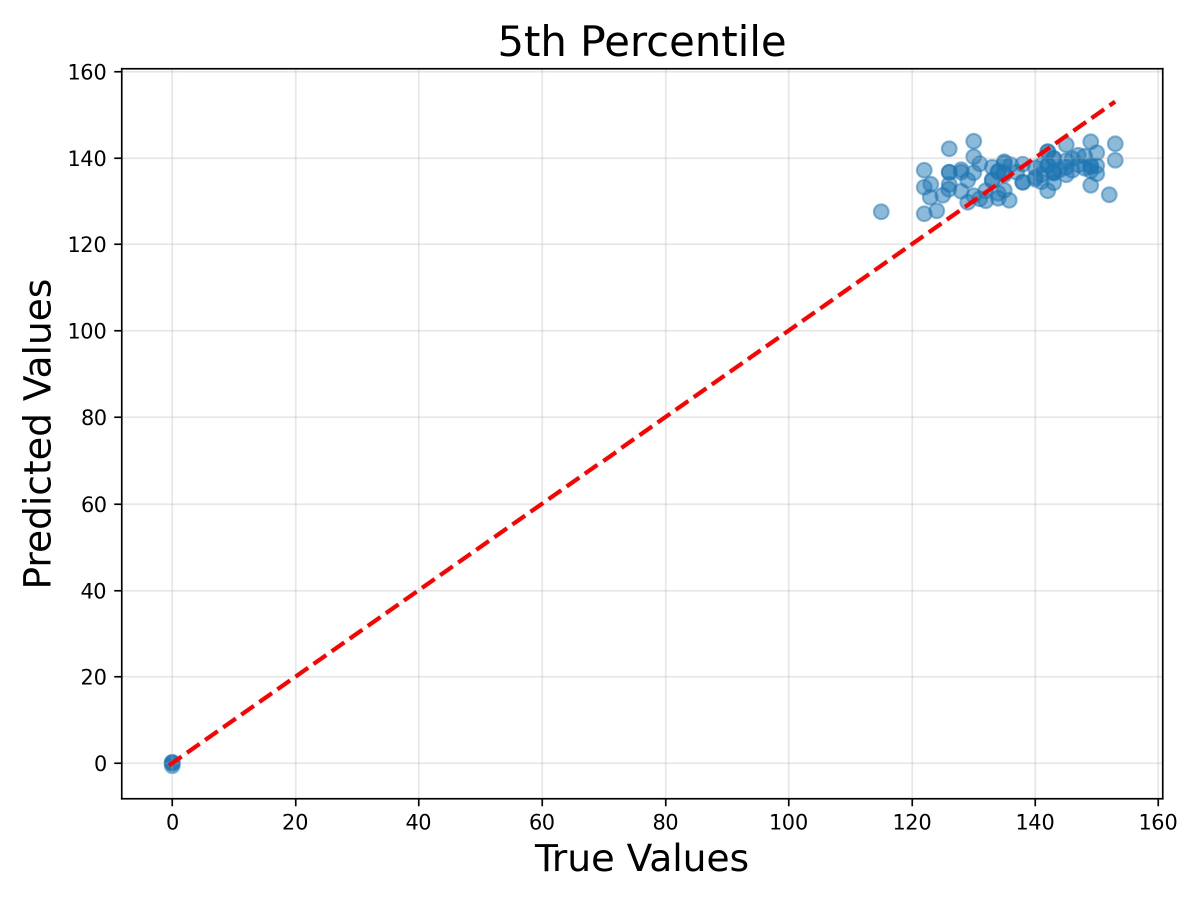}
      \end{subfigure}
      \hfill
      \begin{subfigure}{0.32\textwidth}
        \includegraphics[width=\linewidth]{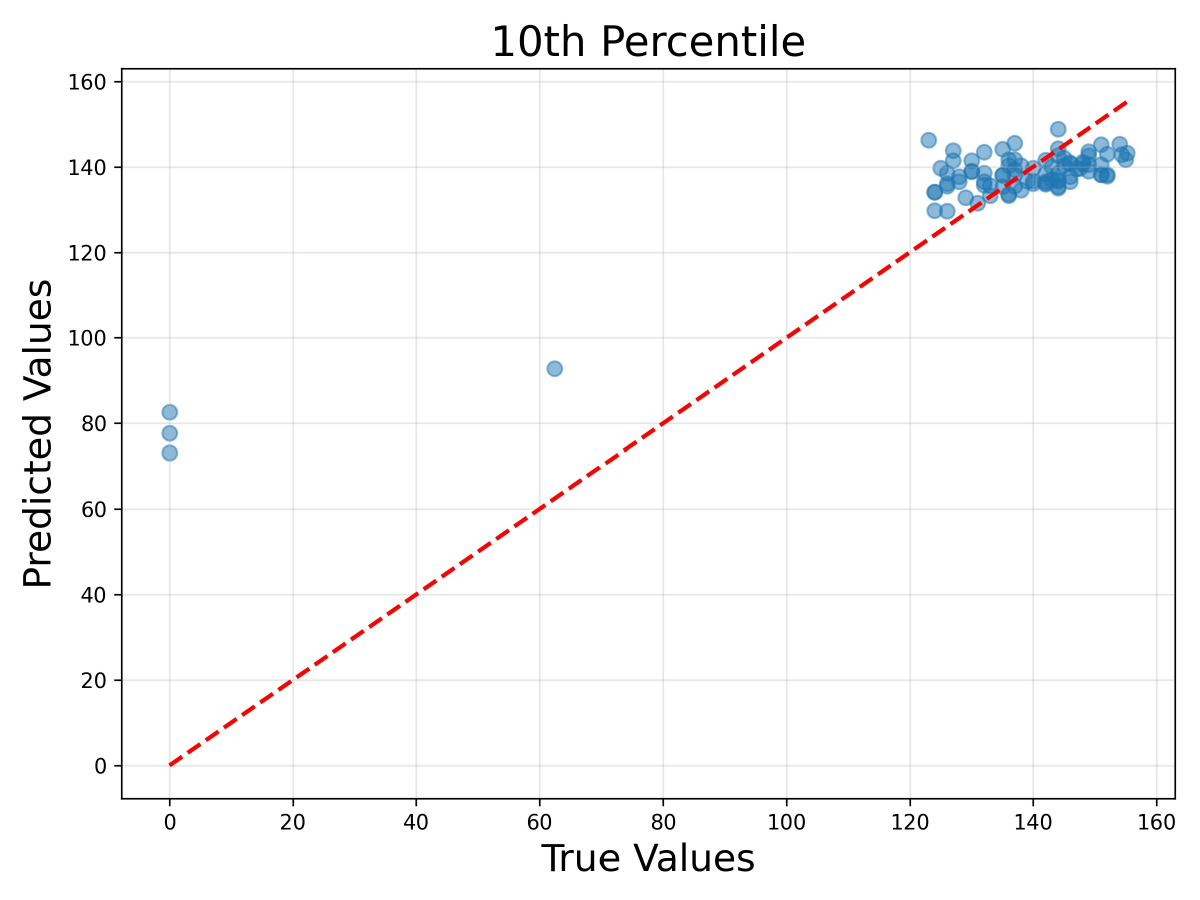}
      \end{subfigure}
      \hfill
      \begin{subfigure}{0.32\textwidth}
        \includegraphics[width=\linewidth]{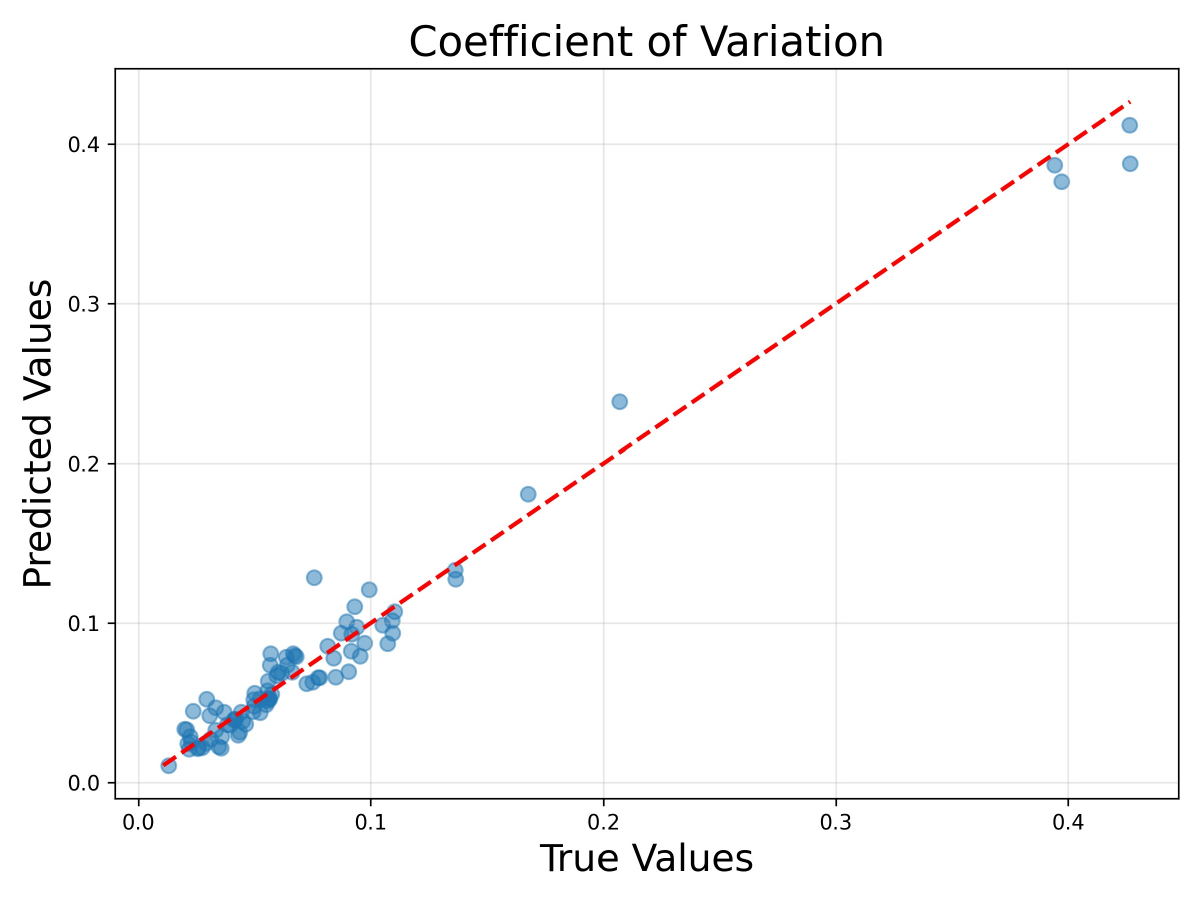}
      \end{subfigure}
      
      \vspace{1em}
      
      \begin{subfigure}{0.23\textwidth}
        \includegraphics[width=\linewidth]{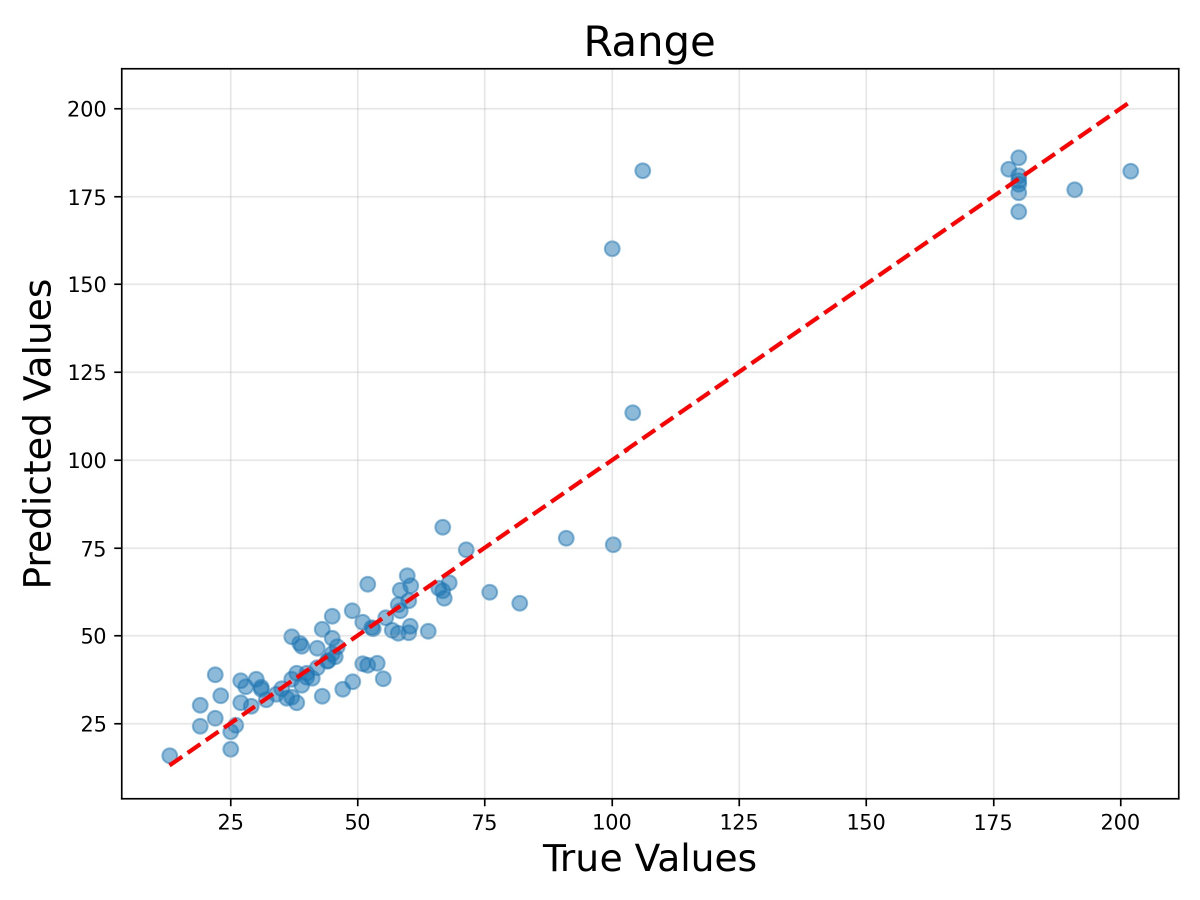}
      \end{subfigure}
      \hfill
      \begin{subfigure}{0.23\textwidth}
        \includegraphics[width=\linewidth]{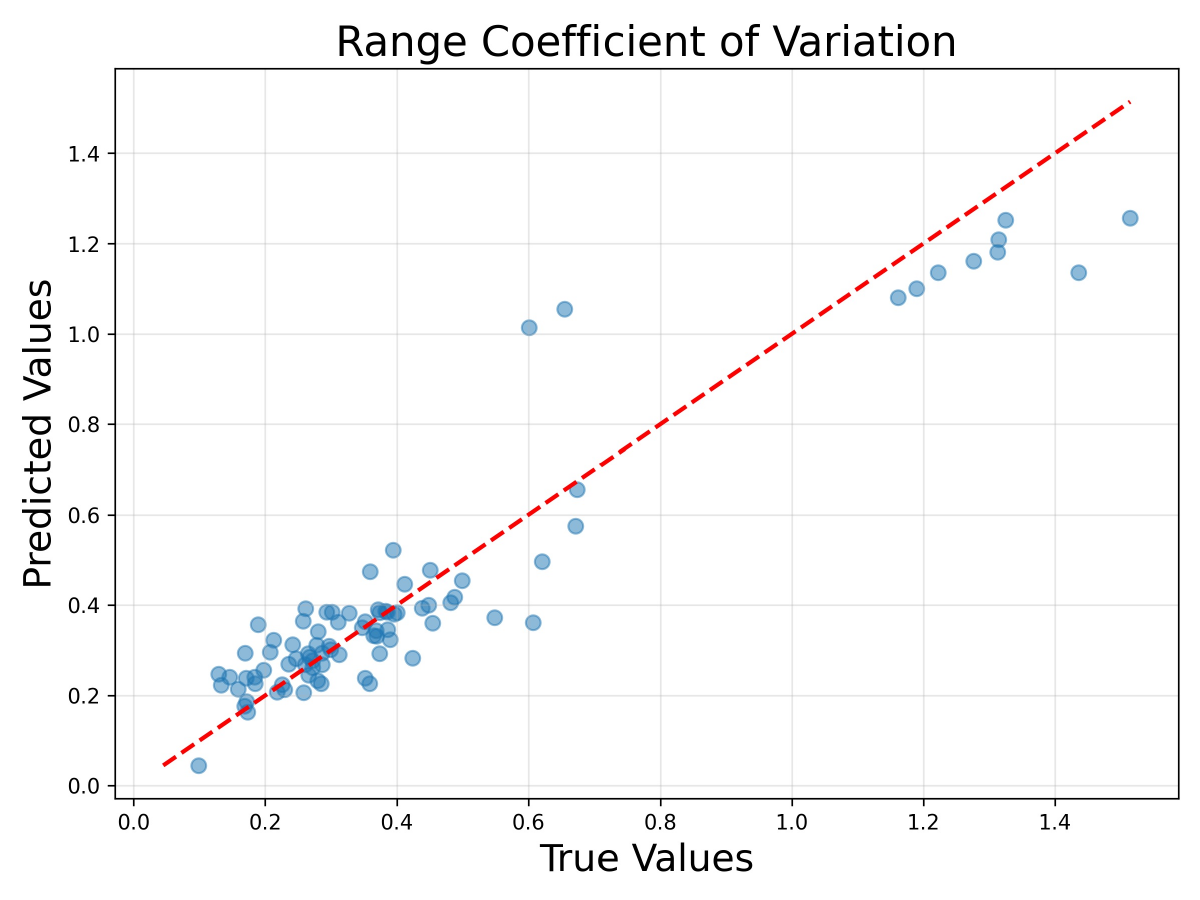}
      \end{subfigure}
      \hfill
      \begin{subfigure}{0.23\textwidth}
        \includegraphics[width=\linewidth]{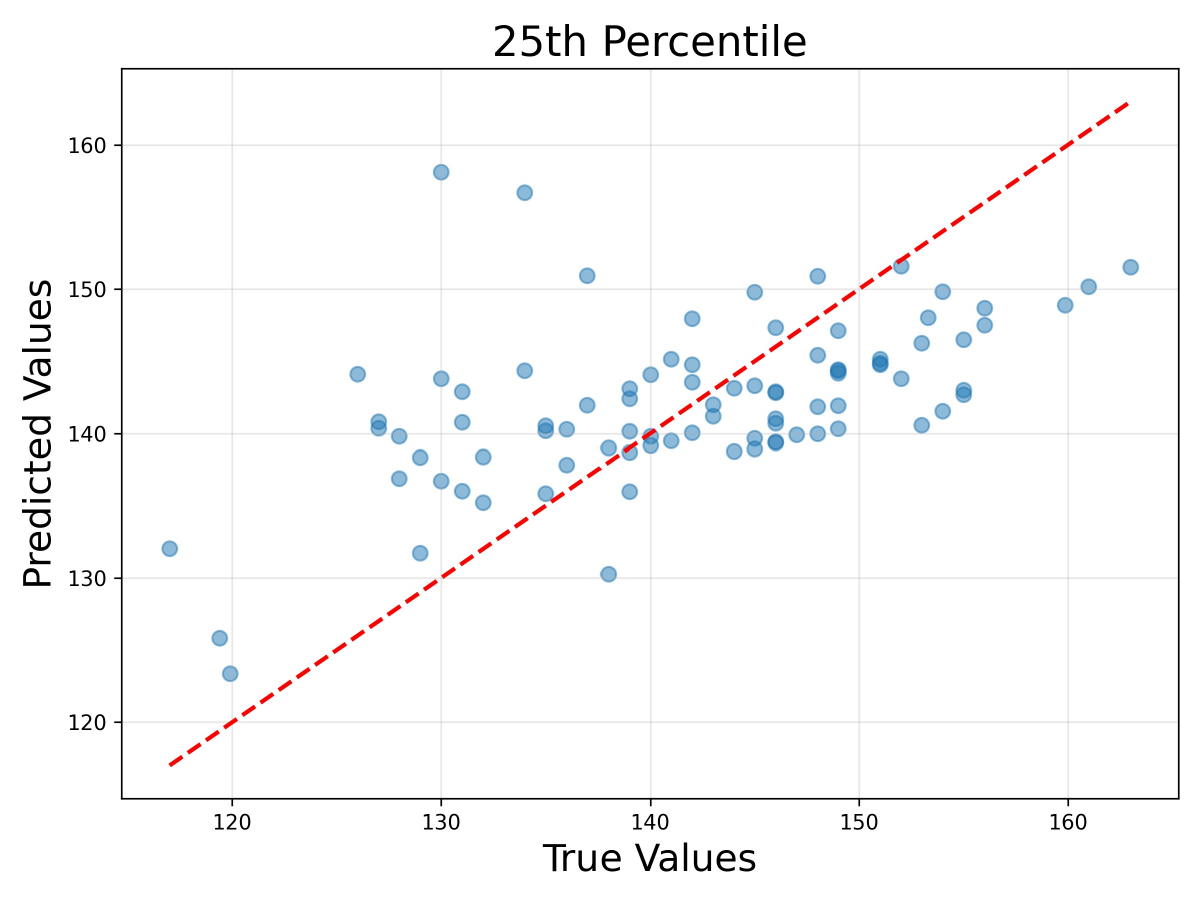}
      \end{subfigure}
      \hfill
      \begin{subfigure}{0.23\textwidth}
        \includegraphics[width=\linewidth]{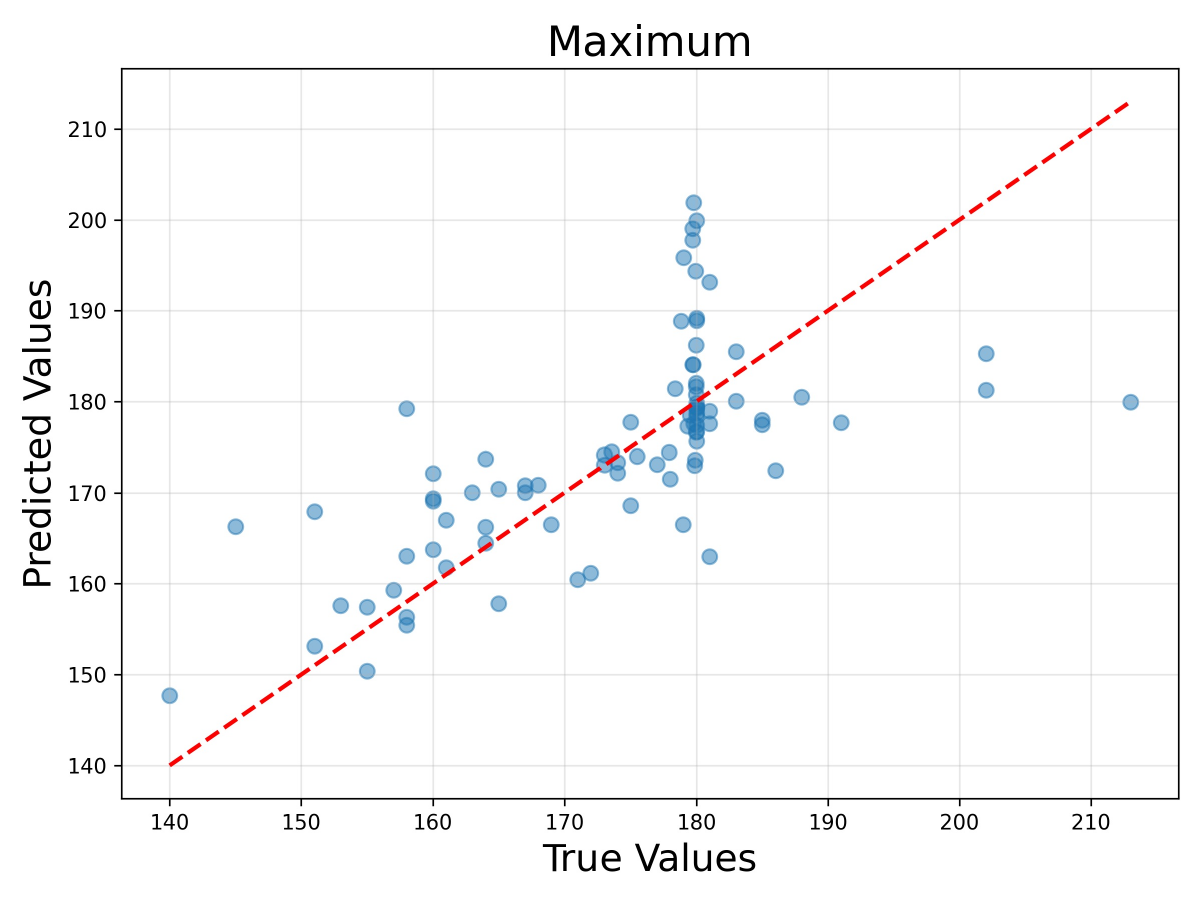}
      \end{subfigure}
      
      \vspace{1em}
      
      \begin{subfigure}{0.23\textwidth}
        \includegraphics[width=\linewidth]{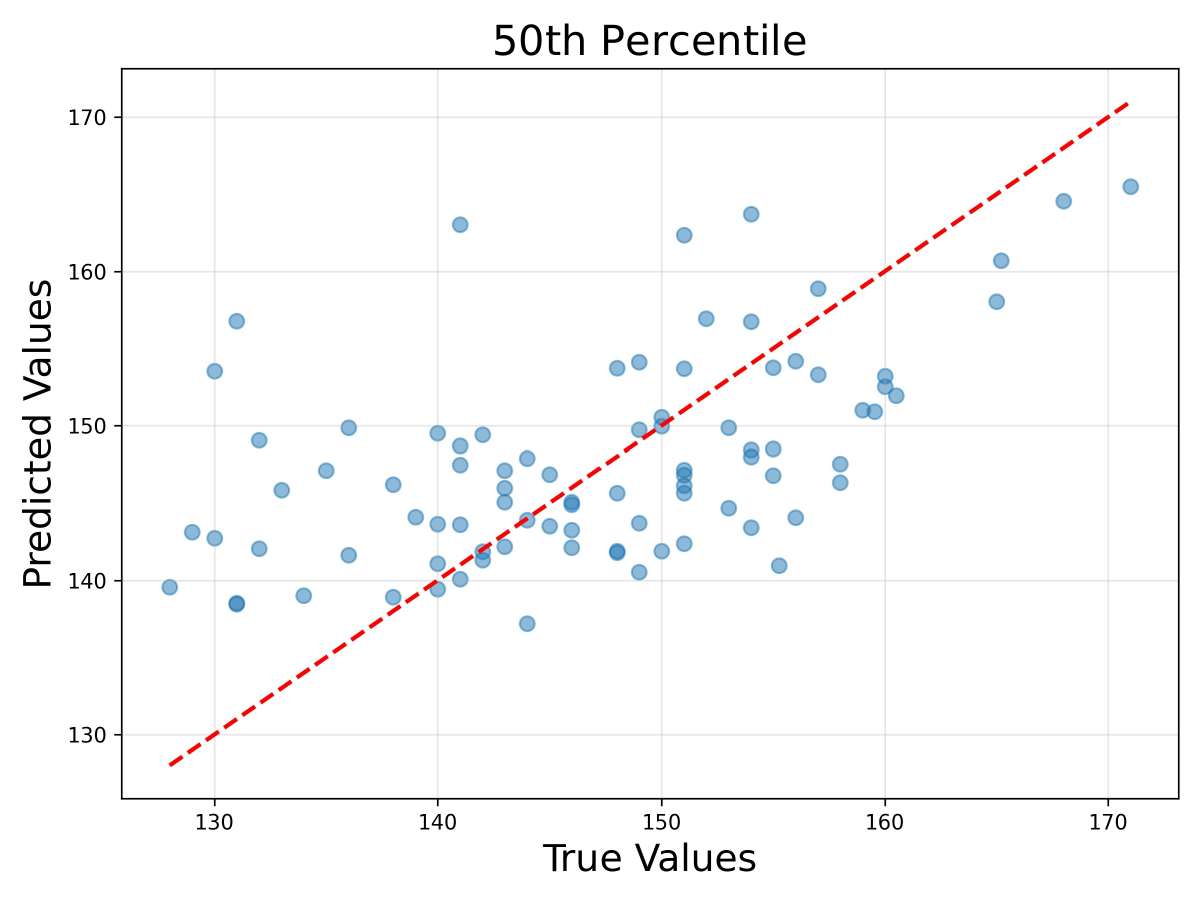}
      \end{subfigure}
      \hfill
      \begin{subfigure}{0.23\textwidth}
        \includegraphics[width=\linewidth]{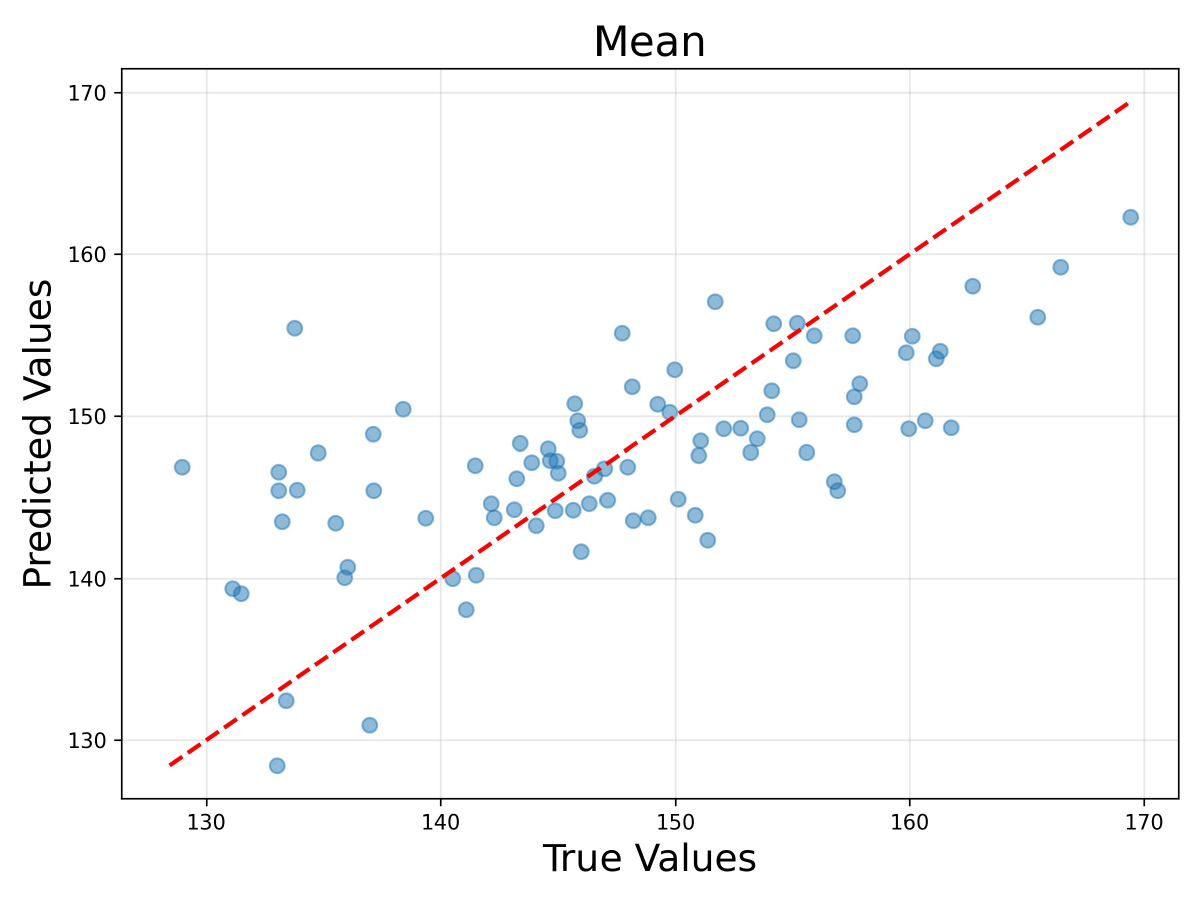}
      \end{subfigure}
      \hfill
      \begin{subfigure}{0.23\textwidth}
        \includegraphics[width=\linewidth]{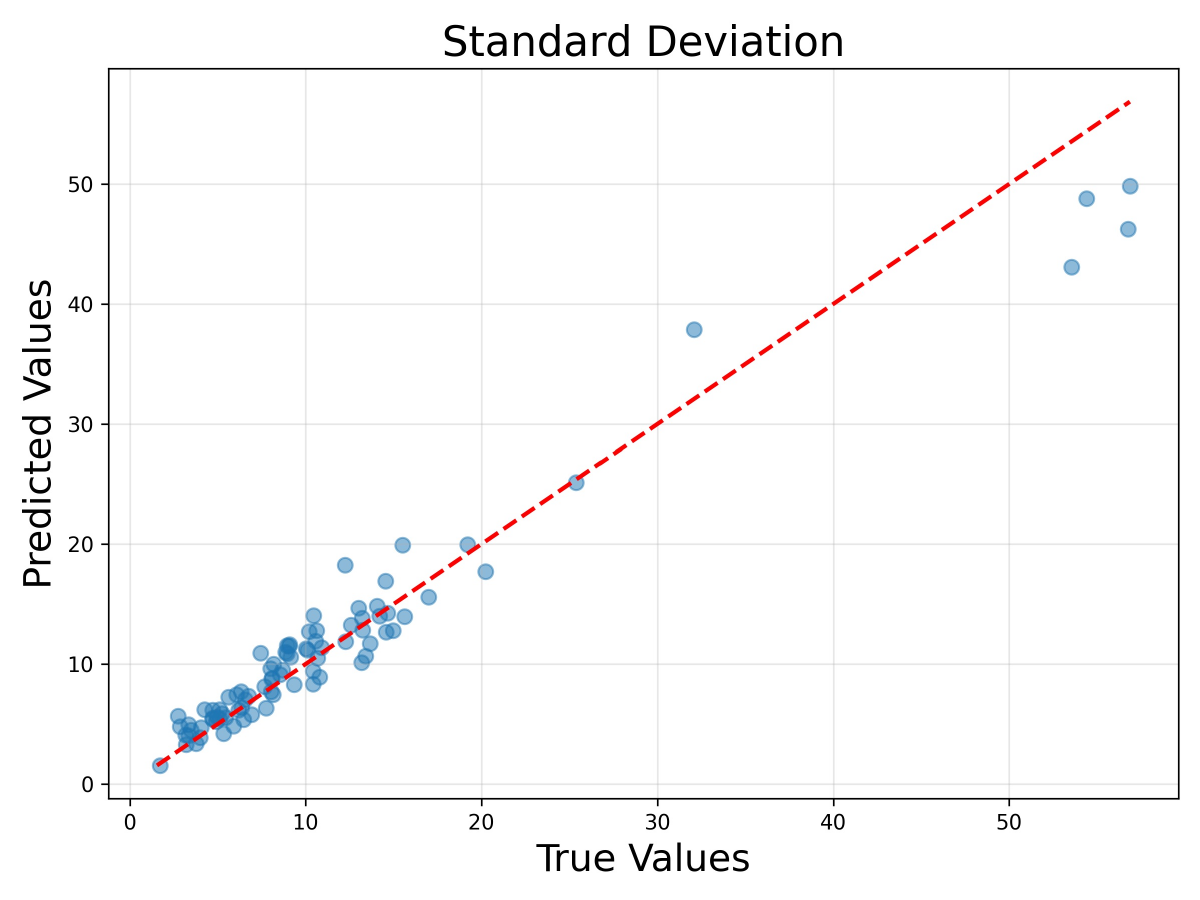}
      \end{subfigure}
      \hfill
      \begin{subfigure}{0.23\textwidth}
        \includegraphics[width=\linewidth]{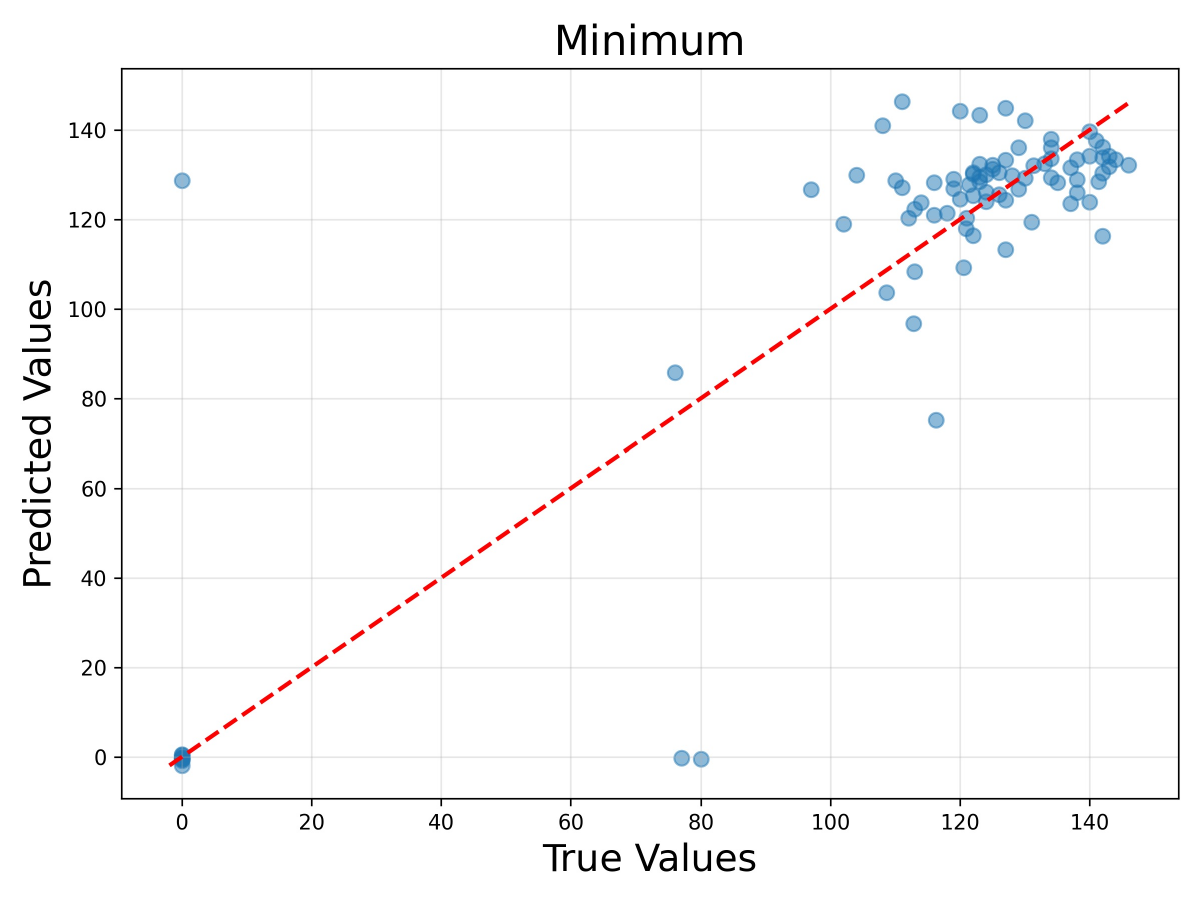}
      \end{subfigure}
      \caption{\textit{Continued.}}
    \end{figure}

    \begin{table}[htbp]
        \centering
        \caption{Predictive performance after validation-set probability calibration for the FHR incremental value analysis. This table supplements the main-text comparison by reporting mean AUROC and Brier scores with standard deviations from 2,000 recording-level bootstrap resamples of the test set across seven downstream tasks. Values are presented as mean $\pm$ SD.}
        \label{tab:fhr_incremental_value_extend}
    
        \begin{tabular}{llcc}
            \toprule
            Task & Model & AUROC ($\uparrow$) & Brier Score ($\downarrow$) \\
            \midrule
        
            \multirow{5}{*}{Multiple Births}
            & Clinical only           & $0.756 \pm 0.017$             & $\underline{0.032 \pm 0.003}$ \\
            & Traditional26          & $0.688 \pm 0.024$             & $\underline{0.032 \pm 0.003}$ \\
            & FHR only                & $0.635 \pm 0.026$             & $\underline{0.032 \pm 0.003}$ \\
            & Clinical + Traditional26 & $\mathbf{0.792 \pm 0.018}$  & $\mathbf{0.031 \pm 0.003}$ \\
            & Clinical + FHR         & $\underline{0.769 \pm 0.020}$ & $\mathbf{0.031 \pm 0.003}$ \\
            \midrule
        
            \multirow{5}{*}{Preterm Birth}
            & Clinical only           & $\underline{0.760 \pm 0.037}$ & $\mathbf{0.025 \pm 0.003}$ \\
            & Traditional26          & $0.555 \pm 0.043$             & $\underline{0.026 \pm 0.003}$ \\
            & FHR only                & $0.458 \pm 0.044$             & $\underline{0.026 \pm 0.003}$ \\
            & Clinical + Traditional26 & $\mathbf{0.764 \pm 0.034}$  & $\mathbf{0.025 \pm 0.003}$ \\
            & Clinical + FHR         & $0.754 \pm 0.036$             & $\mathbf{0.025 \pm 0.003}$ \\
            \midrule
        
            \multirow{5}{*}{Caesarean}
            & Clinical only           & $0.680 \pm 0.064$             & $\mathbf{0.266 \pm 0.006}$ \\
            & Traditional26          & $0.635 \pm 0.066$             & $\underline{0.267 \pm 0.008}$ \\
            & FHR only                & $0.501 \pm 0.067$             & $0.271 \pm 0.006$ \\
            & Clinical + Traditional26 & $\underline{0.711 \pm 0.062}$ & $\mathbf{0.266 \pm 0.006}$ \\
            & Clinical + FHR         & $\mathbf{0.734 \pm 0.062}$    & $0.271 \pm 0.008$ \\
            \midrule
        
            \multirow{5}{*}{Low Birthweight}
            & Clinical only           & $0.632 \pm 0.098$             & $\mathbf{0.003 \pm 0.001}$ \\
            & Traditional26          & $0.444 \pm 0.095$             & $\mathbf{0.003 \pm 0.001}$ \\
            & FHR only                & $0.664 \pm 0.083$             & $\mathbf{0.003 \pm 0.001}$ \\
            & Clinical + Traditional26 & $\underline{0.669 \pm 0.044}$ & $\mathbf{0.003 \pm 0.001}$ \\
            & Clinical + FHR         & $\mathbf{0.724 \pm 0.092}$    & $\mathbf{0.003 \pm 0.001}$ \\
            \midrule
        
            \multirow{5}{*}{HDP}
            & Clinical only           & $\underline{0.635 \pm 0.087}$ & $0.039 \pm 0.015$ \\
            & Traditional26          & $0.456 \pm 0.142$             & $0.034 \pm 0.015$ \\
            & FHR only                & $0.491 \pm 0.184$             & $\mathbf{0.029 \pm 0.014}$ \\
            & Clinical + Traditional26 & $0.505 \pm 0.093$           & $0.043 \pm 0.016$ \\
            & Clinical + FHR         & $\mathbf{0.665 \pm 0.065}$    & $\underline{0.032 \pm 0.020}$ \\
            \midrule
        
            \multirow{5}{*}{GDM}
            & Clinical only           & $\underline{0.633 \pm 0.080}$ & $0.159 \pm 0.033$ \\
            & Traditional26          & $0.425 \pm 0.071$             & $\mathbf{0.129 \pm 0.031}$ \\
            & FHR only                & $0.467 \pm 0.098$             & $\underline{0.131 \pm 0.031}$ \\
            & Clinical + Traditional26 & $0.601 \pm 0.089$           & $0.154 \pm 0.033$ \\
            & Clinical + FHR         & $\mathbf{0.647 \pm 0.091}$    & $0.159 \pm 0.033$ \\
            \midrule
        
            \multirow{5}{*}{Fetal Sex}
            & Clinical only           & $0.516 \pm 0.087$             & $0.254 \pm 0.008$ \\
            & Traditional26          & $0.526 \pm 0.092$             & $0.251 \pm 0.029$ \\
            & FHR only                & $\underline{0.615 \pm 0.086}$ & $\underline{0.214 \pm 0.008}$ \\
            & Clinical + Traditional26 & $0.526 \pm 0.090$           & $0.250 \pm 0.031$ \\
            & Clinical + FHR         & $\mathbf{0.626 \pm 0.083}$    & $\mathbf{0.207 \pm 0.008}$ \\
            \bottomrule
        \end{tabular}
    
        \vspace{2mm}
        \begin{minipage}{\linewidth}
            \footnotesize
            \textit{Note:} Clinical only uses maternal age, gestational age at monitoring, and pre-pregnancy BMI. Traditional26 uses 26 handcrafted features computed from FHR recordings. FHR only uses representations extracted by the frozen FHRFounder encoder. Clinical + Traditional26 combines the clinical covariates with the 26 handcrafted features. Clinical + FHR combines the clinical covariates with FHRFounder representations and CTGage-gap. Bootstrap SDs summarize variability across test-record resamples drawn with replacement. Bold and underlining denote the best and second-best displayed central estimates, respectively, within each task and metric.
        \end{minipage}
    \end{table}

    \begin{table*}[htbp]
        \centering
        \caption{Subgroup performance of FHRFounder.}
        \label{tab:subgroup_performance}
        \scriptsize
        \renewcommand{\arraystretch}{1.1}
    
        \resizebox{\linewidth}{!}{%
            \begin{tabular}{lcccccccccccccc}
                \toprule
                \textbf{Task}
                & \multicolumn{3}{c}{\textbf{Age (years)}}
                & \multicolumn{3}{c}{\textbf{BMI (kg/m$^2$)}}
                & \multicolumn{3}{c}{\textbf{GA (weeks)}}
                & \multicolumn{5}{c}{\textbf{CTGage-gap (days)}} \\
                \cmidrule(lr){2-4}
                \cmidrule(lr){5-7}
                \cmidrule(lr){8-10}
                \cmidrule(lr){11-15}
                & $<25$ & 25--35 & $>35$
                & $<18.5$ & 18.5--24 & $>24$
                & 28--32 & 32--37 & $>37$
                & $<-21$ & $-21$ to $-7$ & $-7$ to $7$ & 7--21 & $>21$ \\
                \midrule
                Multiple Births
                & 0.976 & 0.784 & 0.711 & 0.828 & 0.769 & 0.709
                & 0.682 & 0.603 & 0.650 & 0.645 & 0.716 & 0.786 & 0.587 & 0.648 \\
                Preterm Birth
                & 0.833 & 0.733 & 0.571 & 0.803 & 0.689 & 0.786
                & 0.475 & 0.654 & - & 0.429 & - & 0.707 & 0.681 & 0.727 \\
                Caesarean
                & - & 0.715 & 0.651 & - & 0.817 & 1.000
                & - & 0.703 & 0.620 & - & 0.802 & 0.696 & 0.842 & 0.661 \\
                Low Birthweight
                & - & - & 0.765 & 0.989 & 0.656 & -
                & - & 0.650 & - & - & - & - & - & 0.775 \\
                HDP
                & 0.752 & 0.691 & 0.657 & 0.561 & 0.612 & 0.618
                & 0.513 & 0.667 & 0.675 & 0.677 & 0.657 & 0.702 & 0.630 & 0.718 \\
                Fetal Malformation
                & - & 0.523 & - & - & 0.862 & -
                & - & 0.665 & 0.775 & - & 0.750 & 0.713 & 0.556 & 0.759 \\
                GDM
                & - & 0.603 & 0.598 & 0.537 & 0.623 & 0.573
                & - & 0.613 & 0.595 & 0.607 & 0.605 & 0.613 & 0.605 & 0.530 \\
                Fetal Sex
                & - & 0.557 & 0.639 & - & 0.576 & -
                & - & - & 0.751 & 0.561 & 0.605 & 0.638 & 0.526 & - \\
                Neonatal Asphyxia
                & - & 0.591 & 0.669 & - & 0.647 & -
                & - & 0.718 & - & - & - & 0.748 & 0.882 & 0.928 \\
                Immune Disease
                & - & 0.598 & 0.549 & 0.807 & 0.586 & -
                & - & 0.569 & - & 0.506 & 0.565 & 0.619 & 0.549 & 0.762 \\
                Macrosomia
                & - & 0.621 & 0.594 & - & 0.581 & 0.627
                & 0.967 & 0.570 & 0.571 & 0.523 & 0.607 & 0.570 & - & 0.633 \\
                Fetal Distress
                & - & 0.520 & 0.667 & - & 0.592 & -
                & - & 0.605 & 0.778 & 0.664 & 0.691 & 0.671 & 0.543 & 0.602 \\
                Abnormal
                & - & 0.516 & 0.750 & - & 0.555 & 0.937
                & - & 0.591 & 0.569 & 0.620 & - & 0.579 & 0.578 & 0.744 \\
                Stillbirth
                & - & 0.657 & - & - & 0.573 & 0.527
                & - & 0.513 & 0.523 & 0.602 & - & 0.554 & - & - \\
                Polyhydramnios
                & 0.718 & - & 0.726 & - & 0.574 & -
                & - & 0.704 & - & - & 0.508 & 0.726 & 0.652 & - \\
                Umbilical Cord
                & - & 0.566 & 0.533 & - & 0.522 & 0.599
                & - & 0.567 & 0.538 & 0.508 & 0.534 & 0.558 & 0.587 & 0.513 \\
                Anaemia
                & - & 0.523 & 0.556 & 0.582 & 0.525 & 0.557
                & 0.784 & 0.526 & 0.539 & 0.565 & 0.503 & 0.508 & 0.542 & 0.636 \\
                Oligohydramnios
                & - & 0.514 & 0.562 & - & 0.543 & -
                & - & 0.519 & 0.514 & - & 0.577 & 0.524 & 0.514 & - \\
                Uterine Fibroid
                & - & 0.513 & 0.523 & 0.625 & 0.527 & 0.519
                & 0.526 & 0.527 & 0.524 & 0.580 & 0.524 & - & 0.546 & 0.516 \\
                Placenta Pathology
                & 0.751 & 0.513 & 0.548 & 0.514 & 0.507 & 0.534
                & - & 0.534 & 0.520 & - & - & 0.541 & 0.540 & 0.546 \\
                \bottomrule
            \end{tabular}%
        }
    
        \par\vspace{5pt}
        \begin{minipage}{\linewidth}
            \footnotesize
            \textit{Note:} Dashes indicate subgroups with insufficient sample
            size or no available samples for reliable AUROC estimation.
            GA, gestational age; HDP, hypertensive disorders of pregnancy;
            GDM, gestational diabetes mellitus.
        \end{minipage}
    \end{table*}

    \begin{table}[htbp]
        \centering
        \caption{Cross-modal and cross-dataset adaptation of FHRFounder.}
        \label{tab:generalization}
        \small
        \renewcommand{\arraystretch}{1.1}
        \resizebox{\linewidth}{!}{%
            \begin{tabular}{ccccccc}
                \toprule
                Task & Dataset & Modality & Records & AUROC & Specificity & Sensitivity\\
                \midrule
                Acidaemia & CTU-UHB & CTG & 552 & 0.789($\pm$0.062) & 0.641($\pm$0.093) & 0.625($\pm$0.335)\\
                Caesarean & CTU-UHB & CTG & 552 & 0.723($\pm$0.086) & 0.667($\pm$0.218) & 0.645($\pm$0.066)\\
                Abnormal & IIScFHSDB & fPCG & 60 & 0.682($\pm$0.102) & 0.610($\pm$0.150) & 0.675($\pm$0.182)\\
                Fetal Arrhythmia & NIFEA DB & fECG & 26 & 0.644($\pm$0.188) & 0.567($\pm$0.133) & 0.600($\pm$0.226)\\
                Fetal sex & CTU-UHB & CTG & 552 & 0.609($\pm$0.055) & 0.603($\pm$0.126) & 0.585($\pm$0.133)\\
                
                \bottomrule
            \end{tabular}%
        }
        \par\vspace{5pt}
        \begin{minipage}{\linewidth}
            \footnotesize
            \textit{Note:} Values following $\pm$ denote standard deviations (SDs).
        \end{minipage}
    \end{table}